%% file: main.tex
\documentclass[11pt,a4paper]{main}

\paperstyle{fancy}
\papercolor{blue}

\definecolor{ink}{HTML}{172B3A}
\definecolor{body}{HTML}{1C2333}
\definecolor{accent}{HTML}{0052C7}
\definecolor{accent2}{HTML}{3D7BE0}
\definecolor{accentbg}{HTML}{E7F1FD}
\definecolor{teal}{HTML}{0B6B6B}
\definecolor{tealbg}{HTML}{E6F2F1}
\definecolor{amber}{HTML}{A8550A}
\definecolor{amberbg}{HTML}{FBF0E4}
\definecolor{prep}{HTML}{8A6BB0}
\definecolor{bio}{HTML}{9E4B5C}
\definecolor{mut}{HTML}{5C6579}
\definecolor{revisionink}{HTML}{98205D}

\definecolor{rule}{HTML}{D6DCE8}
\definecolor{panel}{HTML}{F1F7FE}
\definecolor{panel2}{HTML}{E3EEFB}

\usepackage{tikz}
\usetikzlibrary{positioning,arrows.meta,calc,fit,backgrounds,shapes.geometric,shadows.blur,decorations.pathreplacing,patterns}
\usepackage{listings}
\usepackage{longtable}
\usepackage{float}
\usepackage{needspace}
\usepackage{enumitem}


\newcommand{\paperlastline}{\setlength{\parfillskip}{0pt plus .60\linewidth}}
\paperlastline
\DeclareCaptionJustification{paperbody}{\leftskip=0pt\rightskip=0pt\paperlastline}
\setlist[itemize]{leftmargin=1.1em,itemsep=2pt,topsep=3pt,parsep=0pt}
\setlist[enumerate]{leftmargin=1.3em,itemsep=2pt,topsep=3pt,parsep=0pt}
\renewcommand{\arraystretch}{1.12}

\newcommand{\bench}{LabAtlas}
\newcommand{\yes}{\textcolor{green!55!black}{\ding{51}}}
\newcommand{\no}{\textcolor{red!65!black}{\ding{55}}}
\newcommand{\pp}{\textcolor{gray!85}{$\circ$}}

\newcommand{\1}{\mathbf{1}}

\newtcolorbox{callout}{enhanced, colback=panel, colframe=panel, boxrule=0pt,
  arc=3pt, left=12pt, right=12pt, top=7pt, bottom=7pt,
  fontupper=\normalsize\itshape, halign=center, before skip=8pt, after skip=8pt}

\tcbset{researchpanel/.style={enhanced,
  colback=accentbg, colframe=accentbg, boxrule=0pt, arc=3pt,
  borderline west={3pt}{0pt}{accent},
  left=14pt, right=12pt, top=9pt, bottom=9pt}}
\newtcolorbox{keyquestion}{researchpanel, breakable,
  fontupper=\normalsize\bfseries, before skip=10pt, after skip=10pt}
\definecolor{bulbRim}{HTML}{F3CF68}
\definecolor{bulbGlow}{HTML}{FFE9A4}
\definecolor{bulbBase}{HTML}{999590}
\newcommand{\findingbulb}{%
  \begingroup
  \sbox0{\normalsize\faLightbulb}%
  \raisebox{-\dimexpr\dp0+0.5pt\relax}[\dimexpr\ht0-0.5pt\relax][\dimexpr\dp0+0.5pt\relax]{%
    \makebox[\wd0]{%
      \begin{tikzpicture}[x=.4pt,y=.4pt]
        \fill[black!72] (0,1.6) ellipse (2.1 and 1.55);
        \shade[left color=bulbBase,middle color=bulbBase!33,right color=bulbBase]
          (-3.5,8) -- (-3.25,3.5) .. controls (-3,1.5) and (3,1.5) .. (3.25,3.5) -- (3.5,8) -- cycle;
        \shade[top color=bulbBase!10,bottom color=bulbBase,opacity=.7]
          (-3.5,8) -- (-3.25,3.5) .. controls (-3,1.5) and (3,1.5) .. (3.25,3.5) -- (3.5,8) -- cycle;
        \shade[inner color=white,outer color=bulbGlow,draw=bulbRim,line width=.4pt]
          (-3.25,8) .. controls (-3.5,12.2) and (-7.5,14.2) .. (-7.5,19.1)
          arc[start angle=180,end angle=0,radius=7.5]
          .. controls (7.5,14.2) and (3.5,12.2) .. (3.25,8)
          .. controls (1.6,7.3) and (-1.6,7.3) .. cycle;
      \end{tikzpicture}}}%
  \endgroup}
\newtcolorbox{keyfindings}{researchpanel,
  title={\findingbulb\hspace{0.5em}Key findings},
  fonttitle=\small\sffamily\bfseries,
  coltitle=accent, colbacktitle=accentbg, titlerule=0pt,
  toptitle=4pt, bottomtitle=0pt, top=0pt, bottom=5pt,
  fontupper=\small, before skip=4pt, after skip=7pt,
  before upper={\begin{itemize}[label=\textcolor{accent}{\textbullet},leftmargin=1.05em,labelsep=0.45em,itemsep=2pt,topsep=0pt,partopsep=0pt]},
  after upper={\end{itemize}}}

\graphicspath{{figs/raw/}{figs/gen/}}

\title{Measuring progress in embodied AI for autonomous scientific experimentation}

\hypersetup{pdfauthor={Yuming Fu, Yiming Luo, Lirong Zeng, Feifei Chen, Jiahao Tang, Yixuan Ye, Linjie Li, Yang Bai, Haochen Han, Wenci Xin, Xuehao Tian, Weijia Wu, Alex Jinpeng Wang}}

\makeatletter
\renewcommand{\sa@titlefont}{\sffamily\bfseries\fontsize{19}{22}\selectfont\color{titlefg}}
\g@addto@macro\sa@titleblock@typography{%
  \renewcommand{\sa@affiliationsep}{\hspace{0.8em}}%
}
\makeatother

\newcommand{\authorcontact}[2]{\href{mailto:#1}{\textcolor{titlefg}{\mbox{#2}}}}

\author[1,*]{\authorcontact{fym291715@163.com}{Yuming~Fu}}
\author[1,*]{\authorcontact{yimluo119@gmail.com}{Yiming~Luo}}
\author[1,*]{\authorcontact{lirongzeng@csu.edu.cn}{Lirong~Zeng}}
\author[1]{\authorcontact{moliliiill405@gmail.com}{Feifei~Chen}}
\author[1]{\authorcontact{tangjh36@mail2.sysu.edu.cn}{Jiahao~Tang}}
\author[1]{\authorcontact{yixuanye12@gmail.com}{Yixuan~Ye}}
\author[2]{\authorcontact{linjli@microsoft.com}{Linjie~Li}}
\author[3]{\authorcontact{yang.bai@lmu.de}{Yang~Bai}}
\author[4]{\authorcontact{hhc2077@outlook.com}{Haochen~Han}}
\author[5]{\authorcontact{wxin@u.nus.edu}{Wenci~Xin}}
\author[6]{\authorcontact{txuehao@sina.com}{Xuehao~Tian}}
\author[6,\dagger]{\authorcontact{weijiawu96@gmail.com}{Weijia~Wu}}
\author[1,\dagger]{\authorcontact{awinyimgprocess@gmail.com}{Alex~Jinpeng~Wang}}

\affiliation[1]{\mbox{Central South University}}
\affiliation[2]{\mbox{University of Washington}}
\affiliation[3]{\mbox{Ludwig Maximilian University of Munich}}
\affiliation[4]{\mbox{Pengcheng Laboratory}}
\affiliation[5]{\mbox{Singapore-MIT Alliance for Research and Technology}}
\affiliation[6]{\mbox{National University of Singapore}}

\contribution[*]{Equal contribution}
\contribution[\dagger]{Corresponding authors}

\metadata[\mbox{\saGlobeIcon\ Website:}]{\href{https://csu-jpg.github.io/LabAtlas.github.io/}{\texttt{csu-jpg.github.io/LabAtlas.github.io}}}
\metadata[\mbox{\saGithubIcon\ Code:}]{\href{https://github.com/CSU-JPG/LabAtlas.git}{\texttt{github.com/CSU-JPG/LabAtlas}}}


\input{sec/abstract}

\crefname{figure}{Fig.}{Figs.}
\Crefname{figure}{Fig.}{Figs.}
\crefname{table}{Table}{Tables}
\Crefname{table}{Table}{Tables}
\crefname{equation}{Equation}{Equations}
\Crefname{equation}{Equation}{Equations}
\crefname{section}{Section}{Sections}
\Crefname{section}{Section}{Sections}

\begin{document}

\maketitle

\input{sec/cover}

\input{sec/intro}
\input{sec/design}
\input{sec/experiments}
\input{sec/related}

\input{sec/conclusion}

\FloatBarrier
\renewcommand{\bibfont}{\small\setlength{\parfillskip}{0pt plus 1fil}}
\setlength{\bibsep}{2pt plus 0.4ex}
\bibliographystyle{unsrtnat}
\bibliography{refs}

\input{sec/appendix}

\end{document}

%% file: sec/abstract.tex
\abstract{%
Artificial intelligence advances scientific discovery along two disconnected tracks: computational AI scientists reasoning over literature and code, and self-driving laboratories built on bespoke automation. Can embodied agents execute a prescribed experiment and produce the evidence needed to answer its scientific question? Here we introduce \bench{}, a physics-grounded benchmark of 45 reproducible simulated experiments across eight disciplines, pairing functional instruments, physical--chemical process models and diverse robots with independent verification. Evaluating eight frontier coding agents reveals a clear execution-evidence gap. The leading system completes 57.8\% of protocols  (26 of 45). On protocols requiring observations, 29.6\% of trials meeting all object-handling and apparatus-control criteria lack at least one required observation. The gap persists in 20.0\% of trials that also meet all applicable sample-processing criteria. Even trials with identical partial scores can differ in whether they yield the measurements needed to answer the scientific question. Pooling successes across all eight agents increases coverage from 26 to 29 protocols. Evaluating autonomous experimentation therefore requires tracking both the steps agents complete and the evidence their actions produce.
}

%% file: sec/cover.tex
\enlargethispage{0.6cm}
\input{figs/fig_overview}
\clearpage

%% file: figs/fig_overview.tex
\par\vspace{0pt}
\noindent\begin{minipage}{\linewidth}
\centering
\captionsetup{skip=4pt}
\captionsetup{hypcap=false}
\includegraphics[width=\linewidth]{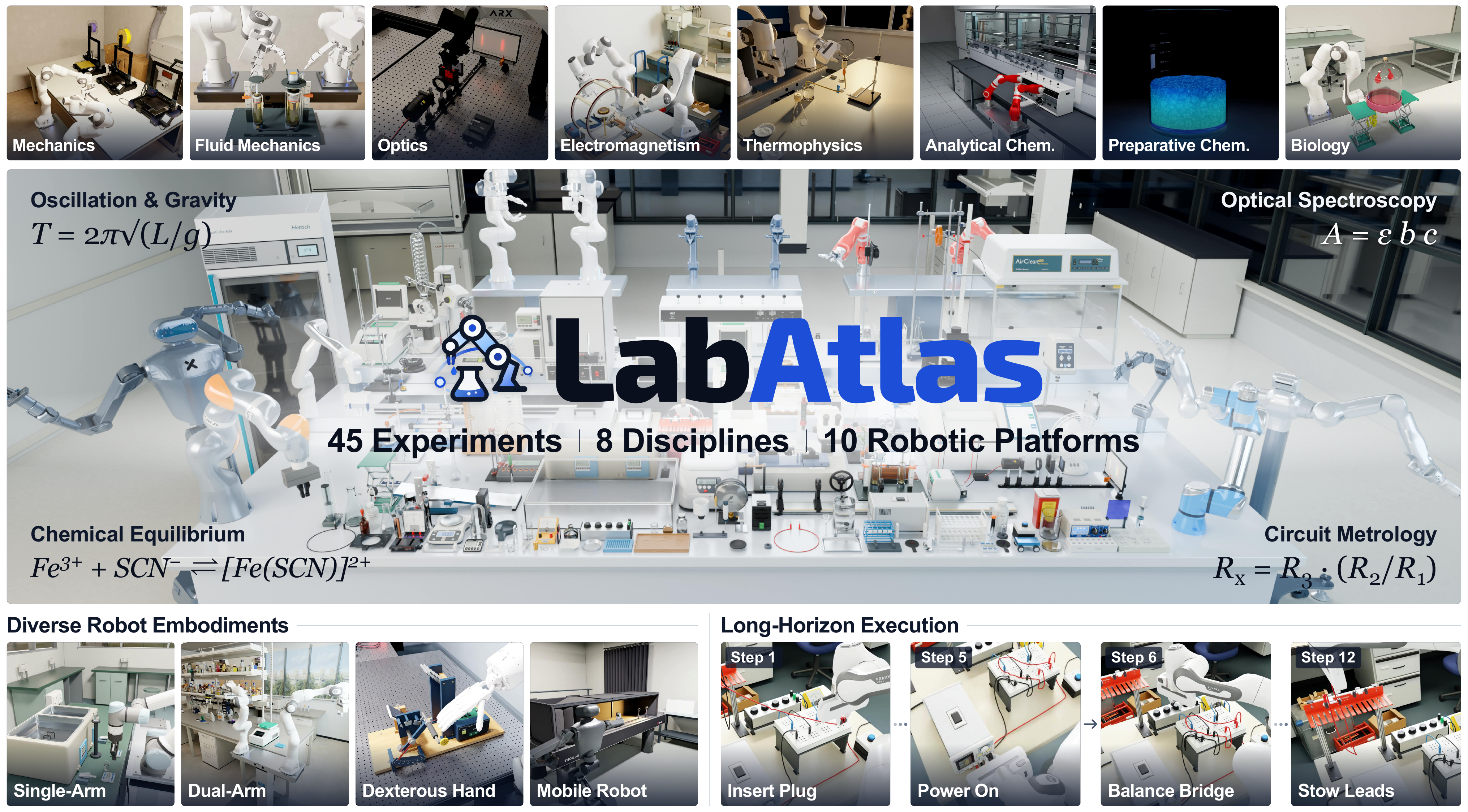}
\captionof{figure}{\textbf{Overview of \bench{}.} The 45 simulated experiments span 8 disciplines and 10 robotic \mbox{platforms}. The bottom row shows four robot setups and a 12-step Wheatstone~bridge \mbox{experiment}.}
\label{fig:overview}
\end{minipage}

%% file: sec/intro.tex
\section{Introduction}\label{sec:intro}

Artificial intelligence is advancing scientific discovery along two largely separate tracks. Computational AI scientists generate hypotheses, run data analyses and draft research studies~\cite{lu2024aiscientist,yamada2025aiscientistv2}, while self-driving laboratories couple robotic hardware with automated measurement and adaptive planning~\cite{burger2020mobile,macleod2020selfdriving,szymanski2023alab}. Yet most laboratory automation still depends on bespoke instruments and custom software built for narrow workflows~\cite{abolhasani2023rise,tom2024selfdriving}. General-purpose embodied AI promises to unite these tracks by enabling agents to perceive standard workspaces, operate human-designed apparatus and adapt to physical feedback~\cite{ahn2022saycan,brohan2023rt2,oxe2024,black2024pi0}. Together, these advances raise a central question.

\begin{keyquestion}
\small How far has embodied AI progressed toward autonomous scientific experimentation?
\end{keyquestion}

Scientific experimentation is not simply robotic manipulation in a laboratory setting. Moving an object or actuating a switch yields no scientific knowledge unless the surrounding procedure preserves experimental validity. Consider testing how the rotor speed of a peristaltic pump affects liquid delivery~\cite{behrens2020peristaltic}. A larger collected volume could reflect higher speed, longer timing or reduced spillage. Isolating the effect of speed requires aligning the cylinders, holding tubing geometry and duration constant, and comparing measured volumes. In physical science, a measurement carries meaning only together with the procedural controls and live observations that produced it.

Existing evaluations leave this coupling unmeasured by separating cognition from actuation. Scientific reasoning benchmarks probe literature inference and code-based analysis~\cite{laurent2024labbench,chen2024scienceagentbench}, whereas robotics benchmarks evaluate perception, planning and manipulation on household or tabletop chores~\cite{james2020rlbench,mees2022calvin,liu2023libero}. Recent laboratory simulators narrow the divide with functional apparatus and robotic workflows~\cite{li2025labutopia,lan2025autobio,wu2026autobioplus}, yet whether general-purpose agents can jointly maintain procedural control, quantitative accuracy and valid observation across complete experiments remains unknown.

Here we introduce \bench{}, a physics-grounded benchmark that evaluates how reliably agents execute prescribed scientific protocols (\cref{fig:overview}). \bench{} spans 45 reproducible simulated experiments across eight disciplines, covering three modalities (physical apparatus, wet laboratory and instrumental analysis) and five objectives (controlled comparison, law verification, phenomenon observation, quantitative measurement and sample preparation). Each workcell pairs functional instruments, diverse robots and coupled physical--chemical process models linking actions to observable phenomena, while an independent verifier scores both complete protocol success and intermediate physical criteria.

We define experimental evidence as the physically verifiable outcomes a protocol requires, such as a sustained color change or paired readings taken under controlled conditions. The verifier checks whether these outcomes occur. Whether the agent recognizes and correctly interprets them is a separate question.

Evaluating eight frontier coding agents that control the simulated robots through executable programs exposes a persistent execution-evidence gap. The leading system completes 57.8\% of protocols. Only one of 56 sample-preparation trials succeeds, and all eight agents meet a smaller mean fraction of criteria on dual-arm than on single-arm dexterous-hand protocols (\cref{sec:exp-main,sec:exp-robots,sec:exp-overlap}). On protocols requiring observations, 20\% trials that meeting all applicable handling, control and sample-processing criteria still lack a required observation (\cref{sec:exp-observations}). Manipulation accounts for the largest share of unmet criteria, and most incomplete trials end with time and simulation steps remaining (\cref{sec:exp-reliability}).

\needspace{6\baselineskip}

%% file: sec/design.tex
\section{Benchmark construction and evaluation}\label{sec:design}

\input{figs/fig_construction}

\subsection{Sources and protocol design}\label{sec:design-protocol}

Each experiment in \bench{} is motivated by a scientific question
and defined by a structured protocol specifying the experimental
objectives, variables to control and observations to obtain.
The protocol establishes the scientific requirements while leaving
the planning and execution of robotic actions to the agent.

\noindent\textbf{Experimental sources.}
The experiments draw upon established scientific literature,
university laboratory courses and educational resources.
Research in \emph{Nature}~\cite{liu2003vesicles}
and \emph{Science}~\cite{saiki1988primer} underpins the scientific
principles behind selected chemistry and biology experiments,
whereas laboratory manuals, chemistry textbooks and the \emph{Journal of Chemical Education}~\cite{valdez2020salt}
supply experimental procedures.
Recorded demonstrations guide the modeling of observable
phenomena; instrument manuals and published
physical models~\cite{cheng2008viscosity,volk2018density}
specify apparatus functionality and link experimental conditions to
quantitative measurements (\cref{app:protocol-design}).

\noindent\textbf{Protocol design.}
We adapt these experimental procedures into structured protocols
that specify the initial apparatus configuration, scientific
interventions, controlled variables and expected observations.
For experiments involving comparative measurements, the protocols
define consistent experimental conditions and measurement
requirements to ensure meaningful comparisons.
Each protocol is then instantiated as a reproducible embodied
experiment through a three-stage construction process comprising
apparatus modeling, laboratory assembly and expert trajectory
synthesis (\cref{fig:construction}).
Iterative verification and human feedback confirm that each
resulting experiment supports its prescribed procedures and
scientific objectives.

\subsection{Real-to-sim apparatus construction}\label{sec:design-apparatus}

We reconstruct each instrument from manufacturer photographs, technical drawings and operating manuals. These sources establish dimensions, operating ranges, actuation mechanisms and material properties. We distinguish documented specifications from parameters estimated during modeling.

The modeling agent combines physically based materials, collision geometry and articulated mechanisms with the controls and readouts required by the protocol. Robots can depress pipette plungers, turn burette stopcocks, adjust clamps, operate switches and read digital displays.

Before integrating an asset into a workcell, we inspect its geometry and materials against the references and test its stability, actuation, containment and instrument response in simulation. \Cref{fig:apparatus} shows the reconstructed apparatus (a), digital readouts (b), mechanical and electrical measurements (c), optical phenomena (d), robotic interactions (e) and chemical changes (f). Process models link these observations to liquid conservation, dissolution kinetics, gas laws and optical emission and absorption (\cref{app:process-models}).

\input{figs/fig_apparatus}

\subsection{Scene and workcell assembly}\label{sec:design-scene}

We assemble the verified apparatus, furnishings and robot in an isolated workcell for each experiment. The required reach, precision and coordination determine the number of arms, the choice of grippers or dexterous hands and the need for a mobile base.

Before planning a trajectory, the construction agents check stability, reachability and collision clearance, revising the layout until the robot can access the apparatus. We render the scene with RTX Real-Time 2.0 in NVIDIA Isaac Sim 6.2~\cite{nvidia2026isaacsim} to capture reflection and refraction at glass and liquid interfaces. After visual and physical checks, we freeze the workcell as the initial state $S_0$ for both trajectory synthesis and agent evaluation.

\subsection{Trajectory planning and verification}
\label{sec:design-formalism}

Each experiment is formalized as $E=(S_0,\Pi,\mathcal{C})$, where $S_0$ denotes the reproducible initial state, $\Pi$ specifies the experimental protocol and interaction interface, and $\mathcal{C}=\{c_1,\dots,c_K\}$ defines the experimental evaluation criteria. Expert trajectories are synthesized through a verification-driven multi-agent loop. The Planner translates the experimental protocol into executable manipulation strategies, the Executor realizes these strategies through joint actuation and physical interaction, and the Verifier independently evaluates execution outcomes. Failed evaluations provide targeted feedback for iterative refinement from the initial or verified intermediate state. All interactions are governed by simulator dynamics, without teleportation, artificial attachment or relaxation of evaluation criteria.
\looseness=-1

The verifier checks protocol compliance and experimental evidence using event, state and duration predicates over geometric tolerances, sustained physical conditions, material transfer and quantitative instrument readings (\cref{app:scoring-implementation}). Evaluation relies directly on simulator states and instrument observations, independently of controller-reported outcomes. Each expert trajectory is validated through visual inspection, physics-based verification and full oracle replay, achieving full scores across all experiments.

\input{figs/fig_coverage}

\subsection{Task design and coverage}\label{sec:design-suite}

The 45 experiments span eight disciplines and ten robotic platforms grouped into five robot configurations (\cref{fig:coverage} and \cref{tab:app-experiment-atlas}). We classify each experiment twice, by how the agent conducts it and by the scientific question the protocol addresses.

\noindent\textbf{Experimental modalities.} The principal procedure determines the modality (\cref{fig:coverage}). In 18 experiments the agent operates a physical apparatus to investigate how a system responds to an intervention. In 21 wet-laboratory experiments it handles samples or reagents. The remaining six rely on instrumental analysis to obtain a reading, spectrum or image.

\noindent\textbf{Scientific objectives.} Each experiment has one primary objective (\cref{fig:coverage}). In 20 \emph{controlled comparisons}, the question is how an outcome differs between conditions. For example, the agent compares the volumes delivered at two pump speeds while keeping the collection time fixed. In six \emph{law verification} protocols, the question is whether measurements follow a specified relation. Six \emph{quantitative measurement} protocols determine an unknown value, whereas six \emph{phenomenon observation} protocols record whether a change occurs and how it develops. In seven \emph{sample preparation} protocols, the aim is to produce, separate or recover a sample in a specified state. A protocol can require several readings even when its primary objective is to test a law.

\subsection{Evaluation pipeline and metrics}\label{sec:design-harness}

\noindent\textbf{Evaluation infrastructure.} We use Harbor~\cite{harbor2026} to run the agent and simulator in separate containers (\cref{fig:eval}). Each agent receives the protocol and starts from a fixed scene. The scoring criteria and simulator states used by the independent evaluation verifier remain private. The agent container has 8 CPUs, 4~GB of memory and 10~GB of disk space. The simulator container has 16 CPUs and 32~GB of memory.

\suppressfloats[t]
\input{figs/fig_eval}

\noindent\textbf{Resource budgets.} Agents control the robot through a common interface that provides kinematic functions, proprioceptive feedback and multi-view RGB-D observations. Simulation pauses during deliberation. The standard budget is 2~hours, 1,600 images (1,500 fixed views and 100 free-camera views), a protocol-specific simulation-step limit and up to two resets, except for a single resumed trial allocated a reduced cap (\cref{app:evaluation-protocol,tab:app-evaluation-budget}). Wall-clock time, simulation steps and image use accumulate across resets, while the verifier scores the final episode. Rendering time counts towards the wall-clock budget only when it overlaps a model request.

\noindent\textbf{Evaluation metrics.} For $N$ experiments, let $K_i$ denote the number of criteria in experiment $i$ and $k_i$ the number the agent meets. We report the complete success rate (CSR), global completion rate (GCR) and mean completion rate (MCR).

\begin{equation}
    \mathrm{CSR} = \frac{1}{N}\sum_{i=1}^{N}\1[k_i=K_i],
    \quad
    \mathrm{GCR} = \frac{\sum_{i=1}^{N}k_i}{\sum_{i=1}^{N}K_i},
    \quad
    \mathrm{MCR} = \frac{1}{N}\sum_{i=1}^{N}\frac{k_i}{K_i}.
\end{equation}
CSR is the fraction of experiments in which the agent meets every criterion. GCR gives each criterion equal weight across the full set of experiments. MCR first computes the fraction of criteria met in each experiment and then averages these fractions, giving each experiment equal weight. We report all three metrics as percentages.

%% file: figs/fig_construction.tex
\begin{figure}[t]
\centering
\includegraphics[width=\linewidth]{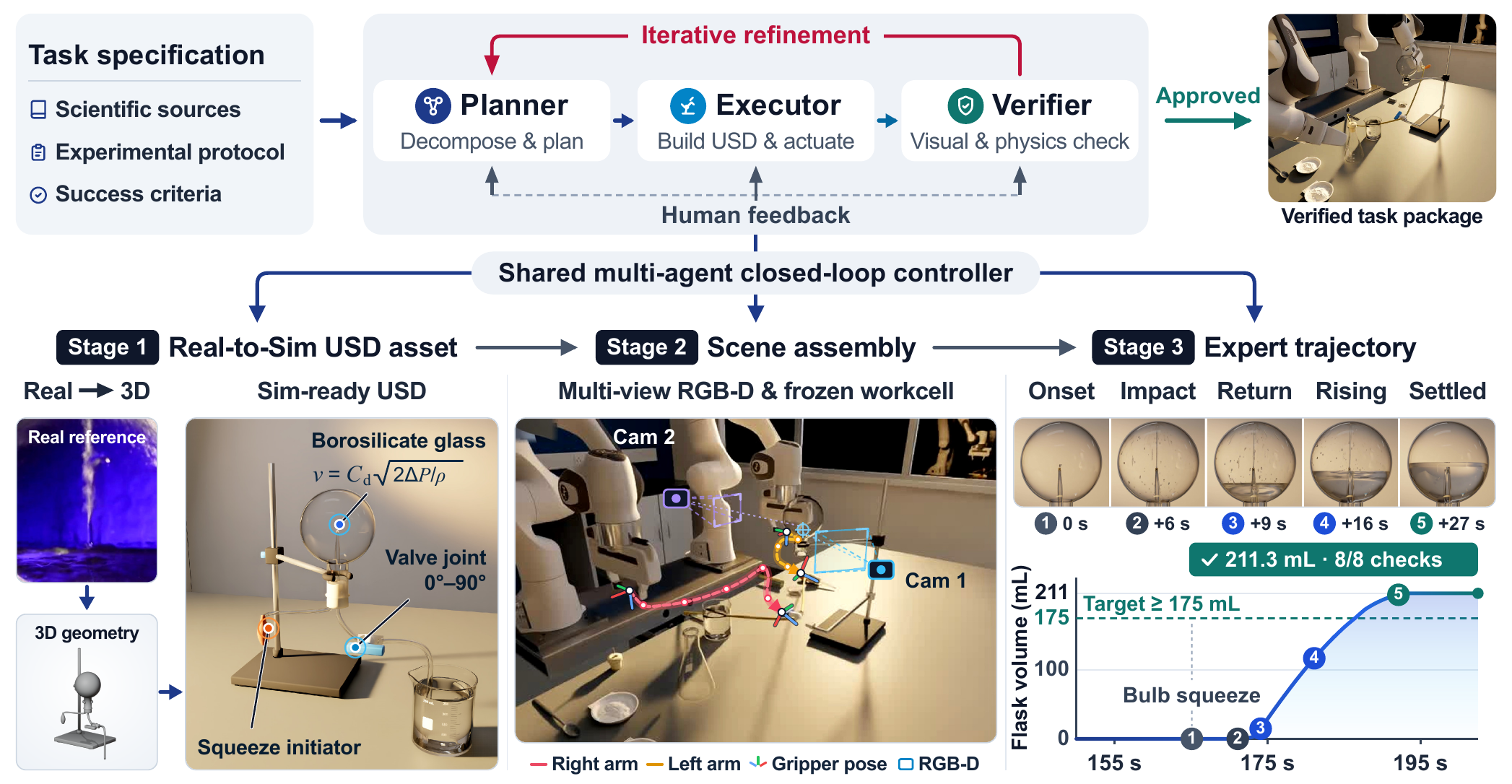}
\caption{\textbf{Multi-agent real-to-sim construction of embodied scientific experiments.} In the top controller, a shared Planner--Executor--Verifier loop with iterative refinement and human feedback yields a frozen initial scene and a 100\% deterministically replayable expert trajectory. Across the three stages (illustrated on the ammonia fountain), \textbf{Stage~1} builds a simulation-ready Universal Scene Description (USD) asset with articulated controls and orifice-flow physics ($v = C_{\mathrm{d}}\sqrt{2\Delta P/\rho}$, relating jet velocity $v$, discharge coefficient $C_{\mathrm{d}}$, pressure drop $\Delta P$ and fluid density $\rho$); \textbf{Stage~2} assembles the workcell with multi-view RGB-D camera frustums, dual-arm trajectories and 6-DoF gripper frames; and \textbf{Stage~3} aligns rollout keyframes (1--5) with the flask volume curve, confirming that the final volume exceeds the target ($\ge 175\,\mathrm{mL}$) across all 8/8 oracle checks.}
\label{fig:construction}
\end{figure}

%% file: figs/fig_apparatus.tex
\begin{figure}[t]
\centering
\definecolor{apparatusGreen}{HTML}{24E4A6}
\DeclareRobustCommand{\apparatuspill}[1]{{\setlength{\fboxsep}{1.1pt}\colorbox{apparatusGreen}{\textcolor{ink}{#1}}}}
\includegraphics[width=\linewidth]{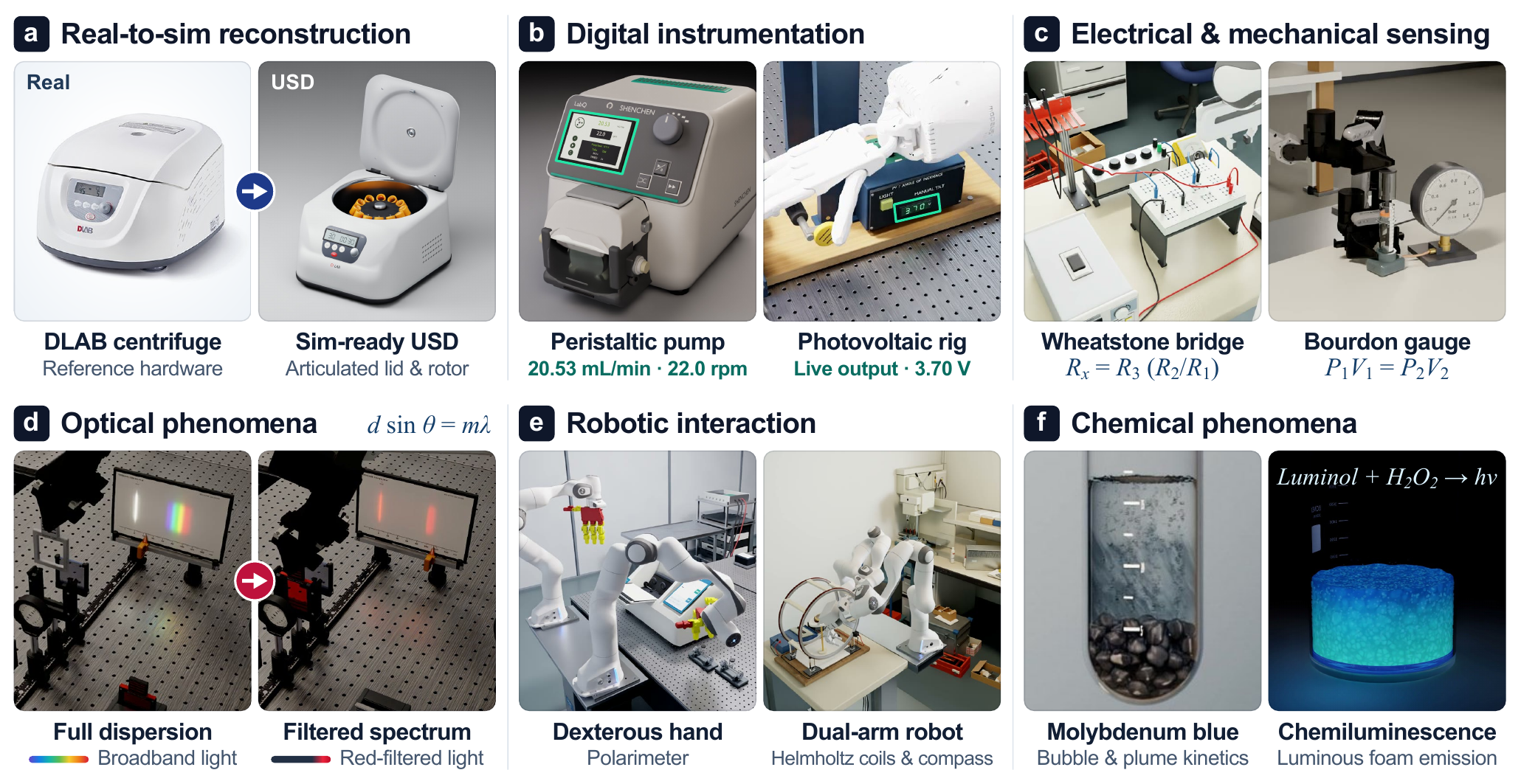}
\caption{\textbf{From real-world apparatus to interactive scientific experimentation.} \textbf{a},~Real-to-sim reconstruction from a reference centrifuge to its articulated USD model. \textbf{b},~Live digital readouts (\apparatuspill{green}~boxes) on a peristaltic pump and a photovoltaic rig. \textbf{c},~Electrical and mechanical measurement using Wheatstone bridge null balance ($R_x = R_3(R_2/R_1)$, solving unknown resistance $R_x$ from reference resistors $R_1$--$R_3$) and a Bourdon gauge verifying Boyle's law ($P_1 V_1 = P_2 V_2$). \textbf{d},~Optical grating dispersion ($d\sin\theta = m\lambda$, with grating spacing $d$, diffraction angle $\theta$, order $m$ and wavelength $\lambda$) under unfiltered broadband light versus a red narrowband filter. \textbf{e},~Robotic interaction with a dexterous hand (polarimeter) and dual-arm robot (Helmholtz coils). \textbf{f},~Chemical phenomena showing molybdenum-blue kinetics and luminol chemiluminescence ($\mathrm{Luminol}+\mathrm{H}_2\mathrm{O}_2 \to h\nu$, with emitted photon energy $h\nu$).}
\label{fig:apparatus}
\end{figure}

%% file: figs/fig_coverage.tex
\begin{figure}[t]
\centering
\definecolor{covBlue}{HTML}{17305A}
\definecolor{covTeal}{HTML}{0F6674}
\definecolor{covPlum}{HTML}{6B274C}
\DeclareRobustCommand{\covpill}[3]{{\setlength{\fboxsep}{1.1pt}\colorbox{#1}{\textcolor{#2}{#3}}}}
\includegraphics[width=\textwidth]{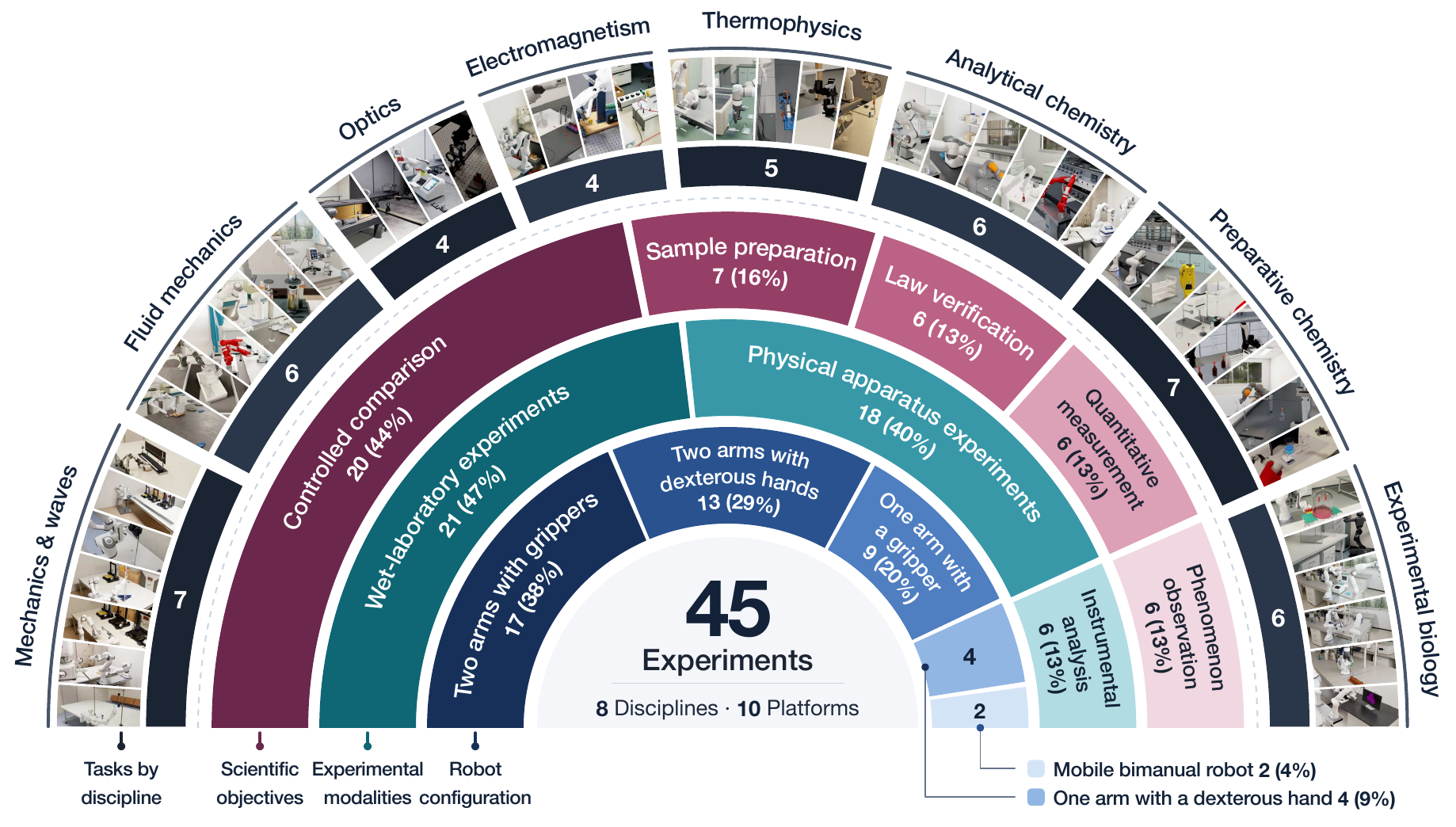}
\caption{\textbf{Scientific scope and experimental diversity in \bench{}.} Concentric arches partition all 45 experiments once per dimension across robot configuration (inner \covpill{covBlue}{white}{blue} arch), primary experimental modality (second \covpill{covTeal}{white}{teal} arch) and primary scientific objective (third \covpill{covPlum}{white}{plum} arch). Outside the dashed boundary, frozen initial workcells ($S_0$) are grouped by eight scientific disciplines and ordered clockwise by experiment ID, with inner numbers denoting discipline counts.}
\label{fig:coverage}
\end{figure}

%% file: figs/fig_eval.tex
\begin{figure}[t]
\centering
\includegraphics[width=\linewidth]{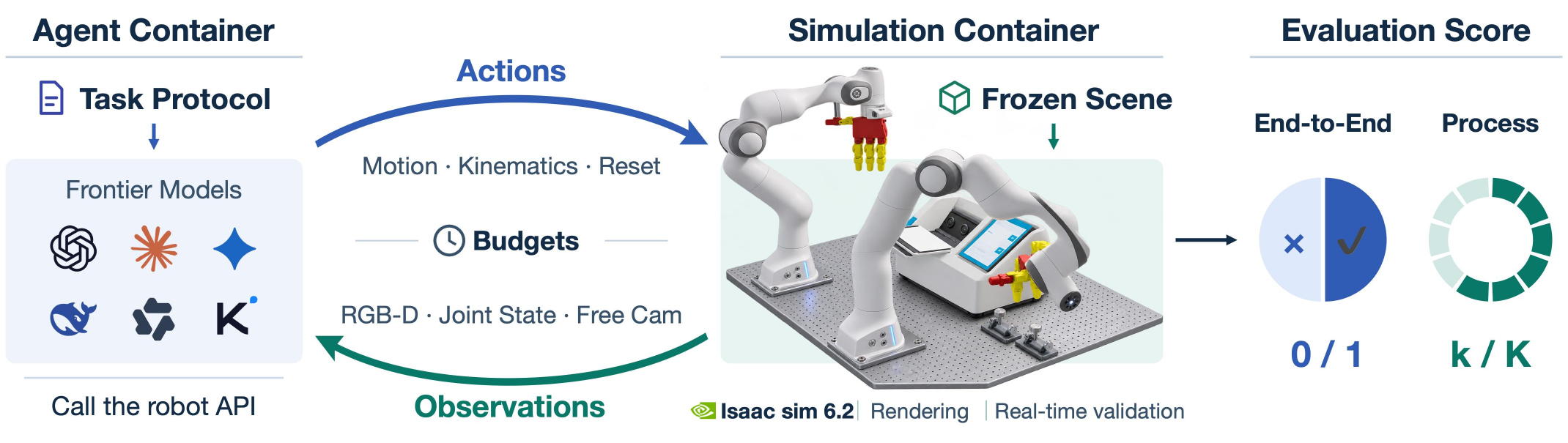}
\caption{\textbf{Evaluation framework of \bench{}.} Within an isolated dual-container loop under standardized budgets, frontier models in the agent container call the robot API to send motion, kinematics and reset commands and receive RGB-D, joint-state and free-camera (\emph{Free Cam}) observations from the frozen scene in Isaac Sim 6.2. An independent verifier outputs both a binary end-to-end score (0/1, full protocol completion) and a process score ($k/K$, $k$ satisfied out of $K$ hidden physical criteria).}
\label{fig:eval}
\end{figure}

%% file: sec/experiments.tex
\section{Experiments}\label{sec:experiments}

We evaluate eight agents on the 45 simulated experiments in \bench{} (\cref{tab:app-experiment-atlas}), running one trial per agent per experiment for 360 trials in total (\cref{tab:main}, with per-experiment results in \cref{tab:app-run-scores}). Each agent pairs a foundation model at high reasoning effort with its corresponding coding-agent harness and controls the robot by writing, running and revising programs from experimental feedback. Across model families, results reflect both model and harness, whereas models sharing Codex or Antigravity allow controlled within-harness comparisons (\cref{sec:exp-generations}). For every experiment, all agents receive the same protocol and initial state and are scored by CSR, GCR and MCR (\cref{sec:design-harness}).

\textbf{Overall results.} \mbox{GPT-6.3 Astra} leads by a wide margin, completing 26 of the 45 experiments (57.8\% CSR, 73.7\% GCR and 76.8\% MCR), the only agent to complete more than half of the protocols (\cref{tab:main}). \mbox{GPT-6.2 Astra} ranks second with 15 completed experiments (33.3\% CSR, 46.7\% GCR). Four agents (\mbox{GPT-6.2 Sol}, \mbox{Opus 5.5}, \mbox{Gemini 4 Neon} and \mbox{Gemini 4 Carbon}) each complete six or seven experiments (13.3--15.6\% CSR), whereas \mbox{DeepSeek V4.1 Flash} and \mbox{Kimi 3.1 Pro} complete one and zero, respectively. Across all 360 trials, agents complete 69 (19.2\%) spanning 29 experiments, leaving 16 protocols uncompleted by any agent (\cref{tab:exp-objectives}).

\textbf{Partial progress versus complete success.} Similar levels of partial progress can yield markedly different rates of complete success. Running in the same version of Codex, \mbox{GPT-6.2 Astra} and \mbox{GPT-6.2 Sol} achieve nearly identical global completion rates (46.7\% versus 45.0\% GCR, or 165 versus 159 of 353 criteria), yet \mbox{GPT-6.2 Astra} completes more than twice as many experiments (15 versus 7, \cref{tab:main}). Conversely, \mbox{GPT-6.2 Sol} matches \mbox{Opus 5.5} and \mbox{Gemini 4 Neon} in complete successes (seven each) despite meeting substantially more criteria (45.0\% versus 30.6\% and 28.3\% GCR). To understand why partial progress rarely converts into reliable scientific execution, we first map where completion breaks down across modalities and objectives (\cref{sec:exp-main}), then test whether correct physical operation yields valid scientific observations (\cref{sec:exp-observations}). Next, we examine unmet criteria and resource use (\cref{sec:exp-reliability}), compare performance across robot configurations (\cref{sec:exp-robots}), and measure how much pooling results across agents increases protocol coverage (\cref{sec:exp-overlap}).

\suppressfloats[t]
\input{sec/tables/exp_palette}
\input{sec/tables/tab_main}
\input{figs/fig_protocol_progress}

\Needspace{10\baselineskip}
\subsection{How capable are current agents of conducting scientific experiments?}\label{sec:exp-main}

\begin{keyfindings}
\item Most incomplete trials still make partial progress, yet converting high partial progress into full completion breaks down at the final criterion and on longer protocols.
\item Wet-laboratory experiments are the primary bottleneck across modalities, accounting for 12 of the 16 uncompleted protocols even after controlling for protocol length.
\item Across objectives, agents succeed most often on controlled comparisons and law verification, whereas sample preparation remains nearly unsolved across all eight agents.
\end{keyfindings}

\textbf{Progress in incomplete trials.} Most incomplete trials are not total failures. Agents meet at least one criterion in 186 of the 291 incomplete trials (63.9\%), reach at least half the criteria in 54 and fall only one criterion short in 19 (\cref{fig:exp-progress}). This last-mile gap explains why \mbox{GPT-6.2 Astra} and \mbox{GPT-6.2 Sol} diverge sharply in complete success despite nearly identical global scores. Both meet at least half the criteria in 23 experiments, yet \mbox{GPT-6.2 Astra} completes 15 with only two near-complete trials, whereas \mbox{GPT-6.2 Sol} completes seven and falls one criterion short in seven.

The same gap between partial progress and full completion widens sharply as protocols grow longer (\cref{app:modality-length}). From intermediate (7--9 criteria) to long protocols ($\ge 10$ criteria), mean criterion completion falls by more than half (from 37.7\% to 15.1\% MCR), whereas complete success collapses from 18.8\% to 2.8\% CSR, leaving only two successful trials out of 72.

\input{sec/tables/tab_exp_objectives}

\Needspace{7\baselineskip}
\textbf{Success across experimental modalities.} Wet-laboratory experiments account for 12 of the 16 protocols that no agent completes (\cref{tab:exp-objectives}). Across all eight agents, complete success is 9.5\% for wet-laboratory protocols (16 of 168 trials) versus 29.2\% for physical apparatus protocols (42 of 144). Half of all wet-laboratory successes come from \mbox{GPT-6.3 Astra} (eight of 21), whereas no other agent completes more than three and three agents complete none. This modality gap is not merely a length effect. Even across matched lengths (5--10 criteria), equally weighted CSR remains 25.7\% for physical apparatus versus 9.0\% for wet-laboratory protocols (\cref{app:modality-length}).

Instrumental analysis sits in between overall (22.9\%, 11 of 48 trials), with no protocol left uncompleted by all agents, yet performance is heavily concentrated in the leading agent. \mbox{GPT-6.3 Astra} completes all six protocols, whereas no other agent completes more than two (\cref{tab:exp-objectives}).

\Needspace{7\baselineskip}
\textbf{Success across scientific objectives.} Across all eight agents, at least one agent completes 16 of the 20 controlled comparisons, five of six law-verification protocols, four of six phenomenon observations and three of six quantitative measurements (\cref{tab:exp-objectives}). By contrast, sample preparation proves the hardest objective. Only \mbox{GPT-6.3 Astra} completes a single protocol (one of seven, or 1.8\% across all 56 trials), leaving six of the 16 uncompleted protocols in this category.

Controlled comparisons drive most of the gap between the top two agents. \mbox{GPT-6.3 Astra} completes 15 versus seven for \mbox{GPT-6.2 Astra}, accounting for eight of the eleven experiments separating their overall totals (\cref{tab:main,tab:exp-objectives}). By contrast, \mbox{GPT-6.2 Astra} edges ahead on law verification (five of six versus four).

\input{figs/fig_operation_observation}

\Needspace{9\baselineskip}
\subsection{What distinguishes experimental competence from manipulation competence?}\label{sec:exp-observations}

\begin{keyfindings}
\item One in five trials meeting all applicable handling, control and sample-processing requirements still lacks a required observation.
\item Equal partial scores can hide differences in scientific validity, as over half of near-complete trials miss an observation rather than an operational step.
\end{keyfindings}

\textbf{From operation to observation.} We examine the 34 protocols (272 trials) requiring both physical operation (object handling or apparatus control) and experimental observation (a process response or quantitative readout). Trials meeting all handling and control criteria are far more likely to yield all required observations (\cref{fig:exp-observations}). Agents obtain all required observations in 57 of the 81 trials that meet every handling and control criterion (70.4\%), compared with only six of the 191 trials in which at least one handling or control criterion is missed (3.1\%).

Of the 81 trials meeting all handling and control criteria, 24 (29.6\%) lack at least one required observation. To account for incomplete sample processing, we restrict the analysis to the 70 trials that also meet all applicable sample-processing criteria. Of these, 14 (20.0\%) still lack a required observation. Across 17 protocols where multiple agents meet all operation and sample-processing criteria, agents diverge on observation capture in eight (\cref{app:checkpoint-analysis}). Agent-level scores show the same dissociation, with \mbox{GPT-6.2 Sol} meeting more handling and control criteria than \mbox{GPT-6.2 Astra} (106 versus 96 of 191) yet obtaining far fewer quantitative readouts (18 versus 28 of 54, \cref{app:checkpoint-analysis}).

\textbf{Why a single missing criterion matters.} Across all 45 protocols, 19 trials fall one criterion short of completion (\cref{fig:exp-progress}). Eleven of these 19 trials (57.9\%) miss an observation (seven process responses and four quantitative readouts), whereas eight miss an operational or processing step (five object handling, two sample processing and one apparatus control, \cref{app:checkpoint-analysis}). For example, \mbox{GPT-6.2 Sol} scores eight of nine in both the pendulum and spectrophotometry experiments, but only the latter yields both required measurements (\cref{app:case-studies}). In the pendulum experiment, ten same-direction crossings span only nine of the ten periods required at the longer length, whereas in ultraviolet--visible (UV--Vis) spectrophotometry, exceeding the final cuvette-return tolerance (0.692\,mm error versus a 0.650\,mm threshold) leaves both absorbance readings and the concentration estimate intact.

\input{sec/tables/tab_exp_unfinished}

\Needspace{10\baselineskip}
\subsection{Where does experimental execution break down?}\label{sec:exp-reliability}

\begin{keyfindings}
\item On 14 of the 16 uncompleted protocols, the best single trial covers every criterion met by any agent.
\item Unmet criteria concentrate in manipulation by volume and restoration by rate, with the highest miss rates for dosing and transfer or mixing and stirring across all eight agents.
\item Most incomplete trials (81.1\%) end before timing out, and the two Gemini models account for 39 of 54 timeouts.
\end{keyfindings}

\textbf{Shared bottlenecks on uncompleted protocols.} We examine how often agents miss the same criteria across the 16 experiments that no agent completes (149 criteria in total, \cref{tab:exp-unfinished}). Across these protocols, the best single trial covers 76 criteria (51.0\%), yet pooling all eight agents adds only three criteria (79 of 149), leaving 70 criteria (47.0\%) unmet by every agent. In 14 of the 16 protocols, the best single trial already covers every criterion met by any agent. Pooling helps in only two protocols, lifting buffer preparation from eight to all nine criteria and the iodine test for starch from seven to nine of ten; for buffer preparation, every criterion is individually achievable, yet no agent satisfies all nine in a single run.

\textbf{Bottleneck stages and operations.} We group unmet criteria by stage and operation across all 45 experiments (\cref{app:checkpoint-analysis}). An unmet criterion can reflect a difficulty at that step or an earlier failure that prevents the agent from reaching it. For example, a failed transfer can leave no sample to measure. Manipulation accounts for the largest share of all unmet criteria (880 of 1,881, or 46.8\%, corresponding to a 70.1\% miss rate within this stage), whereas restoration has the highest stage-level miss rate (73.0\%, or 298 of 408, and the highest rate for five of eight agents), followed closely by observation (69.4\%) and far above preparation (49.2\%). Grouped across ten operation types, every agent misses the largest share in mixing and stirring (33.3--100\% missed), dosing and transfer (28.6--100\%), or both. These operations feature in the wet-laboratory protocols discussed in \cref{sec:exp-main}.

\textbf{Resource use and timeouts.} Wall-clock timeouts do not explain most failures overall (\cref{sec:exp-budgets}). Of the 291 incomplete trials, 236 (81.1\%) end before reaching the 2-hour time limit or the simulation-step limit (54 time out and only one exhausts simulation steps), and agents exhaust both allowed resets in 186 incomplete trials without recovering.

Timeouts cluster in two agent configurations. \mbox{Gemini 4 Carbon} and \mbox{Gemini 4 Neon} account for 39 of the 54 timeouts (23 and 16, respectively), with median wall-clock times of 120.0 and 114.7\,min versus 22.3--88.7\,min for the other six models (\cref{app:execution-behaviour,sec:exp-budgets,app:capabilities}). Both Gemini models generate more output tokens per trial than the leading agent (medians 248.8k and 205.1k versus 19.0k for \mbox{GPT-6.3 Astra}) while requesting among the fewest visual observations (158 and 151 image frames versus 300--458 for the GPT models). These comparisons span different models and harnesses, so they cannot isolate the effect of deliberation time on visual inspection.

\input{figs/fig_robot_comparison}
\suppressfloats[t]
\input{sec/tables/tab_exp_robots}

\Needspace{13\baselineskip}
\subsection{How does agent performance vary across robot configurations?}\label{sec:exp-robots}

\begin{keyfindings}
\item \mbox{GPT-6.3 Astra} leads all four grouped robot configurations, while every agent drops in MCR from single-arm to dual-arm dexterous-hand protocols.
\item With grippers, single- versus dual-arm performance splits across agents, and the mix of experimental modalities differs between groups.
\end{keyfindings}

\textbf{Grouping and interpretation.} We group the five robot configurations (\cref{fig:coverage}) into four categories by arm count and end effector (\cref{fig:exp-robots,tab:exp-robots}), combining the two mobile bimanual protocols with the 17 fixed dual-arm gripper protocols ($n=19$). Because each configuration is matched to a protocol's reach, precision and coordination needs rather than assigned at random (\cref{sec:design-scene}), these comparisons cannot separate the effect of robot configuration from that of task composition. Across all four groups, \mbox{GPT-6.3 Astra} achieves the highest CSR (47.4--75.0\%, tying \mbox{GPT-6.2 Astra} on single-arm dexterous hands) and MCR (71.7--89.1\%).

\Needspace{4\baselineskip}
\textbf{Dexterous hands.} All eight agents have lower MCR on dual-arm ($n=13$) than on single-arm ($n=4$) dexterous-hand protocols (\cref{tab:exp-robots}). \mbox{GPT-6.3 Astra} and \mbox{GPT-6.2 Astra} each complete three of four single-arm protocols (89.1\% and 75.0\% MCR), but on dual-arm protocols \mbox{GPT-6.3 Astra} completes eight of 13 (61.5\% CSR, 78.4\% MCR) whereas \mbox{GPT-6.2 Astra} drops to four of 13 (30.8\% CSR, 49.3\% MCR). Each of the remaining six agents completes at most two of the 13 dual-arm dexterous-hand protocols (0.0--15.4\% CSR and 10.8--35.9\% MCR).

\textbf{Grippers.} With grippers, the single- versus dual-arm pattern splits across agents. Five agents achieve higher MCR with two arms (for example, \mbox{GPT-6.2 Astra} rises from 42.1\% to 58.1\% and \mbox{GPT-6.2 Sol} from 48.0\% to 57.8\%), whereas three drop (including \mbox{GPT-6.3 Astra}, from 79.9\% to 71.7\%, and \mbox{Opus 5.5}, from 42.6\% to 26.7\%, \cref{tab:exp-robots}). The groups also differ in task composition. Wet-laboratory tasks make up a larger share of single-arm gripper protocols (six of nine, versus 10 of 19 for dual-arm grippers). Across the nine single-arm gripper protocols, \mbox{GPT-6.3 Astra} completes six (66.7\% CSR), whereas no other agent completes more than one (0.0--11.1\% CSR).

\input{figs/fig_experiment_overlap}
\input{sec/tables/tab_exp_combinations}

\Needspace{9\baselineskip}
\subsection{Do different agents succeed on the same experiments?}\label{sec:exp-overlap}

\begin{keyfindings}
\item \mbox{GPT-6.3 Astra} completes 26 of 45 protocols. Pooling results from all eight agents' independent trials increases coverage to just 29.
\item Results from just three agents account for all 29 completed protocols. \mbox{GPT-6.3 Astra} alone accounts for 63 of the 72 criteria satisfied by only one agent.
\end{keyfindings}

\textbf{Overlap and concentration.} Of the 29 experiments completed by at least one agent, ten are solved by a single agent, ten by two and nine by three to six agents. No protocol is completed by seven or all eight agents (\cref{fig:exp-overlap}b). Sole successes are heavily concentrated, with \mbox{GPT-6.3 Astra} accounting for eight of the ten and \mbox{GPT-6.2 Astra} (Boyle's law) and \mbox{Opus 5.5} (pendulum) accounting for one each (\cref{fig:exp-overlap}a).

\textbf{Minimal covering set.} We pool results from independent trials, counting each completed protocol once (\cref{tab:exp-combinations}). \mbox{GPT-6.3 Astra} completes 26 of 45 protocols (57.8\%). \mbox{GPT-6.2 Astra} completes two additional experiments, Boyle's law and gas volume measurement, raising coverage to 28 (62.2\%, +4.4 percentage points, pp). \mbox{Gemini 4 Carbon} also completes gas volume measurement (\cref{tab:app-run-scores}). Only \mbox{Opus 5.5} completes the pendulum experiment (+2.2\,pp). The pooled results of the two Astra agents and \mbox{Opus 5.5} cover all 29 completed protocols (64.4\%, +6.7\,pp). Each has at least one unique success, so no pair suffices.

\textbf{Criterion-level contributions.} The same concentration persists at the criterion level (\cref{app:unique-evidence}). Across all 353 criteria, 72 are met by a single agent alone, and \mbox{GPT-6.3 Astra} accounts for 63 of them (87.5\%), including 30 of the 38 unique criteria on the 16 uncompleted protocols. The other seven agents account for only nine unique criteria, comprising eight on uncompleted protocols (\mbox{GPT-6.2 Astra} and \mbox{GPT-6.2 Sol} with three each, and \mbox{Gemini 4 Carbon} and \mbox{Gemini 4 Neon} with one each) plus one by \mbox{Opus 5.5}. Distinct partial capabilities outside the leading agent therefore remain sparse.

\Needspace{15\baselineskip}

%% file: sec/tables/exp_palette.tex
\definecolor{expMetLight}{HTML}{89BDC9}
\definecolor{expMetDark}{HTML}{306778}
\definecolor{expMissLight}{HTML}{F5B5A2}
\definecolor{expMissDark}{HTML}{A53827}
\newcommand{\expShade}[3]{%
  \ifdim\fpeval{#1}pt>60pt
    \cellcolor{exp#2Dark!\fpeval{round(((#1)-60)*2.5)}!exp#2Light}%
  \else
    \cellcolor{exp#2Light!\fpeval{round((#1)*5/3)}}%
  \fi
  \ifdim\fpeval{#1}pt>#3pt\color{white}\else\color{black}\fi}
\newcommand{\expMet}[1]{\expShade{#1}{Met}{89.7}}
\newcommand{\expMiss}[1]{\expShade{#1}{Miss}{89.3}}

%% file: sec/tables/tab_main.tex
\begin{table}[t]
\centering
\caption{\textbf{Overall agent performance across 45 experiments.} Each agent runs one trial per experiment using its coding harness (\emph{Harness}) at high reasoning effort (\emph{Effort}). Parentheses show raw counts out of 45 experiments or 353 total criteria, and bold marks column maxima.}
\label{tab:main}
\sffamily\fontsize{8.6}{10.1}\selectfont
\renewcommand{\arraystretch}{1.26}
\setlength{\tabcolsep}{2pt}
\begin{tabular*}{\linewidth}{@{\extracolsep{\fill}}llcccc@{}}
\toprule
\textbf{Model} & \textbf{Harness} & \textbf{Effort} & \textbf{CSR (\%)} & \textbf{GCR (\%)} & \textbf{MCR (\%)} \\
\midrule
GPT-6.3 Astra & Codex 0.177.1 & High & \textbf{57.8\,(26/45)} & \textbf{73.7\,(260/353)} & \textbf{76.8} \\
GPT-6.2 Astra & Codex 0.177.1 & High & 33.3\,(15/45) & 46.7\,(165/353) & 53.8 \\
GPT-6.2 Sol & Codex 0.177.1 & High & 15.6\,(7/45) & 45.0\,(159/353) & 49.3 \\
Opus 5.5 & Claude Code 2.1.341 & High & 15.6\,(7/45) & 30.6\,(108/353) & 35.0 \\
Gemini 4 Carbon & Antigravity 1.5.30 & High & 13.3\,(6/45) & 23.2\,(82/353) & 26.8 \\
Gemini 4 Neon & Antigravity 1.5.30 & High & 15.6\,(7/45) & 28.3\,(100/353) & 33.0 \\
Kimi 3.1 Pro & Kimi Code 2.9.0 & High & 0.0\,(0/45) & 7.6\,(27/353) & 7.8 \\
DeepSeek V4.1 Flash & DeepSeek Harness 0.2.3-alpha.3 & High & 2.2\,(1/45) & 11.9\,(42/353) & 14.3 \\
\bottomrule
\end{tabular*}
\end{table}

%% file: figs/fig_protocol_progress.tex
\begin{figure}[t]
\centering
\includegraphics[width=\linewidth]{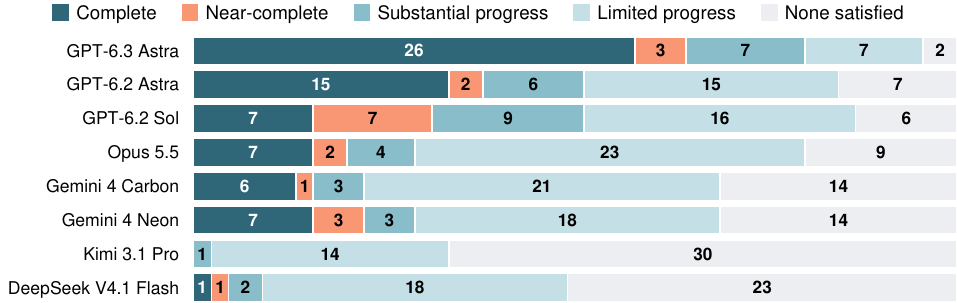}
\caption{\textbf{Procedural progress across 45 experiments per agent.} Numbers indicate trial counts. In each trial, the agent satisfied all criteria (\mbox{\emph{Complete}}), all but one (\mbox{\emph{Near-complete}}), at least half with two or more unsatisfied (\mbox{\emph{Substantial progress}}), at least one but fewer than half (\mbox{\emph{Limited progress}}), or none (\mbox{\emph{None satisfied}}).}
\label{fig:exp-progress}
\end{figure}

%% file: sec/tables/tab_exp_objectives.tex
\begin{table}[t]
\centering
\caption{\textbf{Completed experiments by modality and scientific objective.} Both sections partition all 45 experiments, with $n$ denoting the category size. For each agent, the table reports the number of completed experiments. Darker shading indicates a higher completion rate within each category (count divided~by~$n$). \emph{No agent} counts protocols not completed by any of the eight agents.}
\label{tab:exp-objectives}
\sffamily\fontsize{8.55}{10.2}\selectfont
\setlength{\tabcolsep}{2.1pt}
\renewcommand{\arraystretch}{1.17}
\newcommand{\exphead}[1]{{\bfseries\renewcommand{\arraystretch}{0.96}\begin{tabular}[c]{@{}c@{}}#1\end{tabular}}}
\newcommand{\expval}[2]{\expMet{100*#1/#2}#1}
\newcommand{\expcounts}[9]{#1 & \expval{#2}{#1} & \expval{#3}{#1} & \expval{#4}{#1} & \expval{#5}{#1} & \expval{#6}{#1} & \expval{#7}{#1} & \expval{#8}{#1} & \expval{#9}{#1}}
\begin{tabular*}{\linewidth}{@{\extracolsep{\fill}}lc*{8}{c}c@{}}
\toprule
\textbf{Category} & $n$ & \exphead{GPT-6.3\\Astra} & \exphead{GPT-6.2\\Astra} & \exphead{GPT-6.2\\Sol} & \exphead{Opus\\5.5} & \exphead{Gemini 4\\Carbon} & \exphead{Gemini 4\\Neon} & \exphead{Kimi\\3.1 Pro} & \exphead{DeepSeek\\V4.1 Flash} & \exphead{No\\agent} \\
\midrule
\multicolumn{11}{@{}l}{\bfseries\itshape Experimental modality} \\
Physical apparatus & \expcounts{18}{12}{10}{4}{6}{5}{4}{0}{1} & 4 \\
Wet laboratory & \expcounts{21}{8}{3}{2}{0}{1}{2}{0}{0} & 12 \\
Instrumental analysis & \expcounts{6}{6}{2}{1}{1}{0}{1}{0}{0} & 0 \\
\midrule
\multicolumn{11}{@{}l}{\bfseries\itshape Scientific objective} \\
Controlled comparison & \expcounts{20}{15}{7}{4}{4}{3}{3}{0}{0} & 4 \\
Law verification & \expcounts{6}{4}{5}{2}{2}{2}{2}{0}{0} & 1 \\
Phenomenon observation & \expcounts{6}{4}{1}{1}{1}{0}{2}{0}{1} & 2 \\
Quantitative measurement & \expcounts{6}{2}{2}{0}{0}{1}{0}{0}{0} & 3 \\
Sample preparation & \expcounts{7}{1}{0}{0}{0}{0}{0}{0}{0} & 6 \\
\bottomrule
\end{tabular*}
\end{table}

%% file: figs/fig_operation_observation.tex
\begin{figure}[t]
\centering
\includegraphics[width=\linewidth]{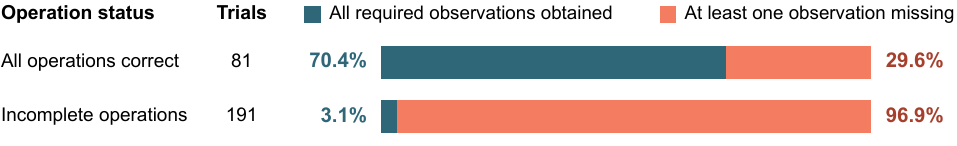}
\caption{\textbf{Correct apparatus operation does not guarantee successful observation.} Across 34 experiments, eight agents ran 272 trials. They obtained all required observations in 57 of 81 trials (70.4\%) when they satisfied all handling and control criteria, compared with 6 of 191 trials (3.1\%) when they missed at least one such criterion.}
\label{fig:exp-observations}
\end{figure}

%% file: sec/tables/tab_exp_unfinished.tex
\begin{table}[t]
\centering
\caption{\textbf{Criterion coverage across the 16 uncompleted experiments.} For each protocol not completed by any agent, $K$ denotes the total number of evaluation criteria. \emph{Best} is the highest criterion count satisfied in a single trial. \emph{Combined} pools the results of all eight agents, counting each satisfied criterion only once.}
\label{tab:exp-unfinished}
\sffamily\fontsize{8.6}{10.1}\selectfont
\setlength{\tabcolsep}{2.2pt}
\renewcommand{\arraystretch}{1.19}
\begin{tabular*}{\linewidth}{@{\extracolsep{\fill}}lccc@{\hspace{20pt}}lccc@{}}
\toprule
\bfseries Experiment & $K$ & \bfseries Best & \bfseries Combined & \bfseries Experiment & $K$ & \bfseries Best & \bfseries Combined \\
\midrule
Buffer preparation & 9 & 8 & 9 & Volumetric saline & 16 & 9 & 9 \\
Sugar dissolution & 7 & 6 & 6 & Galvanic cell & 6 & 3 & 3 \\
Hydraulic pistons & 6 & 5 & 5 & Culture plate retrieval & 10 & 3 & 3 \\
Density by displacement & 10 & 8 & 8 & Wheatstone bridge & 12 & 3 & 3 \\
Ammonia fountain & 8 & 6 & 6 & Centrifugal separation & 17 & 3 & 3 \\
Luminol emission & 7 & 5 & 5 & Acid--base titration & 6 & 1 & 1 \\
Iodine test for starch & 10 & 7 & 9 & Floating-body stability & 7 & 1 & 1 \\
Saline by mass fraction & 10 & 7 & 7 & Silicic acid preparation & 8 & 1 & 1 \\
\bottomrule
\end{tabular*}
\end{table}

%% file: figs/fig_robot_comparison.tex
\begin{figure}[t]
\centering
\includegraphics[width=\linewidth]{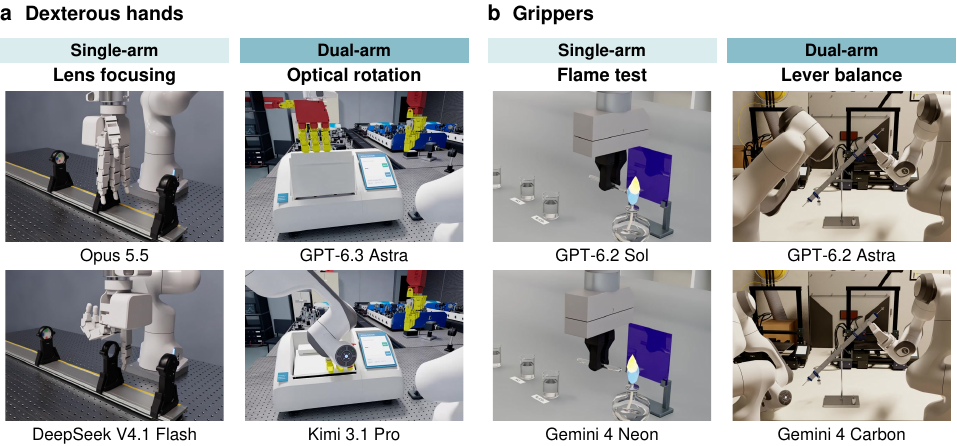}
\caption{\textbf{Representative tasks across robot configurations.} Each column shows execution snapshots from two agents (top and bottom rows) on the same protocol across single-arm and dual-arm setups using multi-finger dexterous hands (\textbf{a}, lens focusing and optical rotation) or parallel-jaw grippers (\textbf{b}, flame test and lever balance).}
\label{fig:exp-robots}
\end{figure}

%% file: sec/tables/tab_exp_robots.tex
\begin{table}[t]
\centering
\caption{\textbf{Agent performance by robot configuration.} The four groups partition all 45 experiments ($n$ per group, with dual-arm grippers combining fixed dual-arm and two mobile bimanual protocols). Darker cell shading indicates higher scores, and bold marks column maxima, including ties.}
\label{tab:exp-robots}
\sffamily\fontsize{8.7}{10.4}\selectfont
\setlength{\tabcolsep}{2pt}
\renewcommand{\arraystretch}{1.25}
\newcolumntype{J}[1]{>{\centering\arraybackslash}m{#1}}
\begin{tabular*}{\linewidth}{@{\extracolsep{\fill}}l*{8}{J{41pt}}@{}}
\toprule
\multirow{3}{*}{\textbf{Agent}} & \multicolumn{4}{c}{\bfseries Dexterous hands} & \multicolumn{4}{c}{\bfseries Grippers} \\
\cmidrule(lr){2-5}\cmidrule(lr){6-9}
 & \multicolumn{2}{c}{Single-arm ($n=4$)} & \multicolumn{2}{c}{Dual-arm ($n=13$)} & \multicolumn{2}{c}{Single-arm ($n=9$)} & \multicolumn{2}{c}{Dual-arm ($n=19$)} \\
\cmidrule(lr){2-3}\cmidrule(lr){4-5}\cmidrule(lr){6-7}\cmidrule(lr){8-9}
 & CSR\,(\%) & MCR\,(\%) & CSR\,(\%) & MCR\,(\%) & CSR\,(\%) & MCR\,(\%) & CSR\,(\%) & MCR\,(\%) \\
\midrule
GPT-6.3 Astra & \expMet{75.0}\bfseries 75.0 & \expMet{89.1}\bfseries 89.1 & \expMet{61.5}\bfseries 61.5 & \expMet{78.4}\bfseries 78.4 & \expMet{66.7}\bfseries 66.7 & \expMet{79.9}\bfseries 79.9 & \expMet{47.4}\bfseries 47.4 & \expMet{71.7}\bfseries 71.7 \\
GPT-6.2 Astra & \expMet{75.0}\bfseries 75.0 & \expMet{75.0}75.0 & \expMet{30.8}30.8 & \expMet{49.3}49.3 & \expMet{11.1}11.1 & \expMet{42.1}42.1 & \expMet{36.8}36.8 & \expMet{58.1}58.1 \\
GPT-6.2 Sol & \expMet{25.0}25.0 & \expMet{58.3}58.3 & \expMet{0.0}0.0 & \expMet{35.0}35.0 & \expMet{11.1}11.1 & \expMet{48.0}48.0 & \expMet{26.3}26.3 & \expMet{57.8}57.8 \\
Opus 5.5 & \expMet{50.0}50.0 & \expMet{54.2}54.2 & \expMet{7.7}7.7 & \expMet{35.9}35.9 & \expMet{11.1}11.1 & \expMet{42.6}42.6 & \expMet{15.8}15.8 & \expMet{26.7}26.7 \\
Gemini 4 Carbon & \expMet{25.0}25.0 & \expMet{41.7}41.7 & \expMet{15.4}15.4 & \expMet{22.4}22.4 & \expMet{0.0}0.0 & \expMet{21.7}21.7 & \expMet{15.8}15.8 & \expMet{29.0}29.0 \\
Gemini 4 Neon & \expMet{25.0}25.0 & \expMet{54.2}54.2 & \expMet{15.4}15.4 & \expMet{32.7}32.7 & \expMet{11.1}11.1 & \expMet{35.2}35.2 & \expMet{15.8}15.8 & \expMet{27.8}27.8 \\
Kimi 3.1 Pro & \expMet{0.0}0.0 & \expMet{12.5}12.5 & \expMet{0.0}0.0 & \expMet{10.8}10.8 & \expMet{0.0}0.0 & \expMet{5.0}5.0 & \expMet{0.0}0.0 & \expMet{6.1}6.1 \\
DeepSeek V4.1 Flash & \expMet{25.0}25.0 & \expMet{50.0}50.0 & \expMet{0.0}0.0 & \expMet{11.4}11.4 & \expMet{0.0}0.0 & \expMet{5.3}5.3 & \expMet{0.0}0.0 & \expMet{13.0}13.0 \\
\bottomrule
\end{tabular*}
\end{table}

%% file: figs/fig_experiment_overlap.tex
\begin{figure}[t]
\centering
\definecolor{ovPink}{HTML}{CF638C}
\definecolor{ovBlue}{HTML}{274E8C}
\definecolor{ovGray}{HTML}{C0BEC5}
\DeclareRobustCommand{\ovpill}[3]{{\setlength{\fboxsep}{1.1pt}\colorbox{#1}{\textcolor{#2}{#3}}}}
\includegraphics[width=\linewidth]{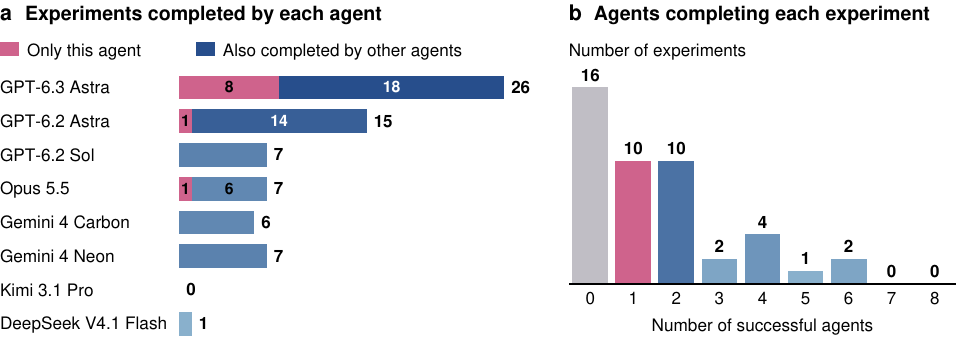}
\caption{\textbf{Overlap of completed experiments across agents.} \textbf{a},~Completed experiments per agent partitioned into sole successes (\ovpill{ovPink}{white}{pink}, completed only by that agent) and shared successes (\ovpill{ovBlue}{white}{blue}, also completed by other agents), with segment counts inside bars and bold totals on the right. \textbf{b},~Distribution of all 45 experiments by the number of successful agents (0--8), distinguishing protocols completed by no agent (\ovpill{ovGray}{ink}{gray}), one agent (\ovpill{ovPink}{white}{pink}) or multiple agents (\ovpill{ovBlue}{white}{blue}). Counts appear above the bars.}
\label{fig:exp-overlap}
\end{figure}

%% file: sec/tables/tab_exp_combinations.tex
\begin{table}[t]
\centering
\caption{\textbf{Experiment coverage across independent agent trials.} Each agent performs all 45 experiments independently. \emph{Coverage} reports the percentage of experiments completed by \mbox{GPT-6.3 Astra} or at least one of the listed agents, counting each experiment only once. \emph{Gain} indicates the increase in percentage points (pp) relative to \mbox{GPT-6.3 Astra} alone. \emph{Additional experiments} lists experiments completed by the listed agents but not by \mbox{GPT-6.3 Astra}.}
\label{tab:exp-combinations}
\sffamily\fontsize{8.4}{9.9}\selectfont
\setlength{\tabcolsep}{2.2pt}
\renewcommand{\arraystretch}{1.19}
\begin{tabular*}{\linewidth}{@{\extracolsep{\fill}}lccl@{}}
\toprule
\bfseries Other agents & \bfseries Coverage (\%) & \bfseries Gain (pp) & \bfseries Additional experiments \\
\midrule
None & 57.8 (26/45) & -- & -- \\
GPT-6.2 Astra & 62.2 (28/45) & +4.4 & Gas volume, Boyle's law \\
Opus 5.5 & 60.0 (27/45) & +2.2 & Pendulum \\
GPT-6.2 Astra and Opus 5.5 & 64.4 (29/45) & +6.7 & Pendulum, gas volume, Boyle's law \\
All seven other agents & 64.4 (29/45) & +6.7 & Pendulum, gas volume, Boyle's law \\
\bottomrule
\end{tabular*}
\end{table}

%% file: sec/related.tex
\section{Related work}\label{sec:related}

\paragraph{Embodied agents and code as action.}
Simulation environments provide the core infrastructure for studying physical interaction, perception and control~\cite{todorov2012mujoco,kolve2017ai2thor,mo2019partnet,savva2019habitat,xiang2020sapien,zhu2020robosuite,coumans2022pybullet,szot2023habitat3}, and have enabled robotic benchmarks spanning elementary manipulation, language-conditioned control and generalist policy learning~\cite{yu2019metaworld,james2020rlbench,shridhar2020alfred,shridhar2022cliport,mees2022calvin,reed2022gato,shridhar2022peract,gu2023maniskill2,liu2023libero,li2024behavior,brohan2023rt1,brohan2023rt2,chi2023diffusion,zhao2023act,bousmalis2023robocat,gervet2023rvt,jiang2023vima,nasiriany2024robocasa,octo2024,kim2024openvla,black2024pi0,oxe2024,zhang2024vlabench,chen2025robotwin,chen2026robodojo}; yet most focus on household or tabletop chores rather than multi-step scientific procedures requiring quantitative control. In parallel, executable programs increasingly connect agentic reasoning and tool use~\cite{yao2023react,shinn2023reflexion,yao2023tree,schick2023toolformer} to both digital workspaces~\cite{deng2023mind2web,mialon2023gaia,zhou2023webarena,liu2023agentbench,xie2024osworld,jimenez2024swebench,yang2024sweagent,wang2024openhands,terminalbench2026} and robotic manipulation~\cite{ahn2022saycan,huang2022inner,huang2022zeroshot,liang2023code,singh2023progprompt,huang2023voxposer,song2023llmplanner,driess2023palme,wang2023voyager}. Recent benchmarks such as CaP-X~\cite{fu2026capx}, EmbodiedSWE~\cite{you2026embodiedswe}, CodeActionBench~\cite{lyu2026codeactionbench}, Embodied First Exam~\cite{wang2026efe} and RobotWorld~\cite{yang2026robotworld} formalize programmatic robot evaluation; \bench{} complements these efforts by testing how coding agents translate scientific protocols into quantitative experimental execution.
\looseness=-1

\paragraph{AI scientists and laboratory automation.}
Computational scientific agents evaluate domain reasoning, biological protocols, reproducibility and automated research~\cite{wang2022scienceworld,laurent2024labbench,siegel2024corebench,huang2024mlagentbench,lu2024aiscientist,mirza2024chembench,majumder2025discoverybench,chen2024scienceagentbench,chan2024mlebench,roohani2025biodiscovery,yamada2025aiscientistv2,waters2026composite,wang2026naturebench}. In physical laboratories, robotic chemists, synthesis platforms and self-driving labs integrate experimentation, characterization and closed-loop optimization~\cite{granda2018controlling,coley2019robotic,steiner2019chemputer,burger2020mobile,macleod2020selfdriving,flores2022materials,stach2021autonomous,szymanski2023alab,volk2023alphaflow,abolhasani2023rise,tom2024selfdriving}, and recent systems pair language models with laboratory tools~\cite{jablonka2023fourteen,boiko2023autonomous,bran2024chemcrow}. Because physical automation typically relies on bespoke interfaces, how general-purpose agents autonomously execute full protocols in embodied environments remains largely untested.
\looseness=-1

\paragraph{Embodied scientific experimentation.}
Recent laboratory simulators pair functional apparatus with robotic workflows, including LabUtopia~\cite{li2025labutopia} and Labimus~\cite{wu2026labimus} in chemistry and AutoBio~\cite{lan2025autobio}, Pipette~\cite{liu2026pipette} and DexBioLab~\cite{wu2026autobioplus} in biology. However, these suites target single disciplines, do not natively evaluate autonomous coding agents and provide limited coupled process modeling or physics-grounded verification (\cref{tab:positioning}). \bench{} addresses these gaps across eight disciplines by evaluating coding agents on end-to-end protocols coupling manipulation, quantitative control and scientific observation.
\looseness=-1

Drawing on work in scientific reproducibility~\cite{ioannidis2005false,nosek2015promoting,baker2016reproducibility,errington2021replicability,gebru2021datasheets} and benchmark fragility~\cite{recht2019imagenet,dehghani2021benchmark,sainz2023contamination}, \bench{} isolates reproducible initial states from private verification. Functional apparatus and process models let an independent verifier score physical states, instrument readouts and intermediate criteria apart from agent-reported outcomes (\cref{tab:positioning}).

\input{sec/tables/tab_positioning}

%% file: sec/tables/tab_positioning.tex
\begin{table}[t]
\centering
\caption{\textbf{Comparison of \bench{} with recent simulation benchmarks.} Horizontal rules separate general-purpose benchmarks (top), laboratory benchmarks (middle) and \bench{} (bottom). \emph{Agent} marks native evaluation of coding agents controlling robots. \emph{Embodiments} lists fixed-base arms (\emph{Arm}), dexterous hands (\emph{Dex.}) and mobile bases (\emph{Mob.}). \emph{Fluid} and \emph{Sci.\ Proc.} (scientific process models) denote simulated liquids and coupled physical--chemical dynamics. \emph{Step Verif.} (step-level verification) marks physics-grounded intermediate criteria. \emph{Fidelity} and \emph{Horizon} qualitatively compare apparatus realism and task length (\yes{} supported, \pp{} partial, \no{} absent).}
\label{tab:positioning}
\sffamily\footnotesize
\setlength{\tabcolsep}{3.6pt}
\resizebox{\textwidth}{!}{%
\begin{tabular}{@{}l l c l c c c l l@{}}
\toprule
\textbf{Work} & \textbf{Scope} & \textbf{Agent} & \textbf{Embodiments} & \textbf{Fluid} & \textbf{Sci.\ Proc.} & \textbf{Step Verif.} & \textbf{Fidelity} & \textbf{Horizon} \\
\midrule
RoboTwin 2.0 \cite{chen2025robotwin} & General (Table) & \no & Dual-arm & \no & \no & \no & Medium & Short \\
CaP-X \cite{fu2026capx} & General (Mixed) & \yes & Arm / Mob. & \no & \no & \no & Low & Medium \\
EFE \cite{wang2026efe} & General (Mixed) & \yes & Diverse & \yes & \no & \pp & Medium & Medium \\
RobotWorld \cite{yang2026robotworld} & General (Mixed) & \yes & Diverse & \yes & \no & \no & Low & Medium \\
\midrule
LabUtopia \cite{li2025labutopia} & Lab (Chemistry) & \no & Arm / Mob. & \yes & \pp & \pp & Medium & Medium \\
AutoBio \cite{lan2025autobio} & Lab (Biology) & \no & Arm / Dex. & \pp & \no & \no & Medium & Medium \\
DexBioLab \cite{wu2026autobioplus} & Lab (Biology) & \no & Arm / Dex. & \no & \no & \no & Medium & Medium \\
Labimus \cite{wu2026labimus} & Lab (Chemistry) & \no & Humanoid & \no & \no & \pp & Medium & Medium \\
Pipette \cite{liu2026pipette} & Lab (Biology) & \no & Single-arm & \no & \no & \no & Medium & Short \\
\midrule
\rowcolor{panel}
\textbf{\bench{}} & \textbf{Lab (8 disciplines)} & \yes & \textbf{Arm / Dex.\ / Mob.} & \yes & \yes & \yes & \textbf{High} & \textbf{Long} \\
\bottomrule
\end{tabular}}
\end{table}

%% file: sec/conclusion.tex
\section{Conclusion and discussion}\label{sec:conclusion}

We introduced \bench{}, an embodied benchmark of 45 simulated experiments across eight scientific disciplines that evaluates autonomous agents jointly on procedural execution and physical scientific evidence. Across eight frontier agents, the leading system achieves a 57.8\% complete success rate (26 of 45 experiments, including 15 of 20 controlled comparisons). Sixteen protocols remain incomplete across all eight agents in this evaluation, and pooling results from all eight systems adds no criteria beyond the best single trial in 14 of those 16 protocols. Wet-laboratory experiments account for 12 of the uncompleted tasks, and only one of the seven sample-preparation protocols is completed.

Moreover, experimental competence cannot be reduced to manipulation competence. Even when agents satisfy every object-handling and apparatus-control criterion on protocols requiring observations, 24 of 81 trials (29.6\%) still miss a required observation. This gap persists in 14 of the 70 trials (20.0\%) that also satisfy all applicable sample-processing criteria. The scientific consequences depend on which criterion is missed. For example, two GPT-6.2 Sol trials both score eight out of nine. One falls a crossing short of the prescribed pendulum measurement, while the other yields a correct concentration estimate before the agent returns the cuvette just outside the allowed tolerance.

\textbf{Implications for autonomous scientific discovery.} These findings point to three design priorities for autonomous scientific agents. First, epistemic verification must sit inside the control loop: agents should monitor whether steady-state windows, paired baselines and unobstructed readouts actually hold rather than assuming an actuated step succeeded. Second, the two configurations with the most timeouts also generate more text and request fewer images than the leading agent. This pattern motivates testing how agents should divide a fixed time budget between deliberation and visual inspection. Third, closing the gap between computational AI scientists and physical laboratories requires moving beyond rigid pick-and-place skills toward closed-loop handling of fluids, particulates, glassware and coordinated bimanual manipulation.

\textbf{Limitations.} Several limitations qualify these findings. Although \bench{} spans 45 protocols across eight disciplines, its current task scale remains modest and leaves some subgroups small. Because the benchmark provides the scientific question and written protocol and runs one trial per agent per protocol, it evaluates single-run execution rather than experimental design or run-to-run variance. In addition, cross-family results couple models with their harnesses, robot configurations are matched to tasks rather than randomized, and simulated workcells cannot capture the full calibration drift, contact uncertainty, sensor noise and chemical complexity of physical laboratories.

\textbf{Future work.} Addressing these gaps points to three priorities. First, we plan to continue scaling \bench{} across more disciplines, apparatus and wet-laboratory workflows while adding repeated trials under varied initial conditions and open-ended experimental design tasks. Second, overcoming the shared bottlenecks identified here requires stronger closed-loop dosing, transfer and mixing, better bimanual dexterous coordination, tighter coupling between manipulation and observation verification, and more time-efficient reasoning loops (\cref{app:capabilities}). Third, repeating matched controlled comparisons on physical apparatus will directly test sim-to-real transfer under real laboratory noise.

%% file: sec/appendix.tex
\clearpage
\appendix
\addcontentsline{toc}{section}{Appendix}

\begin{center}
  {\Huge\sffamily\bfseries\color{accentcolor} Appendix\par}
\end{center}

\section*{Contents}
\makeatletter
\@starttoc{atoc}
\makeatother
\clearpage

\newcommand{\appendixsection}[2]{%
  \Needspace{5\baselineskip}%
  \section{#1}\label{#2}%
  \addcontentsline{atoc}{section}{\protect\numberline{\thesection}#1}%
}
\newcommand{\appendixsubsection}[2]{%
  \Needspace{3\baselineskip}%
  \subsection{#1}\label{#2}%
  \addcontentsline{atoc}{subsection}{\protect\numberline{\thesubsection}#1}%
}

\input{sec/appendix_benchmark}

\input{sec/appendix_process}

\input{sec/appendix_evaluation}
\input{sec/appendix_results}
\input{sec/appendix_cases}
\input{sec/appendix_capabilities}

%% file: sec/appendix_benchmark.tex
\appendixsection{Benchmark assets, environments and tasks}{app:benchmark-data}

\appendixsubsection{Scientific asset catalog}{app:assets}

\input{figs/fig_app_asset_statistics}

\noindent\textbf{Scientific instruments and apparatus.} The asset catalog of \bench{} comprises 185 entries, including 56 scientific instruments, 49 accessories, 30 containers and 50 laboratory scenes (\cref{fig:app-asset-statistics}). The instruments span eight disciplines across mechanical, fluid, optical, electrical, chemical and biological workflows (\cref{fig:app-instruments}). Each model pairs realistic geometry and materials with functional components such as articulated mechanisms, sample compartments, control inputs, digital displays and analog gauges. Robots can therefore configure settings, load samples and take readings through physical interaction, while instrument states and readouts remain coupled to the underlying physical or chemical process models. General-purpose instruments are reused across multiple disciplines.

\input{figs/fig_app_instruments}

\noindent\textbf{Laboratory accessories and containers.} Accessories and containers support sample preparation, material transfer, instrument loading, measurement and workspace organization (\cref{fig:app-accessories}). The collection spans volumetric glassware, reaction vessels, tubes, cuvettes, liquid transfer tools, racks, stands and auxiliary tools. Although mechanically simpler than instruments, their geometry and capacities directly affect execution. Containers model internal cavities and working volumes, graduated vessels provide visual measurement references, and racks and holders maintain stable poses for repeated manipulation. Because these components are modular, they combine flexibly with different instruments and robot embodiments across multi-stage workflows.

\input{figs/fig_app_accessories}

\input{figs/fig_app_real_to_sim}

\noindent\textbf{Real-to-sim asset fidelity.} Scientific instruments in \bench{} are reconstructed from manufacturer photographs, technical specifications and operating manuals, covering representative systems such as thermal cyclers, centrifuges, spectrophotometers, polarimeters, peristaltic pumps and jar testers (\cref{fig:app-real-to-sim}). Each asset models the functional interfaces needed for execution, including compartments, articulated lids, rotating mechanisms, control panels and displays, while distinguishing documented specifications from engineering estimates when physical parameters are unavailable. Every reconstructed instrument undergoes visual checks against real-world photographs and simulation-based verification of geometric correspondence, interface accessibility, articulated motion and operational response under robotic interaction.

\appendixsubsection{Laboratory environments and robotic embodiments}{app:environments}

\noindent\textbf{Laboratory environments.} The scene library covers 50 laboratory environments, including optical laboratories, electronics workspaces, chemical laboratories, biological facilities and specialized instrument rooms (\cref{fig:app-scenes}). Each environment provides realistic layouts, furnishings and work surfaces that govern manipulation clearances, instrument accessibility and camera visibility. Individual workcells combine task-specific apparatus and a robot within an appropriate scene, preserving robot placement, apparatus layout and camera viewpoints in a reproducible initial state. Reusable scenes allow distinct experiments and apparatus setups to run within shared physical settings.

\input{figs/fig_app_scenes}

\noindent\textbf{Robot embodiments and sensor configurations.} \bench{} includes ten robotic platforms organized into five embodiment configurations spanning single-arm and dual-arm manipulators with parallel grippers or dexterous hands, as well as mobile bimanual systems (\cref{fig:app-robots}). Each experiment selects an embodiment matched to its reach, precision, coordination and interface demands. Bimanual arms support simultaneous stabilization and manipulation, whereas dexterous hands handle fine-grained controls and small vessels. Every workcell combines fixed and wrist-mounted RGB-D cameras for global and local observation, with robot and sensor placements held fixed within each experiment across all agent evaluations.

\input{figs/fig_app_robots}

\appendixsubsection{Scientific experiment atlas}{app:experiment-atlas}

\Cref{tab:app-experiment-atlas} lists all 45 scientific experiments across eight disciplines. Each protocol comprises 4--17 instruction steps, totaling 353 evaluation criteria that span apparatus configuration, sample preparation, instrument operation and scientific observation.

\input{sec/tables/tab_app_experiment_atlas}

\appendixsubsection{Experimental sources and protocol design}{app:protocol-design}

We draw on three types of sources to define the scientific question, experimental procedure and operating constraints for each workcell (\cref{fig:app-sources}).

\input{figs/fig_app_sources}

\noindent\textbf{Scientific literature.} Articles in \emph{Nature}~\cite{liu2003vesicles} and \emph{Science}~\cite{saiki1988primer} establish the chemistry and biology underlying selected protocols, while work in the \emph{Journal of Chemical Education}~\cite{valdez2020salt} informs interventions and experimental controls. Published quantitative relations~\cite{cheng2008viscosity,volk2018density} parameterize material properties, with simulated variables and approximations detailed in \cref{app:process-models}.

\noindent\textbf{Educational resources.} Teaching sources include laboratory manuals and worksheets from York College, Harvard University and PASCO, practical exercises from the Royal Society of Chemistry and Practical Biology, and textbooks from People's Education Press. Written procedures define which variables to vary or hold constant, while demonstration recordings clarify the sequence of visible changes and when to take readings.

\noindent\textbf{Technical documentation.} Manufacturers' specifications and operating manuals define instrument controls, operating ranges and conditions for valid readings. During apparatus reconstruction, documented limits are distinguished from estimated parameters (\cref{sec:design-apparatus}).

\noindent\textbf{Protocol design.} Each protocol specifies initial conditions, interventions and required observations, and for comparative tasks defines which conditions to match and when to measure responses. Agents choose how to execute the procedure, while the verifier checks physical evidence including whether required states persist for specified intervals (\cref{app:scoring-implementation}).

\noindent\textbf{Experimental modality.} Each protocol is assigned one primary modality according to the operation that produces its evidence (\cref{fig:coverage}). Physical apparatus experiments probe system responses that may involve a working fluid, wet-laboratory experiments center on handling or processing samples and reagents, and instrumental analysis uses an analytical instrument to obtain the principal reading, spectrum or image.

\noindent\textbf{Scientific objective.} Intended outcomes are classified independently of modality and scoring criteria (\cref{fig:coverage}). Law verification tests a specified relation, quantitative measurement determines an unknown value, and controlled comparison evaluates differences across matched conditions. Sample preparation covers processing, separation and recovery including sealed carriers and surrogate samples, while phenomenon observation records whether a change occurs and how it develops over time.

%% file: figs/fig_app_asset_statistics.tex
\begin{figure}[H]
\centering
\definecolor{statBlue}{HTML}{205476}
\definecolor{statBrown}{HTML}{A34F32}
\DeclareRobustCommand{\statpill}[3]{{\setlength{\fboxsep}{1.1pt}\colorbox{#1}{\textcolor{#2}{#3}}}}
\includegraphics[width=\linewidth]{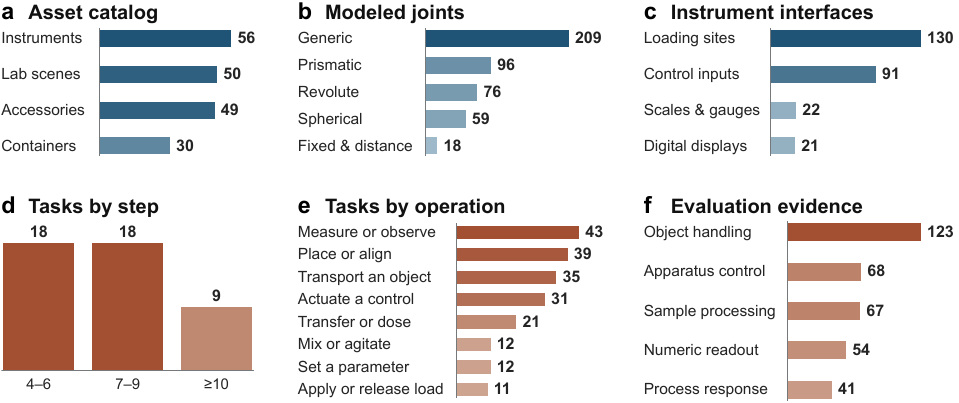}
\caption{\textbf{Assets, protocols and evaluation criteria in \bench{}.} \statpill{statBlue}{white}{Blue} panels summarize the 185 catalog assets (\textbf{a}), 458 modeled USD joints including custom multi-axis (\emph{Generic}) and 16 fixed plus 2 distance joints (\textbf{b}) and 264 instrument interfaces (\textbf{c}). \statpill{statBrown}{white}{Brown} panels summarize the 45 protocols by step count (one criterion per step) (\textbf{d}), non-exclusive operations per task (\textbf{e}) and primary evidence across all 353 criteria, with \emph{Numeric readout} denoting quantitative readings (\textbf{f}). Bar lengths and shading indicate counts.}
\label{fig:app-asset-statistics}
\end{figure}

%% file: figs/fig_app_instruments.tex
\begin{figure}[t]
\centering
\includegraphics{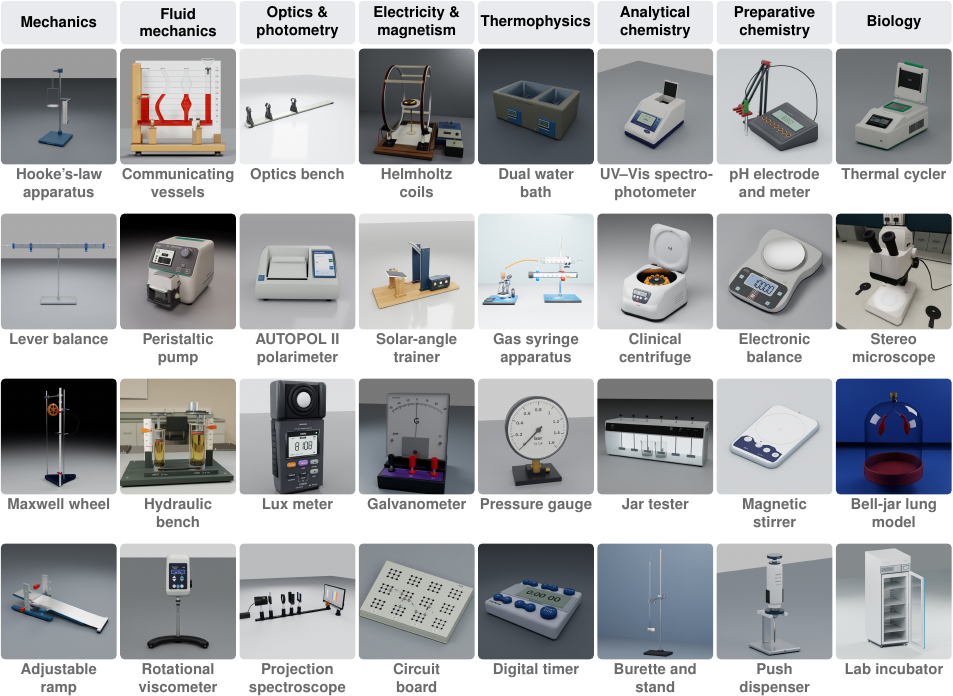}
\caption{\textbf{Scientific instruments and apparatus across eight disciplines.} Each column displays four representative assets (32 total) from one scientific discipline, spanning mechanical, fluid, optical, electrical, thermal, analytical, preparative and biological equipment.}
\label{fig:app-instruments}
\end{figure}

%% file: figs/fig_app_accessories.tex
\begin{figure}[t]
\centering
\includegraphics{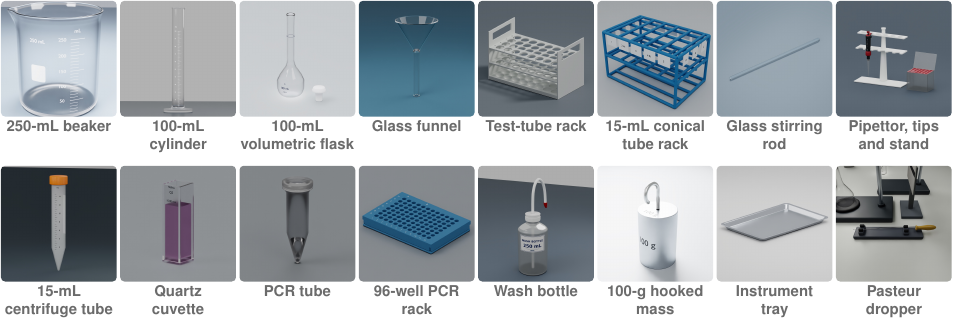}
\caption{\textbf{Laboratory accessories and containers.} Sixteen representative assets spanning volumetric glassware, liquid-transfer tools, sample containers, racks and auxiliary equipment used in sample preparation, transfer, instrument loading and measurement.}
\label{fig:app-accessories}
\end{figure}

%% file: figs/fig_app_real_to_sim.tex
\begin{figure}[t]
\centering
\includegraphics[width=\linewidth]{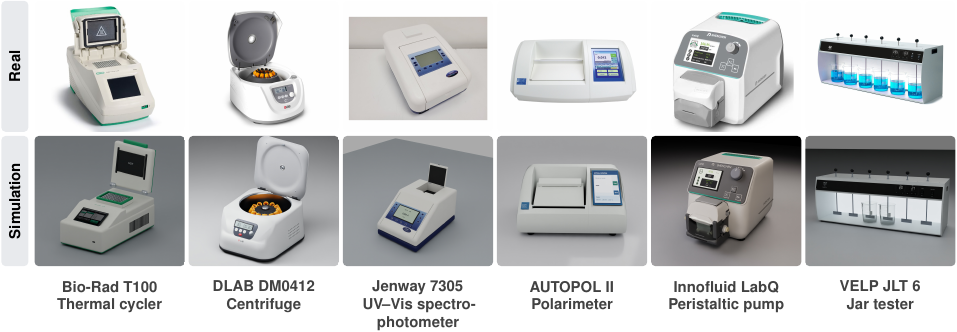}
\caption{\textbf{Real-to-sim reconstruction of scientific instruments.} Each column pairs a commercial reference instrument (\emph{Real}, top) with its rendered simulation-ready USD counterpart (\emph{Simulation}, bottom) across six laboratory devices, illustrating fidelity in geometry, materials and functional controls.}
\label{fig:app-real-to-sim}
\end{figure}

%% file: figs/fig_app_scenes.tex
\begin{figure}[t]
\centering
\includegraphics{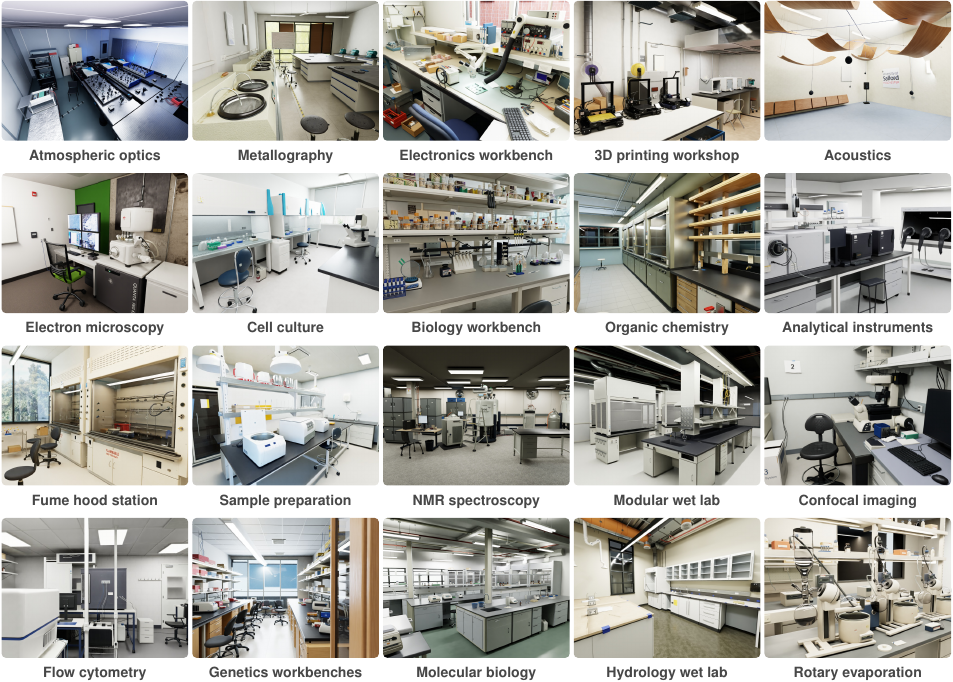}
\caption{\textbf{Laboratory environments in \bench{}.} Twenty representative scenes from the 50-environment catalog, spanning optics, electronics, chemistry, biology and other experimental settings.}
\label{fig:app-scenes}
\end{figure}

%% file: figs/fig_app_robots.tex
\begin{figure}[t]
\centering
\includegraphics{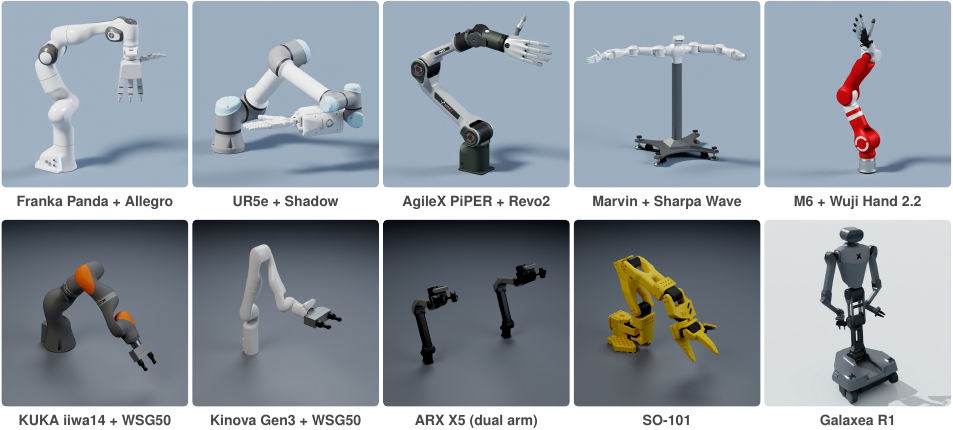}
\caption{\textbf{Robot platforms and end-effectors in \bench{}.} The 10 robotic embodiments pair manipulator arms with multi-finger dexterous hands (top row) or parallel-jaw grippers and a mobile bimanual platform (bottom row), where a plus sign denotes an arm and end-effector pairing.}
\label{fig:app-robots}
\end{figure}

%% file: sec/tables/tab_app_experiment_atlas.tex
\begin{table}[tbp]
\centering
\caption{\textbf{Scientific experiment catalog of \bench{}.} Summary of all 45 protocols indexed by experiment ID, grouped and color-shaded by scientific discipline (\emph{Domain}), with \emph{Steps} giving the number of protocol steps and corresponding evaluation criteria (353 total).}
\label{tab:app-experiment-atlas}
\sffamily\footnotesize
\setlength{\tabcolsep}{5pt}
\renewcommand{\arraystretch}{1.0}
\definecolor{atlasMechanics}{HTML}{E2E6EB}
\definecolor{atlasFluid}{HTML}{E9F3F8}
\definecolor{atlasOptics}{HTML}{E8E4EF}
\definecolor{atlasElectricity}{HTML}{F3F3F1}
\definecolor{atlasThermophysics}{HTML}{F2E6DB}
\definecolor{atlasAnalytical}{HTML}{E8F3F1}
\definecolor{atlasPreparative}{HTML}{EFE3E7}
\definecolor{atlasBiology}{HTML}{EBF2E6}
\begin{tabular}{
  y{16}
  y{164}
  >{\raggedright\arraybackslash}p{\dimexpr\linewidth-205pt-8\tabcolsep\relax}
  z{25}
}
\toprule
\textbf{ID} & \textbf{Domain} & \textbf{Experiment} & \textbf{Steps} \\
\midrule
\rowcolor{atlasMechanics} 001 & Mechanics and waves & Barton's pendulum and resonance & 8 \\
\rowcolor{atlasMechanics} 002 & Mechanics and waves & Hooke's law & 4 \\
\rowcolor{atlasMechanics} 003 & Mechanics and waves & Lever balance & 7 \\
\rowcolor{atlasMechanics} 004 & Mechanics and waves & Maxwell's wheel & 8 \\
\rowcolor{atlasMechanics} 005 & Mechanics and waves & Pendulum length and period & 9 \\
\rowcolor{atlasMechanics} 006 & Mechanics and waves & Cart travel distance from a ramp & 8 \\
\rowcolor{atlasMechanics} 007 & Mechanics and waves & Standing waves on a string & 9 \\
\addlinespace[2pt]
\rowcolor{atlasFluid} 008 & Fluid mechanics & Liquid levels in communicating vessels & 7 \\
\rowcolor{atlasFluid} 009 & Fluid mechanics & Floating-body stability & 7 \\
\rowcolor{atlasFluid} 010 & Fluid mechanics & Pump speed and delivered volume & 9 \\
\rowcolor{atlasFluid} 011 & Fluid mechanics & Solid density by water displacement & 10 \\
\rowcolor{atlasFluid} 012 & Fluid mechanics & Hydraulic piston displacement & 6 \\
\rowcolor{atlasFluid} 013 & Fluid mechanics & Rotational viscometry of glycerol samples & 7 \\
\addlinespace[2pt]
\rowcolor{atlasOptics} 014 & Optics and photometry & Illuminance versus distance & 6 \\
\rowcolor{atlasOptics} 015 & Optics and photometry & Convex-lens imaging on an optical bench & 6 \\
\rowcolor{atlasOptics} 016 & Optics and photometry & Optical rotation of water and sucrose & 13 \\
\rowcolor{atlasOptics} 017 & Optics and photometry & Filter transmission with a projection spectroscope & 6 \\
\addlinespace[2pt]
\rowcolor{atlasElectricity} 018 & Electricity and magnetism & Helmholtz coils and compass deflection & 5 \\
\rowcolor{atlasElectricity} 019 & Electricity and magnetism & Zinc--copper galvanic cell & 6 \\
\rowcolor{atlasElectricity} 020 & Electricity and magnetism & Solar panel output versus incidence angle & 6 \\
\rowcolor{atlasElectricity} 021 & Electricity and magnetism & Unknown resistance with a Wheatstone bridge & 12 \\
\addlinespace[2pt]
\rowcolor{atlasThermophysics} 022 & Thermophysics and physical chemistry & Salt dissolution with and without stirring & 5 \\
\rowcolor{atlasThermophysics} 023 & Thermophysics and physical chemistry & Temperature and sugar dissolution & 7 \\
\rowcolor{atlasThermophysics} 024 & Thermophysics and physical chemistry & Gas volume measurement with a syringe & 6 \\
\rowcolor{atlasThermophysics} 025 & Thermophysics and physical chemistry & Boyle's law at constant temperature & 4 \\
\rowcolor{atlasThermophysics} 026 & Thermophysics and physical chemistry & Ammonia fountain & 8 \\
\addlinespace[2pt]
\rowcolor{atlasAnalytical} 027 & Analytical chemistry and separation & Acid--base titration & 6 \\
\rowcolor{atlasAnalytical} 028 & Analytical chemistry and separation & Centrifugal separation and recovery & 17 \\
\rowcolor{atlasAnalytical} 029 & Analytical chemistry and separation & Sodium and potassium flame colors & 6 \\
\rowcolor{atlasAnalytical} 030 & Analytical chemistry and separation & Iron ion color test & 6 \\
\rowcolor{atlasAnalytical} 031 & Analytical chemistry and separation & Jar test and floc settling & 13 \\
\rowcolor{atlasAnalytical} 032 & Analytical chemistry and separation & UV--Vis standard point and unknown sample & 9 \\
\addlinespace[2pt]
\rowcolor{atlasPreparative} 033 & Preparative and reaction chemistry & Buffer pH adjustment and dilution & 9 \\
\rowcolor{atlasPreparative} 034 & Preparative and reaction chemistry & Copper ion hydration and dissolution & 5 \\
\rowcolor{atlasPreparative} 035 & Preparative and reaction chemistry & Volumetric preparation of saline & 16 \\
\rowcolor{atlasPreparative} 036 & Preparative and reaction chemistry & Metered silicic acid preparation & 8 \\
\rowcolor{atlasPreparative} 037 & Preparative and reaction chemistry & Sodium chloride solution by mass fraction & 10 \\
\rowcolor{atlasPreparative} 038 & Preparative and reaction chemistry & Molybdenum blue self-assembly & 5 \\
\rowcolor{atlasPreparative} 039 & Preparative and reaction chemistry & Two-color luminol chemiluminescence & 7 \\
\addlinespace[2pt]
\rowcolor{atlasBiology} 040 & Experimental biology & Bell-jar lung ventilation & 6 \\
\rowcolor{atlasBiology} 041 & Experimental biology & Culture plate placement and retrieval & 10 \\
\rowcolor{atlasBiology} 042 & Experimental biology & Thermal cycler loading and retrieval & 8 \\
\rowcolor{atlasBiology} 043 & Experimental biology & Iodine test for starch & 10 \\
\rowcolor{atlasBiology} 044 & Experimental biology & Airflow and water uptake with a bubble potometer & 7 \\
\rowcolor{atlasBiology} 045 & Experimental biology & Anther and stigma under a stereo microscope & 6 \\
\bottomrule
\end{tabular}
\end{table}

%% file: figs/fig_app_sources.tex
\begin{figure}[htbp]
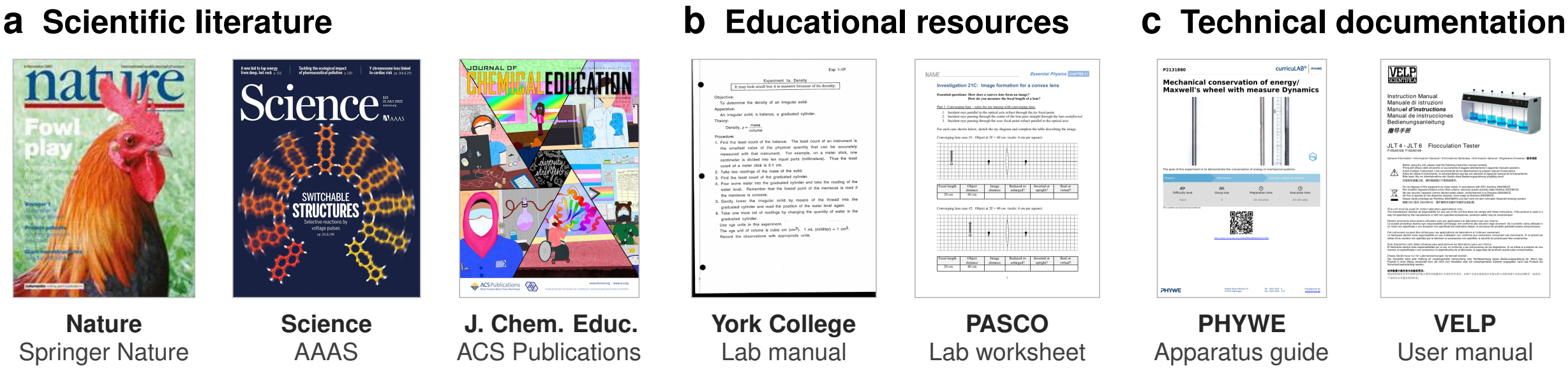

\centering
\setlength{\parskip}{0pt}
\setlength{\fboxsep}{0pt}
\setlength{\fboxrule}{0.3pt}
\newcommand{\sourceheading}[2]{%
  \noindent{\sffamily\bfseries\color{black}\fontsize{11}{12}\selectfont #1\enspace{\fontsize{9.5}{11}\selectfont #2}}\par
  \vspace{7.5pt}\nointerlineskip}
\newcommand{\sourcepage}[4]{%
  \begin{minipage}[t]{59.5pt}\centering
    \href{#1}{\fcolorbox{black!30}{white}{\includegraphics[height=70pt]{appendix_sources/#2}}}\par
    \vspace{2pt}{\sffamily\fontsize{7.1}{8.3}\selectfont\color{black!85}\textbf{#3}\par\color{black!75}#4\par}%
  \end{minipage}}
\begin{minipage}[t]{0.414\linewidth}
  \sourceheading{a}{Scientific literature}
  \sourcepage{https://www.nature.com/nature/volumes/426/issues/6962}{nature.jpg}{Nature}{Springer Nature}\hfill
  \sourcepage{https://www.science.org/toc/science/377/6603}{science.jpg}{Science}{AAAS}\hfill
  \sourcepage{https://axial.acs.org/chemistry-education/celebrate-national-chemistry-week-2024-with-photography-and-imaging-resources-from-the-journal-of-chemical-education}{jchem-ed.jpg}{J. Chem. Educ.}{ACS Publications}
\end{minipage}\hfill
\begin{minipage}[t]{0.272\linewidth}
  \sourceheading{b}{Educational resources}
  \sourcepage{https://www.york.cuny.edu/earth-physical-sciences/physics-lab-manuals/physics-i/lab-1/@@download/file}{york.png}{York College}{Lab manual}\hfill
  \sourcepage{https://cdn.pasco.com/lab_experiment/l_761/21C_ImageFormationForConvexLensAssignment.pdf}{pasco.png}{PASCO}{Lab worksheet}
\end{minipage}\hfill
\begin{minipage}[t]{0.272\linewidth}
  \sourceheading{c}{Technical documentation}
  \sourcepage{https://phywe-itemservice.s3.eu-central-1.amazonaws.com/sites/DMS-Phywe/PROD/de-DE/item/phy_itemtestinstruction/P2/P2131880/P2131880_en.pdf}{maxwell.png}{PHYWE}{Apparatus guide}\hfill
  \sourcepage{https://www.velp.com/public/file/10009802JLT4JLT6-303267.PDF}{velp.png}{VELP}{User manual}
\end{minipage}
\caption{\textbf{Sources for experimental design.} \textbf{a},~Representative covers of journals cited in the text. \textbf{b},~University laboratory manuals and teaching materials. \textbf{c},~Manufacturers' guides to instrument operation. Each image links to its source.}
\label{fig:app-sources}
\end{figure}

%% file: sec/appendix_process.tex
\appendixsection{Scientific process modeling and simulation fidelity}
{app:process-models}

Scientific experimentation in \bench{} involves both physical
interactions with laboratory apparatus and the evolution of
scientific processes. While the physics engine governs robot
motion, articulated mechanisms and contact dynamics, task-specific
process models describe experimental quantities and phenomena
that are not directly represented by conventional rigid-body
simulation. These models connect physical actions to instrument
responses and observable experimental outcomes. The examples cover apparatus modeling, physical and chemical processes, instrument readouts and simulation consistency checks.

\appendixsubsection{Functional apparatus modeling}
{app:functional-apparatus}

Isaac Sim governs rigid-body, joint and contact dynamics~\cite{nvidia2026isaacsim,nvidia2026physx}, while functional
apparatus models translate mechanical states into experimentally
meaningful quantities and responses. For instance, piston
displacement determines gas volume, applied loads induce spring
extension, and button actuation initiates instrument acquisition.
The resulting states are reflected in apparatus geometry,
mechanical responses or instrument readouts.
\Cref{fig:app-apparatus-states} illustrates these interactions
for the spring apparatus, the syringe, the peristaltic pump
and the UV--Vis spectrophotometer.

\input{figs/fig_app_apparatus_actions}

\noindent\textbf{Spring apparatus.}
As an example of mechanical apparatus modeling, we consider
a spring apparatus in which the sample tray moves along a
vertical prismatic joint with a linear force drive and viscous
damping. Let $x$ denote the downward displacement from the
unloaded tray position, $m_{\mathrm{eff}}$ the effective moving
mass, and $\Delta m$ the added load. Given spring stiffness $k$
and damping coefficient $b$, the incremental motion and
equilibrium extension are expressed as
\begin{equation}
  m_{\mathrm{eff}}\ddot{x}+b\dot{x}+kx=\Delta m\,g,
  \qquad x_{\mathrm{eq}}=\frac{\Delta m\,g}{k}.
  \label{eq:app-spring}
\end{equation}
The spring stiffness is configured as $k=15\,\mathrm{N/m}$.
Physical contact transfers the applied load to the tray, while
the vertical guide constrains motion to a single translational
degree of freedom. Damping suppresses oscillations as the
system approaches equilibrium. A pointer on the tray shows the extension against a fixed scale (\cref{fig:app-apparatus-states}a).

\noindent\textbf{Syringe compression.} The measured plunger position sets the sealed gas volume. As the plunger advances, rising pressure deflects the gauge needle and produces an opposing force on the plunger (\cref{fig:app-apparatus-states}b). The thermodynamic update is given by \cref{eq:app-chamber}.

\noindent\textbf{Peristaltic pump.} The dial sets the rotor speed, and depressing the start key initiates a timed run. The rotor drives liquid into the aligned cylinder (\cref{fig:app-apparatus-states}c). The relation between rotor motion and delivered volume is given in \cref{app:physical-chemical-models}.

\noindent\textbf{UV--Vis spectrophotometer.} With the cuvette seated and the lid closed, the measurement key starts acquisition (\cref{fig:app-apparatus-states}d). The simulator tracks cuvette orientation and seat alignment along the optical path so valid absorbance spectra require complete closure before measurement (\cref{app:measurements}).

\appendixsubsection{Physical and chemical process modeling}
{app:physical-chemical-models}

Beyond mechanical interactions, scientific experiments involve
processes such as material transfer, dissolution, gas compression
and chemical reactions. We incorporate task-specific models that
update the relevant physical quantities and visual phenomena
according to robot actions and evolving experimental conditions.
The following examples illustrate how different scientific
processes are represented and coupled to apparatus functionality.

\noindent\textbf{Molybdenum-blue reaction.}
To represent the evolution of a visible chemical reaction, we
couple liquid transfer with a procedural reaction model inside
a transparent test tube. The model tracks incoming solid granules
and liquid parcels, initiating reaction growth once the required
materials are present and a droplet has entered the tube.
Let $g_k$ indicate the active reaction state and
$a_k\in[0,1]$ denote a delivery factor derived from the landed
droplets. The effective reaction age $\theta$ evolves over
each simulation step as
\begin{equation}
  \theta_{k+1}
  =\theta_k+g_k(0.35+0.55a_k)\Delta t.
  \label{eq:app-reaction-age}
\end{equation}

The liquid geometry follows the simulated fill level, while
the evolving color is represented through a plume coverage
$p$ and a bulk darkening term $\beta$ evaluated at the current delivery factor $a$,
\begin{align}
  p(\theta,a)
  &= \operatorname{clip}_{[0.05,1]}
  \left[a\left(\frac{\theta}{16.5\,\mathrm{s}}\right)^{0.85}\right],
  \notag\\
  \beta(\theta,a)
  &= 0.95a
  \left[\operatorname{clip}_{[0,1]}
  \left(\frac{\theta-7.5\,\mathrm{s}}
  {13.5\,\mathrm{s}}\right)\right]^{1.30}.
  \label{eq:app-reaction-render}
\end{align}
Here, $\operatorname{clip}_{[l,u]}$ constrains a value to the
interval $[l,u]$. During reaction growth, bubbles rise from
the granule bed toward the meniscus, while a blue plume
gradually extends upward. Increasing $\beta$ strengthens
optical absorption throughout the liquid, producing the
transition from a clear solution to a dark blue column
(\cref{fig:app-chemical-sequences}a).

\noindent\textbf{Salt dissolution.} Once a salt parcel enters the liquid, its remaining undissolved mass follows a rate law that depends on the motion of the stirring rod,
\begin{equation}
  m_{k+1}=m_k\exp[-k(u)\Delta t],
  \qquad
  k(u)=k_0+k_s\min(1,u/u_{\mathrm{sat}}),
\end{equation}
where $u$ denotes the horizontal speed of the immersed stirring
rod tip. The configured parameters are
$k_0=0.003\,\mathrm{s}^{-1}$,
$k_s=0.55\,\mathrm{s}^{-1}$ and
$u_{\mathrm{sat}}=0.12\,\mathrm{m/s}$.
Each beaker tracks its own undissolved mass, which determines the amount of visible salt in the render (\cref{fig:app-chemical-sequences}b).

\input{figs/fig_app_chemical_sequences}

\noindent\textbf{Ammonia fountain.}
To model liquid motion induced by gas absorption, the ammonia
fountain uses an effective suction term within a lumped
pressure balance. The nozzle velocity is given by
\begin{equation}
  v=C_{\mathrm{d}}
  \sqrt{\frac{2\max(0,\Delta P)}{\rho}},
\end{equation}
where $C_{\mathrm{d}}$ is the discharge coefficient, $\rho$
is the liquid density, and $\Delta P$ is the effective suction
after accounting for hydrostatic head and gas compression. Jet velocity sets the stream height, and returning droplets raise the liquid level in the flask (\cref{fig:app-chemical-sequences}c).

\noindent\textbf{Two-color luminol chemiluminescence.}
We represent chemiluminescence using a time-dependent
phenomenological model that controls red and blue emission
intensities, the position of the color front and foam height.
As the reaction progresses, blue emission gradually replaces
red emission across the liquid surface. The luminous foam
geometry evolves throughout the reaction, growing above the
liquid before collapsing during decay
(\cref{fig:app-chemical-sequences}d).

\noindent\textbf{Gas compression.}
Gas compression illustrates the coupling between mechanical
motion, thermodynamic states and physical forces. The syringe
contains a sealed air chamber with total volume
$V=V_{\mathrm{barrel}}+V_{\mathrm{dead}}$, where the barrel
volume is determined by measured piston displacement and
$V_{\mathrm{dead}}$ accounts for the connecting line. During each step of duration $\Delta t$, adiabatic work changes the gas temperature and heat exchange relaxes it toward the ambient temperature.
\begin{align}
  T^* &= T_k\left(\frac{V_k}{V_{k+1}}\right)^{\gamma-1},
  & T_{k+1} &= T_{\mathrm{a}}+
  (T^*-T_{\mathrm{a}})\exp(-\Delta t/\tau), \notag\\
  P_{k+1} &= \frac{nRT_{k+1}}{V_{k+1}},
  & F_{\mathrm{piston}} &=
  A_{\mathrm{piston}}(P_{k+1}-P_{\mathrm{a}}).
  \label{eq:app-chamber}
\end{align}
Here, $T_{\mathrm{a}}$ is the ambient temperature, $\tau$
is the thermal relaxation time constant, $n$ is the fixed
amount of air, $R$ is the gas constant and $\gamma=1.4$.
The resulting pressure difference produces an outward force
on the piston, coupling the thermodynamic state back to
mechanical interaction. At thermal equilibrium, the model
reduces to the isothermal relation $PV=nRT_{\mathrm{a}}$
(\cref{fig:app-process}a).

\noindent\textbf{Peristaltic transport.} An encoder reads the dial angle and pressing the start button begins a timed run. The cycle-averaged transfer volume scales with the measured rotor displacement $\Delta\phi$,
\begin{equation}
  \Delta V=q_{\mathrm{rev}}\frac{\Delta\phi}{2\pi},
\end{equation}
where $q_{\mathrm{rev}}=0.933\,\mathrm{mL}$ per revolution.
A periodic correction accounts for the four roller pulses
while preserving the transferred volume over a complete
revolution. Liquid parcels accumulate in the receiving
container when their trajectories intersect its opening,
making collected volume dependent on both pump operation
and container alignment. Source liquid, liquid at the outlet,
parcels in transit, collected liquid and spills are accounted
for separately.

\appendixsubsection{Scientific measurements and observable phenomena}
{app:measurements}

Scientific measurements connect internal simulation states
with the observations available to an agent. Rather than
exposing physical quantities directly, the environment presents
them through instrument displays, analog scales and observable
experimental phenomena. We illustrate this observation mechanism
through representative physical and optical measurement systems.

\noindent\textbf{Physical readouts.}
Physical quantities are mapped to the corresponding instrument
responses. For example, the pressure gauge converts the pressure
difference $P-P_{\mathrm{a}}$ into needle angle, while
a separate first-order sensor tracks gas temperature.
The graduated cylinder determines its fill level from the
total volume of collected liquid parcels. Similarly, the
spring apparatus exposes tray displacement through a pointer
moving relative to a fixed measurement scale.

\noindent\textbf{Optical readouts.}
The UV--Vis spectrophotometer provides an example of
instrument-mediated quantitative analysis. At a wavelength
of 525\,nm and a fixed optical path length, the model follows
the Beer--Lambert relation, with blank-corrected absorbance
$A=-\log_{10}(I/I_0)$ proportional to concentration $c$.
The rounded absorbance is displayed after a 2\,s acquisition,
which is invalidated if the lid is opened or the cuvette
becomes unseated. A two-point calibration combines a stored
standard $(c_1,A_1)$ with a newly acquired standard $(c_2,A_2)$,
\begin{equation}
  s=\frac{A_2-A_1}{c_2-c_1},
  \qquad b=A_1-sc_1,
  \qquad c_{\mathrm{unknown}}=
  \frac{A_{\mathrm{unknown}}-b}{s}.
  \label{eq:app-absorbance}
\end{equation}
The concentration of the unknown sample (\cref{fig:app-process}d) is inferred from the absorbance shown on the instrument display (\cref{fig:app-optical-states}b).

\noindent\textbf{Projection spectroscope.}
Optical phenomena can also provide direct visual evidence
of experimental conditions. In the projection spectroscope,
the position and orientation of a filter determine the
fraction $f$ of sampled rays passing through it. Given an
incident spectrum $I_0(\lambda)$, filter transmittance
$T_{\mathrm{f}}(\lambda)$ and an occlusion factor
$\tau_{\mathrm{occ}}$, the projected spectrum is
\begin{equation}
  I_{\mathrm{screen}}(\lambda)
  =I_0(\lambda)\tau_{\mathrm{occ}}
  \left[(1-f)+fT_{\mathrm{f}}(\lambda)\right].
  \label{eq:app-projected-spectrum}
\end{equation}
The projected spectrum changes as the filter moves across
the optical path. When the red filter fully covers the beam
without additional obstructions, the red spectral band
remains visible while the blue--green band is suppressed
(\cref{fig:app-optical-states}a).

\input{figs/fig_app_observation_sequences}

\appendixsubsection{Simulation consistency checks}
{app:physical-validation}

\input{figs/fig_app_process}

To examine the consistency of the implemented process models,
we compare representative simulation outputs with their
corresponding analytical relations and configured process
parameters. These comparisons assess consistency with the specified models. Quantifying agreement with physical instruments would require independent measurements. These checks cover mechanical responses,
thermodynamic relations, liquid transport, optical calibration
and observable chemical processes.

\noindent\textbf{Gas compression and liquid transport.}
For gas compression, the three equilibrium measurements in
\cref{fig:app-process}a yield absolute pressures of 102.3,
144.3 and 199.3\,kPa at total volumes of 50.7, 36.0 and
26.0\,mL, respectively. Using the unrounded volumes, the
range of $PV$ corresponds to 0.22\% of its mean, consistent
with the expected isothermal relation. For peristaltic
transport, both cylinders collect liquid over a 20\,s
interval (\cref{fig:app-process}b). Increasing the pump
setpoint from 62.6 to 122.6\,rpm increases the collected
volume from 19.3 to 37.8\,mL, a factor of 1.96, consistent
with the proportional relationship between rotor travel
and transferred volume under these conditions.

\noindent\textbf{Spring response and optical calibration.}
Under additional loads of 50, 100 and 150\,g, the spring
apparatus reaches equilibrium extensions of 32.7, 65.4
and 98.2\,mm, respectively. Each measurement is within
0.09\,mm of the analytical prediction based on the configured
spring stiffness (\cref{fig:app-process}c).
For optical calibration at 525\,nm, standard concentrations
of 10 and 20\,mg/L produce absorbances of 0.140 and 0.280.
Applying the calibration in \cref{eq:app-absorbance} to
an unknown absorbance of 0.210 yields a concentration of
15\,mg/L (\cref{fig:app-process}d).

\noindent\textbf{Dissolution and chemical reactions.}
For salt dissolution, the stirred and unstirred beakers
contain 0.36 and 5.91\,g of undissolved salt at the final
sampling time. As the beakers are dosed at different times,
these measurements reflect the combined effects of stirring
and dissolution duration. In the molybdenum-blue reaction,
the effective reaction age reaches 25.79\,s, with the bulk
darkening term attaining its configured maximum.
\Cref{tab:app-process-checks} further reports the settled
liquid volume of the ammonia fountain and the peak foam
height during luminol chemiluminescence, corresponding to
the observable processes in
\cref{fig:app-chemical-sequences}c,d.

\input{sec/tables/tab_app_process_checks}

\appendixsubsection{Expert motion and simulation timing}{app:motion-planning}

The process models above describe the behavior of individual instruments and materials. In a reference run, the controller plans how the robot operates the apparatus, and the simulator computes how the robot and apparatus move and make contact. The run records joint commands and measured motion on the same simulation clock. The lever-balance experiment illustrates this sequence as the robot places a load and then lets the beam move freely (\cref{fig:app-lever-task}).

\input{figs/fig_app_lever_task}

\noindent\textbf{The lever-balance experiment.} A beam pivots about its center and carries a hanger on each side. The robot hangs 50\,g at 20\,cm on the left and releases the beam to observe the tilt. It then levels the beam, hangs 100\,g at 10\,cm on the right and withdraws both hands. With the beam level, the heavier mass acts through half the distance, balancing the moment on the opposite side.

\noindent\textbf{Planning the motion.} The reference controller uses the position and orientation of the apparatus to set targets for grasping, carrying and releasing each mass. For the first mass, the right hand steadies the beam while the left hand guides the hook through the eyelet and lowers the mass until the hanger takes its weight. The controller uses the measured pose of the mass relative to the fingers to locate the hook and align it with the eyelet during the approach.

\noindent\textbf{From hand poses to joint commands.} Inverse kinematics (IK) finds joint angles for a desired hand pose. Forward kinematics (FK) predicts where those angles place the hand and checks it against the target. The Franka arms in the lever task use Lula for both calculations~\cite{nvidia2026lula}. Along the approach to the hanger, the solver starts each calculation from the preceding joint configuration to keep consecutive poses close. The controller joins the selected positions into a smooth motion with limits on joint speed and acceleration.

\noindent\textbf{Executing the motion in PhysX.} The controller sends joint targets and PhysX advances the robot and apparatus in fixed steps~\cite{nvidia2026physx}. The lever scene uses continuous collision detection to catch contacts between successive poses. When the gripper releases the weight, the hook and hanger support it through physical contact. \Cref{fig:app-expert-motion} compares the commands with the measured joint angles and shows the hand's path from pickup to hanging.

\input{figs/fig_app_expert_motion}

\noindent\textbf{Control and recording rates.} In the lever replay, the controller sends one action and records one robot state per physics step, at 240\,steps per simulated second. An agent can also hold a joint target over several steps (\cref{app:agent-interface}). \Cref{tab:app-motion-rates} gives the physics rates, step durations and step limits across the 45 experiments.

\input{sec/tables/tab_app_motion_rates}

%% file: figs/fig_app_apparatus_actions.tex
\begin{figure}[htbp]
\centering
\includegraphics[width=\linewidth]{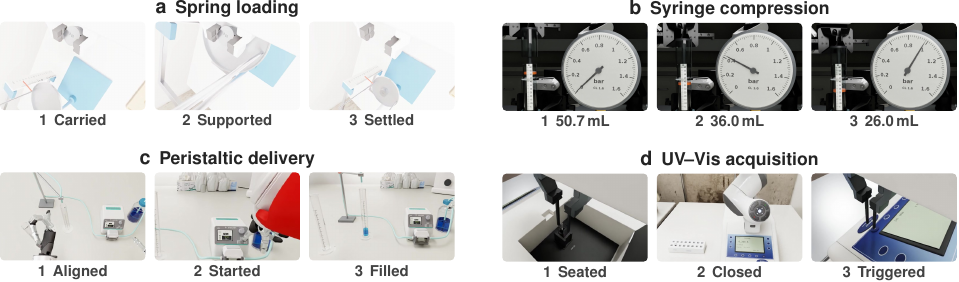}
\caption{\textbf{Functional states of the simulated apparatus.} Numbered frames (1--3) trace sequential state transitions across four mechanisms, namely spring extension under a hanging mass (\textbf{a}), Bourdon-gauge deflection as syringe gas volume decreases (\textbf{b}), liquid accumulation in an aligned graduated cylinder during peristaltic pumping (\textbf{c}) and UV--Vis spectrophotometer acquisition once the cuvette is seated and the lid is closed (\textbf{d}).}
\label{fig:app-apparatus-states}
\end{figure}

%% file: figs/fig_app_chemical_sequences.tex
\begin{figure}[t]
\centering
\includegraphics[width=\linewidth]{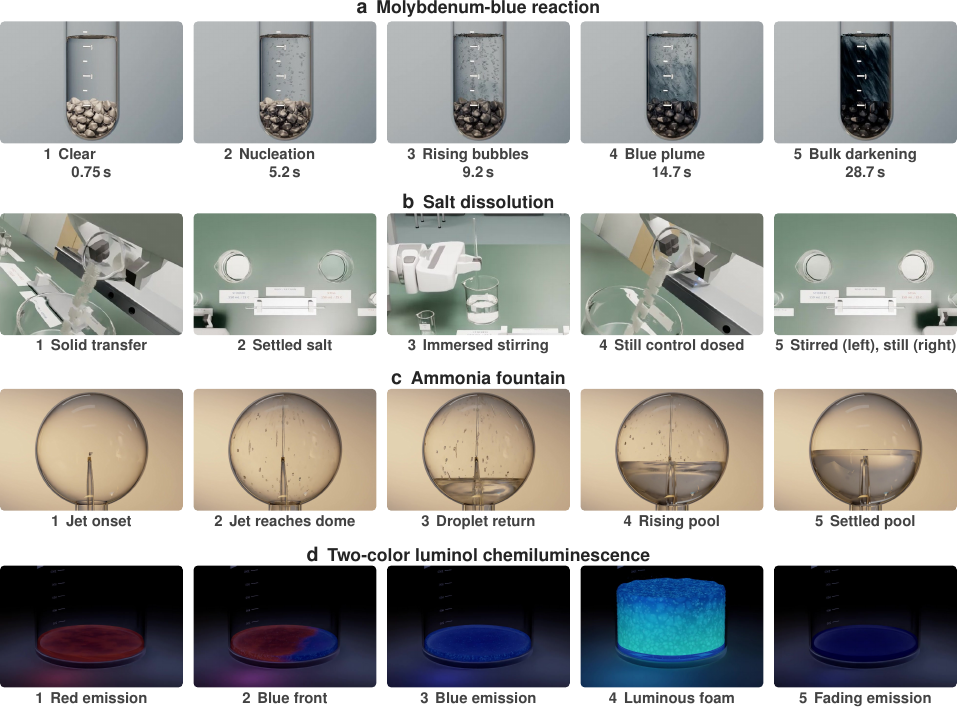}
\caption{\textbf{Simulated chemical processes and their visible effects.} Numbered frames (1--5) show chronological stages across four reactions. \textbf{a},~Molybdenum-blue nucleation, rising bubbles, plume spread and bulk darkening, with elapsed times in seconds measured from close-up onset. \textbf{b},~Salt dosing and dissolution comparing stirred (left) and still control (right) beakers. \textbf{c},~Ammonia fountain jet impact, droplet return and pool rise. \textbf{d},~Two-color luminol chemiluminescence as a blue front overtakes the red glow, followed by luminous foam and decay.}
\label{fig:app-chemical-sequences}
\end{figure}

%% file: figs/fig_app_observation_sequences.tex
\begin{figure}[t]
\centering
\includegraphics[width=\linewidth]{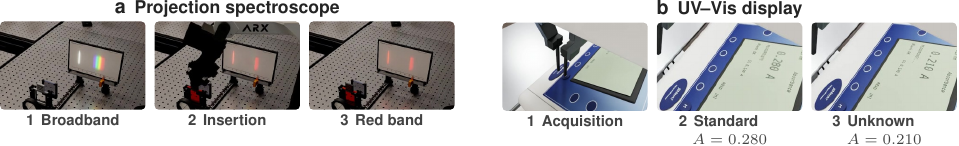}
\caption{\textbf{Optical state changes and readouts.} Numbered frames (1--3) show sequential states in two optical tasks. \textbf{a},~Inserting a red filter narrows the projected spectroscope spectrum from broadband white light to the red band. \textbf{b},~The UV--Vis display updates absorbance ($A$) after acquiring a standard and an unknown sample.}
\label{fig:app-optical-states}
\end{figure}

%% file: figs/fig_app_process.tex
\begin{figure}[t]
\centering
\includegraphics[width=\linewidth]{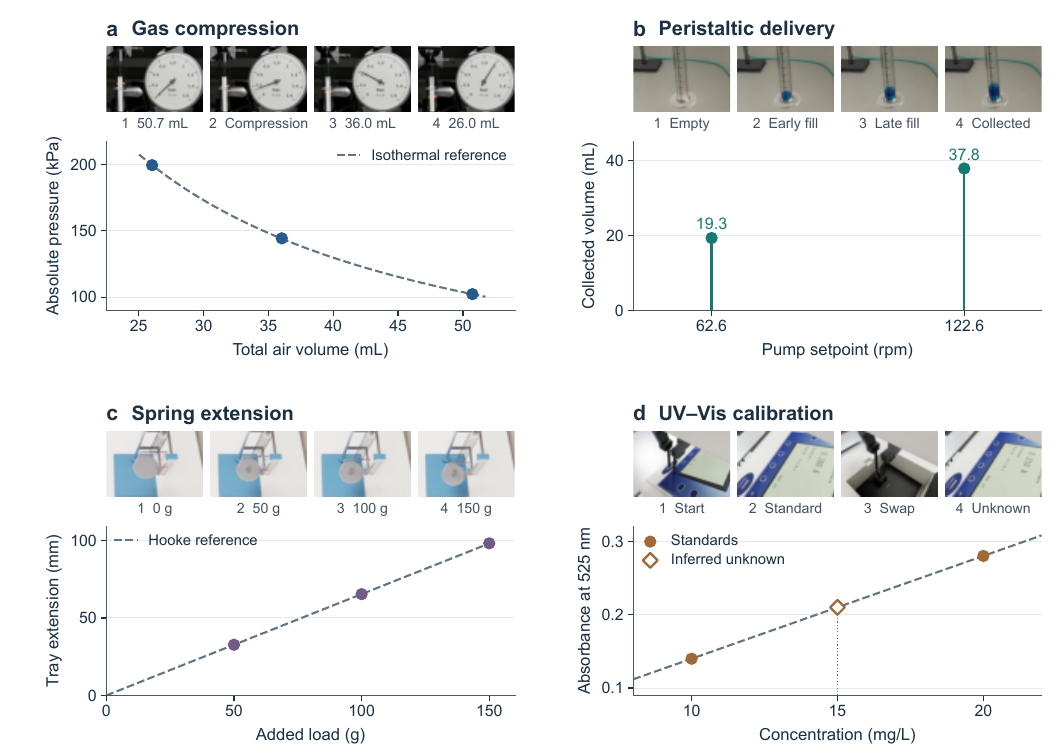}
\caption{\textbf{Simulated states and model responses.} Each panel pairs numbered snapshots (1--4, top) with simulated measurements (markers) against analytical references (dashed lines). \textbf{a},~Syringe gas pressure versus total air volume against the isothermal reference. \textbf{b},~Cylinder fill at 62.6\,rpm and collected volumes after 20\,s across two pump setpoints. \textbf{c},~Settled tray extension under added load against the Hooke's-law reference. \textbf{d},~UV--Vis absorbance at 525\,nm for calibration standards (filled circles) and the inferred unknown concentration (open diamond with vertical guide).}
\label{fig:app-process}
\end{figure}

%% file: sec/tables/tab_app_process_checks.tex
\begin{table}[t]
\centering
\caption{\textbf{Additional simulated process states.} Quantitative conservation checks and process-model responses recorded during expert-trajectory verification across six representative physical and chemical tasks.}
\label{tab:app-process-checks}
\sffamily\footnotesize
\setlength{\tabcolsep}{4pt}
\begin{tabular}{@{}>{\raggedright\arraybackslash}p{0.27\linewidth}>{\raggedright\arraybackslash}p{0.21\linewidth}>{\raggedright\arraybackslash}p{\dimexpr0.52\linewidth-4\tabcolsep\relax}@{}}
\toprule
\textbf{Process} & \textbf{Model property} & \textbf{Simulated value} \\
\midrule
Peristaltic pump & Volume accounting & Numerical balance residual of $5.7\times10^{-13}$\,mL \\
Salt dissolution & Solid mass accounting & Final mass-balance residual of 0.00\,g \\
Projection spectroscope & Full filter coverage & Relative intensity 0.914 (red) and 0.000 (blue--green) \\
Molybdenum blue & Reaction onset & Growth onset at 65.64\,s of simulation time \\
Ammonia fountain & Settled liquid volume & 211.3\,mL in the flask at the final sample \\
Luminol chemiluminescence & Peak foam height & Peak height of 62.0\,mm \\
\bottomrule
\end{tabular}
\end{table}

%% file: figs/fig_app_lever_task.tex
\begin{figure}[t]
\centering
\includegraphics[width=\linewidth]{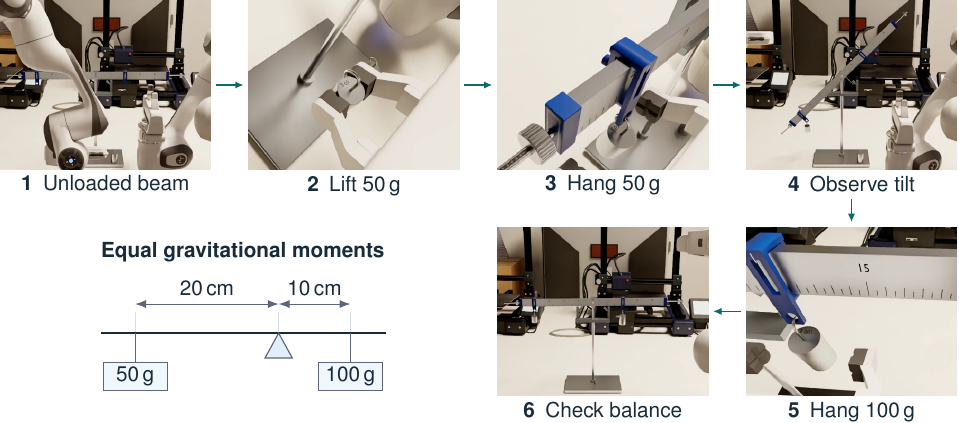}
\caption{\textbf{Lever-balance task from setup to equilibrium.} Numbered frames (1--6, connected by arrows) show front and wrist views from the unloaded beam through single-mass tilt to restored equilibrium after hanging both masses and withdrawing the grippers. The bottom-left schematic marks the pivot, lever-arm lengths and hung masses satisfying equal gravitational moments.}
\label{fig:app-lever-task}
\end{figure}

%% file: figs/fig_app_expert_motion.tex
\begin{figure}[t]
\centering
\definecolor{motGreen}{HTML}{167A70}
\DeclareRobustCommand{\motpill}[3]{{\setlength{\fboxsep}{1.1pt}\colorbox{#1}{\textcolor{#2}{#3}}}}
\includegraphics[width=\linewidth]{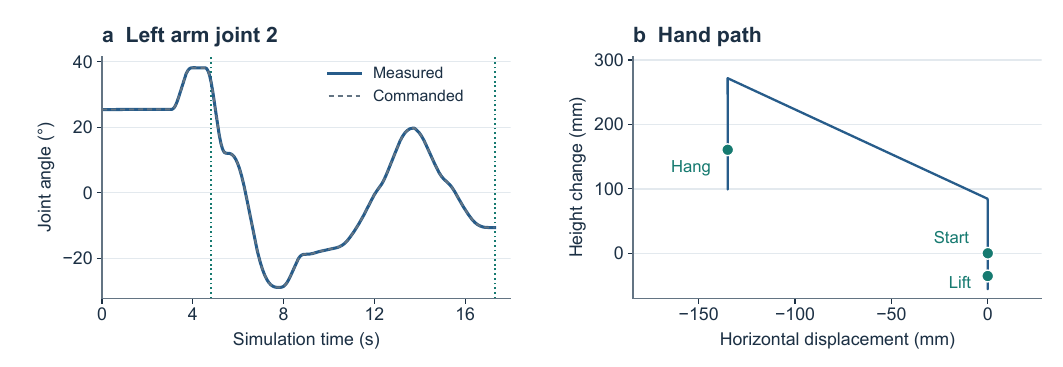}
\caption{\textbf{Robot motion while hanging the first weight.} \textbf{a},~Measured (solid) and commanded (dashed) angles of left-arm joint 2 over simulation time, with vertical dotted lines marking the lift and hang instants. \textbf{b},~Side view of the measured hand trajectory relative to \emph{Start}, with \motpill{motGreen}{white}{green} markers indicating the start, lift and hang positions.}
\label{fig:app-expert-motion}
\end{figure}

%% file: sec/tables/tab_app_motion_rates.tex
\begin{table}[t]
\centering
\caption{\textbf{Simulation and state logging rates in the reference replays.} The 45 experiments are grouped by physics rate and corresponding step duration (\emph{Step}). Each physics step logs one state, and every step limit corresponds to 600\,s of simulated time.}
\label{tab:app-motion-rates}
\sffamily\fontsize{8.6}{10.2}\selectfont
\setlength{\tabcolsep}{4pt}
\begin{tabular*}{\linewidth}{@{\extracolsep{\fill}}ccccc@{}}
\toprule
\textbf{Experiments} & \textbf{Physics rate (Hz)} & \textbf{Step (ms)} & \textbf{State logging (Hz)} & \textbf{Step limit} \\
\midrule
7  & 120 & 8.33 & 120 & 72,000 \\
34 & 240 & 4.17 & 240 & 144,000 \\
4  & 480 & 2.08 & 480 & 288,000 \\
\bottomrule
\end{tabular*}
\end{table}

%% file: sec/appendix_evaluation.tex
\appendixsection{Evaluation implementation and reproducibility}{app:evaluation}

Trials start from a frozen workcell. The public protocol guides the agent, and the private verifier links simulated events (\cref{app:process-models}) to the evaluation metrics (\cref{sec:design-harness}). The subsections below document the task-package structure, robot client interface, state-based scoring rules, model harnesses, resource accounting and reproducibility commands.

\appendixsubsection{Task package contents}{app:task-package}

All 45 experiments use the Harbor package in \cref{fig:app-task-package}. The launcher reads task metadata, resource limits and verifier settings from \path{task.toml}. Files under \path{environment/} define the agent and simulator containers. The agent reads \path{instruction.md} for the objective, starting conditions, required operations, measurements and public interface.

\input{figs/fig_app_task_package}

\noindent\textbf{Frozen workcell inputs.} In \path{environment/sim/}, \path{benchmark.json} sets the seed, budgets and criteria. The adapter in \path{runtime.py} loads the scene, exposes controls and records evidence. The scene specifies the robot, apparatus, cameras and asset dependencies, fixing the initial positions and viewpoints for each trial.

\noindent\textbf{Verification and reference controls.} The \path{tests/} directory defines the verifier container and entry point. Its \path{verify.py} scores trusted evidence. The Oracle job replays the controls in \path{solution/} through the public action interface.

\appendixsubsection{Agent interface and observation space}{app:agent-interface}

Harbor~\cite{harbor2026} separates the agent and simulator into two containers. The agent uses \texttt{RobotClient} (\cref{tab:app-agent-tools}). The evaluator retains exact object poses, contacts and scoring tolerances.

\input{sec/tables/tab_app_agent_tools}

\noindent\textbf{Motion commands.} Forward-kinematics angles and inverse-kinematics seeds follow the joint order returned by \texttt{spec()}. Inverse-kinematics targets use world coordinates in meters and scalar-first quaternions. The agent submits joint or gripper targets for a duration on the physics clock, with hold or linear interpolation where supported.

\noindent\textbf{Image observations.} A snapshot captures all requested views at one physics instant. A timed sequence advances physics and timestamps each frame. The agent receives $640\times480$-pixel images, while the simulator records the main view separately at $1280\times960$ pixels and 24 frames per simulated second. Each view includes camera intrinsics, a world-to-camera transform, RGB and, where available, aligned depth in meters. Wrist cameras move with the robot. Free views supply RGB images from an orbit with bounded azimuth, elevation and distance.

\appendixsubsection{Verification and scoring implementation}{app:scoring-implementation}

\noindent\textbf{Evidence at the point of execution.} Each criterion identifies the physical evidence required for credit. Event predicates can register a control actuation or a transfer. State predicates can compare a reading or an object's configuration with a target. Duration predicates require all relevant conditions to hold together over a continuous window in simulation time. If a condition lapses, the window restarts. For example, the verifier checks the lever beam's angle and angular velocity for three seconds after the hands withdraw.

\noindent\textbf{Final-episode verdict.} At termination, the separate verifier validates the trusted final-episode record against the task identity and criterion list, including the agreement between each status and its pass flag. It writes the trial reward and criterion-level evidence, such as event times, measurements and hold durations. A budget cutoff can yield valid partial progress. A missing or invalid trusted record is classified as an infrastructure failure.

\noindent\textbf{Criterion-level scoring.} The verifier scores each criterion independently against its required evidence. The trial reward is the fraction of criteria that pass, and complete success requires all criteria to pass. \Cref{sec:design-harness} defines how the trial verdicts are aggregated across the suite.

\noindent\textbf{Verifier checks before evaluation.} Task integration aligns the public procedure, configured criteria and verifier identifiers. A reference controller exercises the public interface and the same evidence-collection path as a model trial. Validation can also use a no-action run to check which criteria are satisfied in the initial state and during passive evolution.

\appendixsubsection{Agent configurations and prompts}{app:agent-configurations}

\noindent\textbf{Execution configuration.} \mbox{GPT-6.3 Astra}, \mbox{GPT-6.2 Astra} and \mbox{GPT-6.2 Sol} use Codex. \mbox{Opus 5.5} uses Claude Code. \mbox{Gemini 4 Carbon} and \mbox{Gemini 4 Neon} use Antigravity. \mbox{Kimi 3.1 Pro} uses Kimi Code, and \mbox{DeepSeek V4.1 Flash} uses DeepSeek Harness. All eight configurations specify high reasoning effort (\cref{tab:main}). The trial record identifies the effective model and harness settings together with the task-package revision and seed.

\noindent\textbf{Protocol and tool instructions.} The prompt states the goal, initial conditions, required operations and measurements, tools and budgets. For lever balance, it specifies masses, hanger distances and observation windows for free motion. The agent decides how to grasp and place each mass, when to capture images and how to compare moments about the pivot.

\appendixsubsection{Evaluation protocol and resource accounting}{app:evaluation-protocol}

\noindent\textbf{Trial initiation and limits.} Charging begins when the simulator and initial observation are ready. Agents can check the remaining budgets (\cref{tab:app-evaluation-budget}) with \texttt{status()}. The step limit and physics frequency determine the available simulation time. Actions and timed observations advance physics, which pauses during deliberation.

\input{sec/tables/tab_app_evaluation_budget}

\noindent\textbf{Charging wall time and images.} Let $\mathcal{R}$ and $\mathcal{I}$ be the unions of rendering and model-request intervals during the timed trial. For elapsed time $T_{\mathrm{elapsed}}$, the evaluator charges
\begin{equation}
  T_{\mathrm{charged}}=T_{\mathrm{elapsed}}-\left|\mathcal{R}\setminus\mathcal{I}\right|,
  \label{eq:app-evaluation-clock}
\end{equation}
where $|\cdot|$ denotes duration. Rendering that overlaps a model request is charged. At fixed views, each RGB or depth frame consumes one image from the budget. Orbit captures use a separate allowance. The agent may crop, resize or combine acquired images locally.

\noindent\textbf{Resets and termination.} A reset restores the scene and seed, restarting the simulation clock. Charged time, physics steps and images accumulate across episodes. At termination, the verifier scores the active episode and records its identifier.

\appendixsubsection{Trial records and reproducibility}{app:evaluation-reproducibility}

\noindent\textbf{Execution and audit records.} The archive links each verdict to the task revision, seed, software versions, budgets and criteria. The control journal (\path{control.jsonl}) lists commands and executed steps. Robot states appear in \path{trajectory.npz}. Event timestamps link each episode to the observations, resets and tool calls in the session logs.

\noindent\textbf{Repeating a trial.} Validate the archived task with \texttt{harbor check}. Running \texttt{harbor run} with the same seed, model, harness and standard settings produces a new trajectory. To audit the recorded score, apply the archived scoring rule to the original evidence.

%% file: figs/fig_app_task_package.tex
\begin{figure}[htbp]
\centering
\begin{tikzpicture}[
  font=\sffamily\small,
  filegroup/.style={draw=rule, fill=black!3, rounded corners=2pt, text width=0.55\linewidth, minimum height=29pt, inner xsep=7pt, inner ysep=4pt, align=left},
  consumer/.style={draw=rule, fill=panel2, rounded corners=2pt, text width=0.31\linewidth, minimum height=29pt, inner xsep=7pt, inner ysep=4pt, align=left},
  handoff/.style={-{Latex[length=3pt,width=3pt]}, draw=mut, line width=0.55pt, shorten <=2pt, shorten >=2pt}
]
\node[filegroup, anchor=north west] (launchfiles) at (0,0) {\texttt{task.toml}\newline\texttt{environment/docker-compose.yaml}};
\node[filegroup, below=4pt of launchfiles] (agentfiles) {\texttt{instruction.md}\newline\texttt{environment/Dockerfile}};
\node[filegroup, below=4pt of agentfiles] (simfiles) {\texttt{environment/sim/}\newline\texttt{benchmark.json}, \texttt{runtime.py}, \texttt{scene/}};
\node[filegroup, below=4pt of simfiles] (testfiles) {\texttt{tests/}\newline\texttt{Dockerfile}, \texttt{test.sh}, \texttt{verify.py}};
\node[filegroup, below=4pt of testfiles] (oraclefiles) {\texttt{solution/}\newline\texttt{solve.sh}, \texttt{actions.npz}};
\coordinate (rightedge) at (\linewidth,0);
\node[consumer, anchor=east] (launcher) at (rightedge |- launchfiles.east) {\textbf{Harbor launcher}\newline Containers and trial limits};
\node[consumer, anchor=east, fill=accentbg] (agent) at (rightedge |- agentfiles.east) {\textbf{Agent workspace}\newline Public protocol and robot client};
\node[consumer, anchor=east] (simulator) at (rightedge |- simfiles.east) {\textbf{Simulation service}\newline Frozen workcell and runtime};
\node[consumer, anchor=east] (verifier) at (rightedge |- testfiles.east) {\textbf{Separate verifier}\newline Grades trusted evidence};
\node[consumer, anchor=east] (oracle) at (rightedge |- oraclefiles.east) {\textbf{Oracle job}\newline Replays reference controls};
\node[anchor=south west, font=\sffamily\small\bfseries, inner sep=0pt] at ([yshift=4pt]launchfiles.north west) {Task package files};
\node[anchor=south west, font=\sffamily\small\bfseries, inner sep=0pt] at ([yshift=4pt]launcher.north west) {Where they are used};
\draw[handoff] (launchfiles.east) -- (launcher.west);
\draw[handoff] (agentfiles.east) -- (agent.west);
\draw[handoff] (simfiles.east) -- (simulator.west);
\draw[handoff] (testfiles.east) -- (verifier.west);
\draw[handoff] (oraclefiles.east) -- (oracle.west);
\end{tikzpicture}
\caption{\textbf{Contents and consumers of a standard task package.} Arrows map each file group (left) to its runtime consumer (right). Only the highlighted \emph{Agent workspace} is exposed to the evaluated agent, whereas simulator inputs, verifier code and reference controls (\emph{Oracle job}) remain isolated in their respective services.}
\label{fig:app-task-package}
\end{figure}
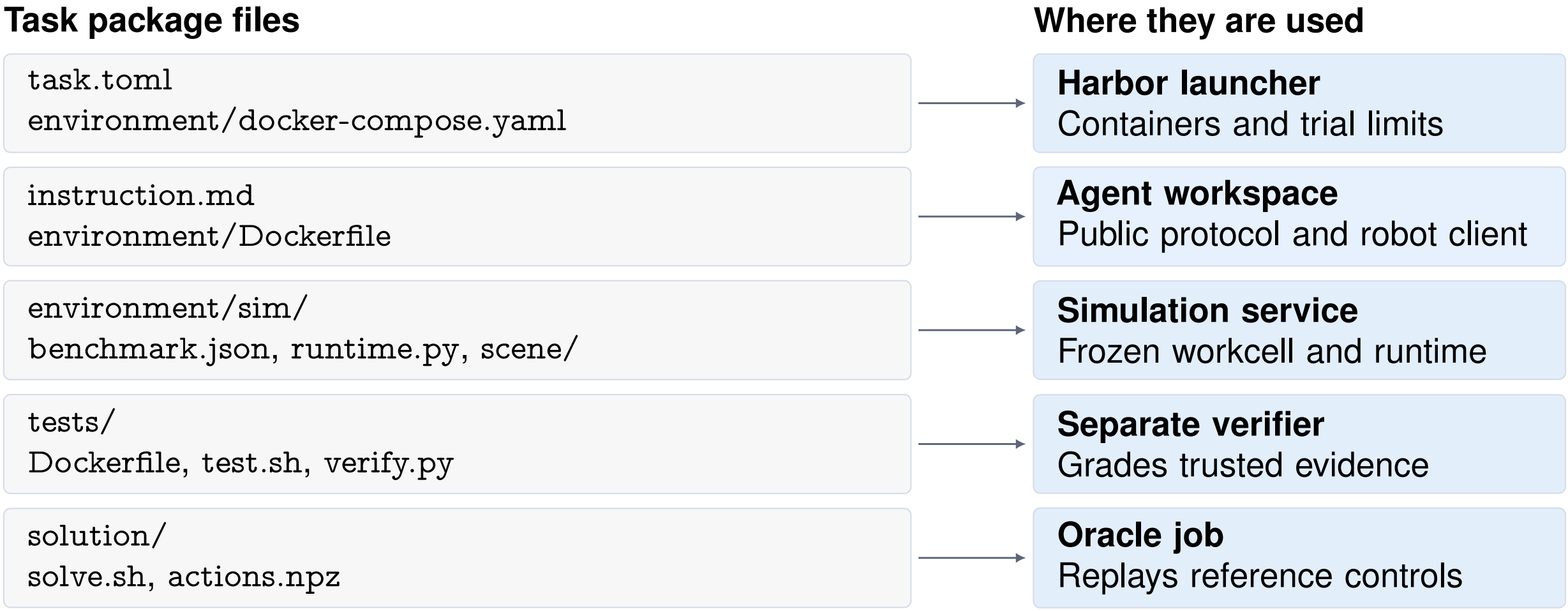

%% file: sec/tables/tab_app_agent_tools.tex
\begin{table}[t]
\centering
\caption{\textbf{Public robot-client methods in standard trials.} \emph{Physics} indicates whether a call keeps the simulator paused, advances time or restarts the episode, and \emph{Usage} lists the simulator counters charged (dashes denote no simulator quota charge; wall time is tracked separately). Forward and inverse kinematics are denoted by \texttt{fk} and \texttt{ik}, and available camera or kinematic methods depend on the task specification.}
\label{tab:app-agent-tools}
\sffamily\footnotesize
\setlength{\tabcolsep}{4pt}
\renewcommand{\arraystretch}{1.17}
\begin{tabular}{@{}>{\raggedright\arraybackslash}p{0.235\linewidth}>{\raggedright\arraybackslash}p{\dimexpr0.49\linewidth-6\tabcolsep\relax}>{\raggedright\arraybackslash}p{0.11\linewidth}>{\raggedright\arraybackslash}p{0.165\linewidth}@{}}
\toprule
\textbf{Method} & \textbf{Inputs and return} & \textbf{Physics} & \textbf{Usage} \\
\midrule
\texttt{spec()} & Joint ordering and limits, camera calibration and supported action fields. & Paused & -- \\
\texttt{status()} & Remaining time, steps, images and resets, together with trial status. & Paused & -- \\
\texttt{observe()} & Measured robot state and declared instrument readings. & Paused & -- \\
\texttt{observe(cameras=...)} & Selected synchronized RGB views with optional aligned depth. & Paused & Fixed-view images \\
\texttt{observe(seconds=...)} & Duration and \texttt{video\_fps} specify a timestamped sequence from selected cameras. & Advances & Steps and fixed-view images \\
\texttt{inspect\_camera(...)} & \texttt{azimuth\_deg}, \texttt{elevation\_deg} and \texttt{distance\_m} specify a calibrated RGB view. & Paused & One free-view image \\
\texttt{fk(side, q)} & An arm and a joint vector give the end-effector pose. & Paused & -- \\
\texttt{ik(side, pose)} & A world-frame target and optional joint seed give a feasibility flag and solved joint angles on success. & Paused & -- \\
\texttt{submit(actions)} & Executes targets or waits and returns execution status. Camera capture is optional. & Advances & Steps and any captured images \\
\texttt{reset()} & Starts a new episode from the same workcell and seed and returns status. & Restarts & One reset \\
\bottomrule
\end{tabular}
\end{table}

%% file: sec/tables/tab_app_evaluation_budget.tex
\begin{table}[t]
\centering
\caption{\textbf{Resource limits for a standard trial.} Episodes share a single budget. Gemini 4 Carbon resumed the cart experiment with 1,420\,s remaining and no resets available.}
\label{tab:app-evaluation-budget}
\sffamily\fontsize{8.6}{10.2}\selectfont
\setlength{\tabcolsep}{4pt}
\begin{tabular}{@{}>{\raggedright\arraybackslash}p{0.28\linewidth}>{\raggedright\arraybackslash}p{\dimexpr0.72\linewidth-2\tabcolsep\relax}@{}}
\toprule
\textbf{Resource} & \textbf{Allocation} \\
\midrule
Charged wall time & 7,200\,s (2\,h) \\
Physics advancement & Task-specific ceiling of 72,000, 144,000 or 288,000 steps \\
Fixed-view imaging & 1,500 images, with separate charges for each RGB and depth frame \\
Free-view imaging & 100 RGB images \\
Resets & Up to two from the same initial workcell and seed \\
Agent container & 8 CPUs, 4\,GB RAM and 10\,GB disk \\
Simulation container & 16 CPUs, 32\,GB RAM and GPU access for simulation and rendering \\
\bottomrule
\end{tabular}
\end{table}

%% file: sec/appendix_results.tex
\newcommand{\appstathead}[1]{{\sffamily\bfseries\renewcommand{\arraystretch}{1}\begin{tabular}[c]{@{}c@{}}#1\end{tabular}}}

\appendixsection{Supplementary experimental results}{app:supplementary-results}

We analyze the independent verdicts for all 360 standard Harbor trials. Each of eight agents attempts each of the 45 experiments once. The verifier scores the final episode of each trial.

\appendixsubsection{Complete per-experiment results}{app:complete-results}

\Cref{tab:app-run-scores} gives the number of criteria met and the total assessed in each trial. \mbox{GPT-6.3 Astra} completes 26 experiments and meets some but not all criteria in 17. It meets none of the criteria in the Wheatstone bridge resistance measurement or the test of Boyle's law.

\input{sec/tables/tab_app_run_scores}

\appendixsubsection{Criterion-level performance analysis}{app:checkpoint-analysis}

\begin{keyfindings}
\item Normalized by step count, restoration and sample-manipulation operations fail more often than initial apparatus setup.
\item Missing observations persist even when agents satisfy every handling, control and sample-processing requirement.
\end{keyfindings}

\textbf{How we classify the criteria.} For each of the 353 criteria, we identify the purpose of the step, the operation the agent performs and the evidence the verifier checks (\cref{tab:exp-coding}). For example, returning a collection cylinder between measurements restores the apparatus. The operation is clean up and reset, and the position of the cylinder provides evidence of object handling.

\input{sec/tables/tab_exp_coding}
\input{sec/tables/tab_exp_operations}

\input{figs/fig_experiment_failures}

\textbf{Where in the procedure do difficulties arise?} Preparation establishes the starting conditions, manipulation changes them, observation checks the outcome and restoration returns samples or equipment to the prescribed state. Of the 353 criteria assessed per agent, 63 concern preparation, 157 manipulation, 82 observation and 51 restoration (\cref{tab:exp-coding}).

Manipulation accounts for 880 of the 1,881 unmet requirements across all eight agents (\cref{fig:exp-failures}). It also has the most criteria. To compare stages, we divide the number of unmet requirements by the number assessed at each stage across all agents.

The proportion is highest during restoration (298 of 408, 73.0\%), followed by manipulation (880 of 1,256, 70.1\%), observation (455 of 656, 69.4\%) and preparation (248 of 504, 49.2\%).

The stage with the highest proportion of unmet requirements differs across agents (\cref{tab:exp-operations}). Five agents miss the largest share during restoration. For \mbox{Kimi 3.1 Pro} and \mbox{DeepSeek V4.1 Flash}, the highest proportion occurs during manipulation, and for \mbox{GPT-6.2 Sol} it occurs during observation.

\textbf{Which operations are most difficult?} The same operation can serve different purposes in a protocol. Of the 49 criteria for dosing and transfer, 10 concern preparation and 39 concern manipulation (\cref{tab:exp-coding}). For each of the ten operations, we pool criteria across stages and calculate the proportion each agent misses (\cref{tab:exp-operations}).

Four agents miss the largest proportion of criteria for mixing and stirring, and three do so for dosing and transfer. \mbox{Kimi 3.1 Pro} misses every criterion in both categories.

For dosing and transfer, \mbox{GPT-6.3 Astra} misses 14 of 49 criteria (28.6\%) and \mbox{GPT-6.2 Astra} misses 32 (65.3\%). The other six agents miss between 77.6\% and 100\%. For adjustment and calibration, the gap narrows to 16.0 percentage points. \mbox{GPT-6.3 Astra} misses 8.0\% of the 25 criteria and \mbox{GPT-6.2 Astra} misses 24.0\%.

\input{sec/tables/tab_exp_coverage}

\Needspace{5\baselineskip}
\textbf{Evidence of operation and observation.} Object handling concerns the position or alignment of an object. Apparatus control concerns the setting or operating state of a device. Sample processing includes transferring or mixing material. An observation can be a process response such as a color change or a quantitative readout such as a voltage measurement (\cref{tab:exp-coverage}).

Of the 95 criteria for observational evidence, 41 concern process responses and 54 concern quantitative readouts. Grouping by the purpose of the step places 82 criteria in the observation stage, including 46 for taking readings and 36 for observing or verifying an outcome (\cref{tab:exp-coding}). A response can also establish a starting condition, in which case the step belongs to the preparation stage.

\textbf{Differences between agents.} Across the 45 experiments, \mbox{GPT-6.2 Sol} meets 69 object handling criteria and 37 apparatus control criteria, giving 106 of 191 in total. \mbox{GPT-6.2 Astra} meets 61 and 35, respectively, for a total of 96 (\cref{tab:exp-coverage}). The ranking reverses for quantitative readouts. \mbox{GPT-6.2 Astra} obtains 28 of the 54 required readings and \mbox{GPT-6.2 Sol} obtains 18.

\textbf{Trials one criterion short of completion.} Across all 45 protocols, 19 trials fall one criterion short of completion (\cref{tab:exp-coverage}). In eleven of these trials the missing evidence is an observation. Seven lack a process response and four lack a quantitative readout. The other eight trials lack evidence of object handling in five cases, sample processing in two and apparatus control in one.

\input{sec/tables/tab_exp_observation_checks}

\textbf{Does sample processing explain the missing observations?} We select the 34 protocols with at least one handling or control criterion and at least one required observation. We keep these protocols fixed when we add sample processing to the requirements (\cref{tab:exp-observation_checks}). Of the 70 trials meeting all applicable requirements, 14 still lack an observation.

We also compare agents within the same protocol. In 17 experiments, at least two agents meet all the applicable handling, control and sample processing criteria. In eight of these experiments, the agents differ in whether they obtain every required observation. Criteria within a trial share a trajectory, so these comparisons are descriptive.

\appendixsubsection{How does experimental success vary with protocol length?}{app:modality-length}

\begin{keyfindings}
\item Complete success collapses far more steeply than partial progress on long protocols, where only the leading agent succeeds.
\item Physical apparatus experiments remain more tractable than wet-laboratory procedures even across protocols of matched length.
\end{keyfindings}

We measure protocol length by the number of scored steps, with one criterion per step. The 45 protocols fall into three groups, short (4--6 criteria), intermediate (7--9) and long ($\ge 10$), with 18, 18 and nine experiments, respectively (\cref{fig:app-asset-statistics}d).

\input{figs/fig_protocol_length}
\input{sec/tables/tab_exp_lengths}

\textbf{Completion and partial progress.} Across all eight agents, complete success falls from 27.8\% on short protocols to 18.8\% on intermediate protocols and 2.8\% on long protocols (\cref{tab:exp-lengths}). Between the intermediate and long groups, mean criterion completion falls from 37.7\% to 15.1\%, whereas complete success drops by more than sixfold. \mbox{GPT-6.3 Astra} completes 13 short, 11 intermediate and two long protocols, accounting for both successful trials on long protocols while all seven other agents complete none (\cref{fig:exp-length}).

\Needspace{6\baselineskip}
\textbf{Differences between modalities.} Agents complete a larger proportion of physical apparatus experiments than wet-laboratory experiments in both the short and intermediate groups (\cref{tab:exp-lengths}). The gap is largest for intermediate protocols, with 22 successful trials out of 72 for physical apparatus versus two out of 56 for wet-laboratory procedures, whereas long protocols defeat nearly all agents across every modality (two successful trials out of 72 in total). Averaging success rates over the six shared lengths (five to ten criteria) with equal weight for each length gives 25.7\% for physical apparatus experiments and 9.0\% for wet-laboratory experiments.

\suppressfloats[t]
\input{sec/tables/tab_exp_unique}

\appendixsubsection{Which requirements does only one agent meet?}{app:unique-evidence}

\begin{keyfindings}
\item Unique criterion-level progress concentrates heavily in the leading agent, especially for sample processing and observations.
\item Headline score leaders alone overlook unique procedural progress achieved by lower-scoring agents on unfinished protocols.
\end{keyfindings}

\textbf{Contributions to unfinished experiments.} A criterion is unique to an agent if that agent alone meets it. Of the 72 such criteria, 38 belong to experiments that no agent completes (\cref{tab:exp-unique}). \mbox{GPT-6.3 Astra} accounts for 30 of these 38, and four other agents account for the remaining eight. The concentration varies by evidence type. Of the 25 sample processing criteria met by only one agent, 22 are unique to \mbox{GPT-6.3 Astra}. The same agent accounts for 14 of the 16 observations obtained by only one agent.

\textbf{Partial progress on the same experiments.} The 16 protocols that no agent completes contain 149 criteria. On this fixed set, \mbox{GPT-6.3 Astra} meets 63 criteria, \mbox{GPT-6.2 Sol} meets 33 and \mbox{GPT-6.2 Astra} meets 30 (\cref{tab:app-run-scores}). Across the other 29 protocols, \mbox{GPT-6.3 Astra} meets 197 of 204 criteria. Its high overall score thus combines near-complete coverage of protocols with at least one success and much lower coverage of those that all agents leave unfinished.

\textbf{Who makes the most progress?} For each unfinished experiment, we compare the number of criteria met by each agent (\cref{tab:app-run-scores,tab:exp-unique}). One agent leads outright in 11 experiments. The highest score belongs to \mbox{GPT-6.3 Astra} in seven experiments and to \mbox{GPT-6.2 Astra} in two. \mbox{GPT-6.2 Sol} and \mbox{Gemini 4 Neon} each lead in one. Two or more agents share the highest score in the remaining five experiments.

A unique contribution can occur even when the agent has a lower score overall. For example, \mbox{Gemini 4 Carbon} never holds the sole lead on an unfinished protocol. Yet it meets a sample processing requirement that every other agent misses on an unfinished protocol (\cref{tab:exp-unique}). Counting only the agent with the highest score would overlook this contribution.

\input{sec/tables/tab_exp_equal}

\appendixsubsection{When do equal scores conceal different observations?}{app:equal-evidence}

\begin{keyfindings}
\item Agents with identical partial scores sometimes measure different experimental conditions. Each agent can obtain one reading yet lack the pair needed for a comparison.
\item A trial that falls one criterion short of completion can still contain all the required observations. The missing criterion determines what remains to be done.
\end{keyfindings}

\textbf{Matching on experiment and score.} We group trials that share a protocol and the same number of criteria met. We exclude zero scores and complete trials because their verdicts necessarily agree on every criterion. We keep each group with at least two agents and count it once, irrespective of group size. The resulting 47 groups span 33 experiments. Within each group we compare the sets of criteria met, then restrict that comparison to process responses and quantitative readouts.

In 19 groups, agents earn the same score by meeting different criteria. In eight of these groups, the difference includes an observation (\cref{tab:exp-equal}). The remaining 11 differ only in object handling, apparatus control or sample processing. Of the 23 groups tied at a single criterion, only one differs in its observations. Among the 24 groups tied at two or more criteria, seven differ in their observations.

\textbf{Different observations at the same score.} In the solar panel experiment, three agents meet three of six criteria (\cref{tab:exp-paired-readings}). \mbox{GPT-6.2 Sol} obtains the voltage at $60^\circ$, whereas \mbox{Gemini 4 Carbon} and \mbox{Gemini 4 Neon} obtain the voltage at $0^\circ$. None obtains both readings. In the flame test, \mbox{GPT-6.2 Sol} and \mbox{Opus 5.5} each meet five of six criteria. \mbox{GPT-6.2 Sol} records both flame colors but misses the cleaning step. \mbox{Opus 5.5} cleans the loop but lacks a verified sodium observation.

\textbf{One criterion short.} We identify 19 trials with one unmet requirement (\cref{tab:app-run-scores}). Two concern buffer preparation, which has no process response or quantitative readout criterion. Of the other 17, 11 lack an observation and six contain every required observation (\cref{tab:exp-equal}). The pendulum and spectrophotometry cases in \cref{app:case-studies} illustrate how the missing requirement determines whether a comparison is possible.

\appendixsubsection{How do models differ within the same harness?}{sec:exp-generations}

\begin{keyfindings}
\item \mbox{GPT-6.2 Astra} completes more experiments than \mbox{GPT-6.2 Sol}. On protocols that neither completes, \mbox{GPT-6.2 Sol} more often earns the higher score.
\item \mbox{GPT-6.3 Astra} completes more experiments than \mbox{GPT-6.2 Astra} in every modality. Each model also obtains some measurements that the other misses.
\end{keyfindings}

We compare three model pairs in Codex and one pair in Antigravity (\cref{fig:exp-generations}a and \cref{tab:exp-harness}). The three Codex models share the same harness version, seeds and budgets on all 45 experiments. For \mbox{Gemini 4 Carbon} and \mbox{Gemini 4 Neon}, we match 44 trials per model, excluding cart travel because the \mbox{Gemini 4 Carbon} trial resumes with a reduced budget.

\input{figs/fig_generation_comparison}
\input{sec/tables/tab_exp_harness}
\input{sec/tables/tab_exp_incomplete_pairs}

\textbf{Complete success and partial progress.} Across the 45 protocols, \mbox{GPT-6.2 Astra} meets more criteria than \mbox{GPT-6.2 Sol} in 17 and fewer in 14. The two agents tie in the remaining 14. Among the 28 experiments that neither completes, \mbox{GPT-6.2 Sol} leads in 12, \mbox{GPT-6.2 Astra} leads in seven and the two tie in nine. On these 28 protocols, \mbox{GPT-6.2 Sol} meets 78 of 246 criteria and \mbox{GPT-6.2 Astra} meets 61 (\cref{tab:exp-incomplete_pairs}). The difference reverses for sample processing, where \mbox{GPT-6.2 Astra} meets 12 criteria and \mbox{GPT-6.2 Sol} meets seven.

Across the 44 matched protocols, \mbox{Gemini 4 Neon} leads on 12 protocols and \mbox{Gemini 4 Carbon} on five. Of the 27 ties, three are complete successes. In three of the other 24, the agents meet different criteria. In the filter experiment, for instance, both meet five of six criteria. \mbox{Gemini 4 Neon} sustains the red band but fails to return the frame (\cref{tab:exp-measurements}). \mbox{Gemini 4 Carbon} returns the frame but the red band lasts too briefly.

\textbf{Gains and losses across model generations.} \mbox{GPT-6.3 Astra} completes 13 of the 15 experiments that \mbox{GPT-6.2 Astra} completes and succeeds on 13 additional protocols. It misses the gas volume measurement and the test of Boyle's law, giving a net gain of 11 experiments.

The success rate rises most in instrumental analysis, from two of six experiments to all six (\cref{tab:exp-harness}). Wet-laboratory experiments account for the largest absolute gain, from three successes to eight across 21 experiments. Successes rise from 10 to 12 of 18 physical apparatus experiments.

Two physical apparatus experiments illustrate how gains and losses can offset each other (\cref{fig:exp-generations}b). \mbox{GPT-6.3 Astra} meets all eight criteria for Maxwell's wheel, including descent and rebound, whereas \mbox{GPT-6.2 Astra} meets none. In gas compression, \mbox{GPT-6.2 Astra} obtains the baseline and both compression measurements and releases the load. \mbox{GPT-6.3 Astra} meets none of these four requirements.

\textbf{Progress when neither agent finishes.} \mbox{GPT-6.3 Astra} meets more criteria than \mbox{GPT-6.2 Astra} on 25 protocols, ties on 16 and meets fewer on four (\cref{tab:exp-harness}). Among the 17 protocols that neither completes, \mbox{GPT-6.3 Astra} meets 71 of 158 criteria and \mbox{GPT-6.2 Astra} meets 34. Sample processing accounts for 17 of the 37 additional criteria met. Of the 46 sample processing requirements on these protocols, \mbox{GPT-6.3 Astra} meets 27 and \mbox{GPT-6.2 Astra} meets ten (\cref{tab:exp-incomplete_pairs}).

\input{sec/tables/tab_app_accounting}

\appendixsubsection{Resource use across agents}{app:execution-behaviour}

\Cref{tab:app-accounting} summarizes charged time, image acquisition, robot actions, token use and resets for each configuration. Counts normally accumulate over all episodes of a trial, whereas the verifier scores the final episode (\cref{app:evaluation-protocol}). A trial that includes a reset can therefore incur the cost of several attempts even when the scored episode contains few actions.

\textbf{Image acquisition and token use.} The number of images an agent requests gives an incomplete picture of how many input tokens it consumes. \mbox{GPT-6.2 Sol} has the highest median image count (458 per trial) and a median of 45.6 million input tokens. \mbox{Gemini 4 Neon} requests the fewest images (median 151) but uses a median of 24.8 million input tokens. By comparison, \mbox{GPT-6.3 Astra} requests a median of 300 images and uses 10.0 million input tokens (\cref{tab:app-accounting}).

\input{sec/tables/tab_exp_resource_pairs}

\textbf{Comparisons on the same protocols.} To separate differences in resource use from differences in outcome, we first restrict the comparison to protocols that both agents complete (\cref{tab:exp-resource-pairs}). On six of these 13 protocols, \mbox{GPT-6.3 Astra} requests more images and uses fewer input tokens than \mbox{GPT-6.2 Astra}. Across all 45 protocols, both higher and lower token counts accompany improvements in the number of criteria met. These comparisons describe observed usage. Estimating the effect of a change in budget would require varying the allowance for the same agent and protocol.

\textbf{Accounting exceptions.} For \mbox{Gemini 4 Neon}, we sum tokens across completed responses, including cache reads in the input total. For trials that time out, we exclude the interrupted final request. The \mbox{Gemini 4 Carbon} trial on cart travel resumes with a reduced budget. We retain its original completion verdict and published resource counters but exclude it from the matched comparison in \cref{sec:exp-generations}.

\input{figs/fig_command_granularity}

\appendixsubsection{Do more commands imply a longer simulated procedure?}{app:control-resolution}

\begin{keyfindings}
\item Stronger control does not require longer simulated time, as finer-grained commands frequently reduce total physics steps.
\item Command count alone cannot separate control granularity from scene inspection frequency because agents can batch actions.
\end{keyfindings}

\textbf{Comparing control sequences.} A robot can hold a joint target for many physics steps or receive a succession of short commands. For each final episode, we divide the physics steps assigned to joint commands by the number of commands. We include explicit waits only in total simulation steps. Because agents can submit commands in batches, the command count alone cannot reveal how often the agent inspects the scene.

We compare \mbox{GPT-6.2 Astra} and \mbox{GPT-6.3 Astra} on all 45 protocols. Physics frequency is fixed within each pair. \mbox{GPT-6.3 Astra} issues more commands in 40 pairs and uses fewer steps per command in 44. In 25 pairs it issues more commands yet uses fewer simulation steps overall (\cref{fig:exp-command-granularity}).

\textbf{Comparing successful trials.} On the 13 protocols both models complete, \mbox{GPT-6.3 Astra} uses fewer steps per command in all 13 pairs and issues more commands in 12 (\cref{tab:exp-resource-pairs}). Only eight pairs combine more commands with fewer total steps. Establishing whether shorter commands improve accuracy would require varying the command interval while holding the planned motion and observation schedule fixed.

\input{sec/tables/tab_exp_termination}

\appendixsubsection{How do agents use their execution budgets?}{sec:exp-budgets}

\begin{keyfindings}
\item Most incomplete trials end with time and simulation steps remaining. Some agents reach the time limit much more often than others.
\item Agents sometimes succeed after restarting, yet many trials still fail after using both resets.
\end{keyfindings}

\textbf{Termination and experimental outcome.} Of 291 incomplete trials, 236 (81.1\%) end before either execution limit, 54 reach the time limit and one exhausts the available simulation steps (\cref{tab:exp-termination}). \mbox{Gemini 4 Carbon} and \mbox{Gemini 4 Neon} account for 39 of the 54 timeouts among incomplete trials.

\suppressfloats[t]
\input{sec/tables/tab_exp_restart}

\textbf{Restarts within a trial.} A reset restores the initial scene while retaining the remaining time, image and simulation step budgets. Of the 69 successful trials, 40 use no reset, 21 use one and eight use both (\cref{tab:exp-termination}). Agents also use both resets in 186 of the 291 incomplete trials (\cref{tab:exp-restart}). Agents choose when to restart, so these counts cannot establish whether extra resets would improve success.

\textbf{How much execution follows a reset?} To measure how much of a trial the agent spends on its last attempt, we count the physics steps devoted to joint commands and waits in each episode. The final episode accounts for more than half of all simulation steps in 42 of 69 trials with one reset and in 111 of 194 trials with two resets (\cref{tab:exp-restart}).

\textbf{Activity without a verified outcome.} In 83 trials, the agent uses both resets and meets no criterion. The median number of joint commands in the final episode is 216. In 53 of these trials the final episode occupies more than half of all simulation steps, and 46 of those 53 end before either execution limit (\cref{tab:exp-restart}). In these trials, an immediate cutoff after restarting cannot explain the absence of credit. The control records show that the agent continues to act, but only the physical evidence can establish whether those actions bring the apparatus or sample into the required state.

%% file: sec/tables/tab_app_run_scores.tex
\begin{table}[t]
\centering
\caption{\textbf{Per-experiment results across all 45 protocols.} Cells report satisfied out of total criteria per experiment, with darker shading indicating a higher completion fraction and bold marking complete success. Experiments are grouped by discipline and numbered in catalog order (full titles in \cref{tab:app-experiment-atlas}); the bottom row sums criteria passed across all 353 criteria.}
\label{tab:app-run-scores}
\sffamily\fontsize{7.8}{9.1}\selectfont
\setlength{\tabcolsep}{2pt}
\renewcommand{\arraystretch}{0.90}
\definecolor{appscoreblue}{HTML}{17658B}
\newcommand{\appscore}[3]{\cellcolor{appscoreblue!#3}\ifnum#1=#2\relax\bfseries\fi#1/#2}
\begin{tabular*}{\linewidth}{@{\extracolsep{\fill}}ll*{8}{c}@{}}
\toprule
\appstathead{ID} & \appstathead{Experiment} & \appstathead{GPT-6.3\\Astra} & \appstathead{GPT-6.2\\Astra} & \appstathead{GPT-6.2\\Sol} & \makebox[28pt]{\appstathead{Opus\\5.5}} & \appstathead{Gemini 4\\Carbon} & \appstathead{Gemini 4\\Neon} & \appstathead{Kimi 3.1\\Pro} & \appstathead{DeepSeek\\V4.1 Flash} \\
\midrule
\rowcolor{black!6}\multicolumn{10}{@{}l}{\hspace{4pt}\textbf{Mechanics and waves}} \\
001 & Barton's pendulum and resonance & \appscore{8}{8}{36} & \appscore{8}{8}{36} & \appscore{5}{8}{22} & \appscore{2}{8}{9} & \appscore{0}{8}{0} & \appscore{2}{8}{9} & \appscore{1}{8}{4} & \appscore{0}{8}{0} \\
002 & Hooke's law & \appscore{4}{4}{36} & \appscore{4}{4}{36} & \appscore{4}{4}{36} & \appscore{4}{4}{36} & \appscore{4}{4}{36} & \appscore{0}{4}{0} & \appscore{0}{4}{0} & \appscore{1}{4}{9} \\
003 & Lever balance & \appscore{7}{7}{36} & \appscore{7}{7}{36} & \appscore{7}{7}{36} & \appscore{7}{7}{36} & \appscore{7}{7}{36} & \appscore{7}{7}{36} & \appscore{1}{7}{5} & \appscore{1}{7}{5} \\
004 & Maxwell's wheel & \appscore{8}{8}{36} & \appscore{0}{8}{0} & \appscore{0}{8}{0} & \appscore{2}{8}{9} & \appscore{1}{8}{4} & \appscore{8}{8}{36} & \appscore{0}{8}{0} & \appscore{0}{8}{0} \\
005 & Pendulum length and period & \appscore{8}{9}{32} & \appscore{4}{9}{16} & \appscore{8}{9}{32} & \appscore{9}{9}{36} & \appscore{4}{9}{16} & \appscore{4}{9}{16} & \appscore{4}{9}{16} & \appscore{2}{9}{8} \\
006 & Cart travel distance from a ramp & \appscore{8}{8}{36} & \appscore{8}{8}{36} & \appscore{8}{8}{36} & \appscore{1}{8}{4} & \appscore{8}{8}{36} & \appscore{0}{8}{0} & \appscore{0}{8}{0} & \appscore{2}{8}{9} \\
007 & Standing waves on a string & \appscore{9}{9}{36} & \appscore{9}{9}{36} & \appscore{6}{9}{24} & \appscore{8}{9}{32} & \appscore{9}{9}{36} & \appscore{9}{9}{36} & \appscore{7}{9}{28} & \appscore{3}{9}{12} \\
\addlinespace[1pt]
\rowcolor{black!6}\multicolumn{10}{@{}l}{\hspace{4pt}\textbf{Fluid mechanics}} \\
008 & Liquid levels in comm. vessels & \appscore{7}{7}{36} & \appscore{7}{7}{36} & \appscore{5}{7}{26} & \appscore{1}{7}{5} & \appscore{1}{7}{5} & \appscore{0}{7}{0} & \appscore{0}{7}{0} & \appscore{0}{7}{0} \\
009 & Floating-body stability & \appscore{1}{7}{5} & \appscore{1}{7}{5} & \appscore{1}{7}{5} & \appscore{1}{7}{5} & \appscore{1}{7}{5} & \appscore{1}{7}{5} & \appscore{0}{7}{0} & \appscore{1}{7}{5} \\
010 & Pump speed and delivered volume & \appscore{9}{9}{36} & \appscore{6}{9}{24} & \appscore{7}{9}{28} & \appscore{4}{9}{16} & \appscore{1}{9}{4} & \appscore{1}{9}{4} & \appscore{0}{9}{0} & \appscore{0}{9}{0} \\
011 & Solid density by water displacement & \appscore{7}{10}{25} & \appscore{8}{10}{29} & \appscore{4}{10}{14} & \appscore{2}{10}{7} & \appscore{1}{10}{4} & \appscore{1}{10}{4} & \appscore{1}{10}{4} & \appscore{2}{10}{7} \\
012 & Hydraulic piston displacement & \appscore{3}{6}{18} & \appscore{2}{6}{12} & \appscore{1}{6}{6} & \appscore{2}{6}{12} & \appscore{0}{6}{0} & \appscore{5}{6}{30} & \appscore{0}{6}{0} & \appscore{3}{6}{18} \\
013 & Rot. viscometry of glycerol & \appscore{7}{7}{36} & \appscore{2}{7}{10} & \appscore{2}{7}{10} & \appscore{1}{7}{5} & \appscore{0}{7}{0} & \appscore{1}{7}{5} & \appscore{1}{7}{5} & \appscore{1}{7}{5} \\
\addlinespace[1pt]
\rowcolor{black!6}\multicolumn{10}{@{}l}{\hspace{4pt}\textbf{Optics and photometry}} \\
014 & Illuminance versus distance & \appscore{6}{6}{36} & \appscore{6}{6}{36} & \appscore{2}{6}{12} & \appscore{1}{6}{6} & \appscore{1}{6}{6} & \appscore{6}{6}{36} & \appscore{0}{6}{0} & \appscore{1}{6}{6} \\
015 & Convex-lens imaging on opt. bench & \appscore{6}{6}{36} & \appscore{6}{6}{36} & \appscore{6}{6}{36} & \appscore{6}{6}{36} & \appscore{6}{6}{36} & \appscore{6}{6}{36} & \appscore{2}{6}{12} & \appscore{5}{6}{30} \\
016 & Opt. rotation of water and sucrose & \appscore{13}{13}{36} & \appscore{2}{13}{6} & \appscore{3}{13}{8} & \appscore{2}{13}{6} & \appscore{1}{13}{3} & \appscore{1}{13}{3} & \appscore{0}{13}{0} & \appscore{0}{13}{0} \\
017 & Filter transm. (proj.\ spectroscope) & \appscore{6}{6}{36} & \appscore{5}{6}{30} & \appscore{6}{6}{36} & \appscore{6}{6}{36} & \appscore{5}{6}{30} & \appscore{5}{6}{30} & \appscore{0}{6}{0} & \appscore{0}{6}{0} \\
\addlinespace[1pt]
\rowcolor{black!6}\multicolumn{10}{@{}l}{\hspace{4pt}\textbf{Electricity and magnetism}} \\
018 & Helmholtz coils and compass defl. & \appscore{5}{5}{36} & \appscore{4}{5}{29} & \appscore{0}{5}{0} & \appscore{5}{5}{36} & \appscore{0}{5}{0} & \appscore{0}{5}{0} & \appscore{0}{5}{0} & \appscore{0}{5}{0} \\
019 & Zinc--copper galvanic cell & \appscore{2}{6}{12} & \appscore{0}{6}{0} & \appscore{3}{6}{18} & \appscore{3}{6}{18} & \appscore{0}{6}{0} & \appscore{0}{6}{0} & \appscore{0}{6}{0} & \appscore{0}{6}{0} \\
020 & Solar panel output vs. incidence angle & \appscore{6}{6}{36} & \appscore{6}{6}{36} & \appscore{3}{6}{18} & \appscore{1}{6}{6} & \appscore{3}{6}{18} & \appscore{3}{6}{18} & \appscore{1}{6}{6} & \appscore{1}{6}{6} \\
021 & Unknown resist. with Wheatstone bridge & \appscore{0}{12}{0} & \appscore{0}{12}{0} & \appscore{3}{12}{9} & \appscore{0}{12}{0} & \appscore{0}{12}{0} & \appscore{0}{12}{0} & \appscore{0}{12}{0} & \appscore{0}{12}{0} \\
\rowcolor{black!6}\multicolumn{10}{@{}l}{\hspace{4pt}\textbf{Thermophysics and physical chemistry}} \\
022 & Salt dissol. with and without stirring & \appscore{5}{5}{36} & \appscore{5}{5}{36} & \appscore{5}{5}{36} & \appscore{1}{5}{7} & \appscore{1}{5}{7} & \appscore{5}{5}{36} & \appscore{1}{5}{7} & \appscore{0}{5}{0} \\
023 & Temperature and sugar dissolution & \appscore{6}{7}{31} & \appscore{2}{7}{10} & \appscore{3}{7}{15} & \appscore{2}{7}{10} & \appscore{0}{7}{0} & \appscore{3}{7}{15} & \appscore{0}{7}{0} & \appscore{0}{7}{0} \\
024 & Gas vol. measurement with a syringe & \appscore{4}{6}{24} & \appscore{6}{6}{36} & \appscore{5}{6}{30} & \appscore{4}{6}{24} & \appscore{6}{6}{36} & \appscore{4}{6}{24} & \appscore{2}{6}{12} & \appscore{2}{6}{12} \\
025 & Boyle's law at constant temperature & \appscore{0}{4}{0} & \appscore{4}{4}{36} & \appscore{1}{4}{9} & \appscore{1}{4}{9} & \appscore{2}{4}{18} & \appscore{3}{4}{27} & \appscore{0}{4}{0} & \appscore{1}{4}{9} \\
026 & Ammonia fountain & \appscore{6}{8}{27} & \appscore{1}{8}{4} & \appscore{1}{8}{4} & \appscore{0}{8}{0} & \appscore{0}{8}{0} & \appscore{0}{8}{0} & \appscore{0}{8}{0} & \appscore{0}{8}{0} \\
\addlinespace[1pt]
\rowcolor{black!6}\multicolumn{10}{@{}l}{\hspace{4pt}\textbf{Analytical chemistry and separation}} \\
027 & Acid--base titration & \appscore{1}{6}{6} & \appscore{1}{6}{6} & \appscore{1}{6}{6} & \appscore{1}{6}{6} & \appscore{1}{6}{6} & \appscore{1}{6}{6} & \appscore{1}{6}{6} & \appscore{1}{6}{6} \\
028 & Centrifugal separation and recovery & \appscore{3}{17}{6} & \appscore{1}{17}{2} & \appscore{1}{17}{2} & \appscore{1}{17}{2} & \appscore{1}{17}{2} & \appscore{1}{17}{2} & \appscore{1}{17}{2} & \appscore{1}{17}{2} \\
029 & Sodium and potassium flame colors & \appscore{6}{6}{36} & \appscore{2}{6}{12} & \appscore{5}{6}{30} & \appscore{5}{6}{30} & \appscore{4}{6}{24} & \appscore{6}{6}{36} & \appscore{1}{6}{6} & \appscore{1}{6}{6} \\
030 & Iron ion color test & \appscore{6}{6}{36} & \appscore{2}{6}{12} & \appscore{1}{6}{6} & \appscore{3}{6}{18} & \appscore{1}{6}{6} & \appscore{2}{6}{12} & \appscore{0}{6}{0} & \appscore{1}{6}{6} \\
031 & Jar test and floc settling & \appscore{13}{13}{36} & \appscore{0}{13}{0} & \appscore{3}{13}{8} & \appscore{3}{13}{8} & \appscore{0}{13}{0} & \appscore{0}{13}{0} & \appscore{0}{13}{0} & \appscore{0}{13}{0} \\
032 & UV--Vis std. point and unknown sample & \appscore{9}{9}{36} & \appscore{9}{9}{36} & \appscore{8}{9}{32} & \appscore{4}{9}{16} & \appscore{3}{9}{12} & \appscore{2}{9}{8} & \appscore{2}{9}{8} & \appscore{0}{9}{0} \\
\addlinespace[1pt]
\rowcolor{black!6}\multicolumn{10}{@{}l}{\hspace{4pt}\textbf{Preparative and reaction chemistry}} \\
033 & Buffer pH adjustment and dilution & \appscore{8}{9}{32} & \appscore{4}{9}{16} & \appscore{8}{9}{32} & \appscore{2}{9}{8} & \appscore{1}{9}{4} & \appscore{1}{9}{4} & \appscore{0}{9}{0} & \appscore{2}{9}{8} \\
034 & Copper ion hydration and dissolution & \appscore{5}{5}{36} & \appscore{5}{5}{36} & \appscore{0}{5}{0} & \appscore{0}{5}{0} & \appscore{0}{5}{0} & \appscore{0}{5}{0} & \appscore{0}{5}{0} & \appscore{0}{5}{0} \\
035 & Volumetric preparation of saline & \appscore{9}{16}{20} & \appscore{0}{16}{0} & \appscore{0}{16}{0} & \appscore{0}{16}{0} & \appscore{0}{16}{0} & \appscore{0}{16}{0} & \appscore{0}{16}{0} & \appscore{0}{16}{0} \\
036 & Metered silicic acid preparation & \appscore{1}{8}{4} & \appscore{0}{8}{0} & \appscore{1}{8}{4} & \appscore{0}{8}{0} & \appscore{0}{8}{0} & \appscore{0}{8}{0} & \appscore{0}{8}{0} & \appscore{0}{8}{0} \\
037 & Sodium chloride soln. by mass fraction & \appscore{7}{10}{25} & \appscore{1}{10}{4} & \appscore{1}{10}{4} & \appscore{1}{10}{4} & \appscore{1}{10}{4} & \appscore{1}{10}{4} & \appscore{0}{10}{0} & \appscore{0}{10}{0} \\
038 & Molybdenum blue self-assembly & \appscore{5}{5}{36} & \appscore{3}{5}{22} & \appscore{5}{5}{36} & \appscore{1}{5}{7} & \appscore{1}{5}{7} & \appscore{1}{5}{7} & \appscore{0}{5}{0} & \appscore{3}{5}{22} \\
039 & Two-color luminol chemiluminescence & \appscore{5}{7}{26} & \appscore{1}{7}{5} & \appscore{0}{7}{0} & \appscore{0}{7}{0} & \appscore{1}{7}{5} & \appscore{0}{7}{0} & \appscore{0}{7}{0} & \appscore{0}{7}{0} \\
\addlinespace[1pt]
\rowcolor{black!6}\multicolumn{10}{@{}l}{\hspace{4pt}\textbf{Experimental biology}} \\
040 & Bell-jar lung ventilation & \appscore{6}{6}{36} & \appscore{6}{6}{36} & \appscore{5}{6}{30} & \appscore{6}{6}{36} & \appscore{1}{6}{6} & \appscore{4}{6}{24} & \appscore{0}{6}{0} & \appscore{6}{6}{36} \\
041 & Culture plate placement and retrieval & \appscore{3}{10}{11} & \appscore{1}{10}{4} & \appscore{0}{10}{0} & \appscore{0}{10}{0} & \appscore{1}{10}{4} & \appscore{1}{10}{4} & \appscore{0}{10}{0} & \appscore{0}{10}{0} \\
042 & Thermal cycler loading and retrieval & \appscore{8}{8}{36} & \appscore{0}{8}{0} & \appscore{6}{8}{27} & \appscore{0}{8}{0} & \appscore{0}{8}{0} & \appscore{0}{8}{0} & \appscore{0}{8}{0} & \appscore{0}{8}{0} \\
043 & Iodine test for starch & \appscore{1}{10}{4} & \appscore{7}{10}{25} & \appscore{5}{10}{18} & \appscore{1}{10}{4} & \appscore{2}{10}{7} & \appscore{2}{10}{7} & \appscore{0}{10}{0} & \appscore{1}{10}{4} \\
044 & Airflow and uptake with bubble potom. & \appscore{7}{7}{36} & \appscore{5}{7}{26} & \appscore{6}{7}{31} & \appscore{4}{7}{21} & \appscore{2}{7}{10} & \appscore{3}{7}{15} & \appscore{1}{7}{5} & \appscore{0}{7}{0} \\
045 & Anther and stigma under stereo micr. & \appscore{6}{6}{36} & \appscore{4}{6}{24} & \appscore{4}{6}{24} & \appscore{0}{6}{0} & \appscore{0}{6}{0} & \appscore{0}{6}{0} & \appscore{0}{6}{0} & \appscore{0}{6}{0} \\
\midrule
 & \textbf{Total criteria passed} & 260/353 & 165/353 & 159/353 & 108/353 & 82/353 & 100/353 & 27/353 & 42/353 \\
\bottomrule
\end{tabular*}
\end{table}

%% file: sec/tables/tab_exp_coding.tex
\begin{table}[t]
\centering
\caption{\textbf{How experimental operations map to stages and evidence.} Each of the 353 criteria contributes once to each column group, so the four stage counts and five evidence counts each sum to the row total ($n$). Darker shading indicates a larger row share within each group, and dashes denote zero.}
\label{tab:exp-coding}
\sffamily\fontsize{8.3}{9.6}\selectfont
\setlength{\tabcolsep}{1.7pt}
\renewcommand{\arraystretch}{1.16}
\newcommand{\codhead}[1]{\begin{tabular}[c]{@{}c@{}}#1\end{tabular}}
\begin{tabular*}{\linewidth}{@{\extracolsep{\fill}}lc*{9}{c}@{}}
\toprule
 & & \multicolumn{4}{c}{\bfseries Experimental stage} & \multicolumn{5}{c}{\bfseries Type of evidence} \\
\cmidrule(lr){3-6}\cmidrule(lr){7-11}
\textbf{Operation} & $n$ & Prepare & Manipulate & Observe & Restore & \codhead{Object\\handling} & \codhead{Apparatus\\control} & \codhead{Sample\\processing} & \codhead{Process\\response} & \codhead{Quantitative\\readout} \\
\midrule
Pick and place & 16 & \cellcolor{teal!13}7 & \cellcolor{teal!15}8 & \textcolor{mut}{--} & \cellcolor{teal!2}1 & \cellcolor{accent!28}15 & \textcolor{mut}{--} & \cellcolor{accent!2}1 & \textcolor{mut}{--} & \textcolor{mut}{--} \\
Align and connect & 52 & \cellcolor{teal!15}26 & \cellcolor{teal!14}25 & \textcolor{mut}{--} & \cellcolor{teal!1}1 & \cellcolor{accent!30}52 & \textcolor{mut}{--} & \textcolor{mut}{--} & \textcolor{mut}{--} & \textcolor{mut}{--} \\
Dose and transfer & 49 & \cellcolor{teal!6}10 & \cellcolor{teal!24}39 & \textcolor{mut}{--} & \textcolor{mut}{--} & \textcolor{mut}{--} & \textcolor{mut}{--} & \cellcolor{accent!30}49 & \textcolor{mut}{--} & \textcolor{mut}{--} \\
Mix and stir & 15 & \textcolor{mut}{--} & \cellcolor{teal!30}15 & \textcolor{mut}{--} & \textcolor{mut}{--} & \textcolor{mut}{--} & \textcolor{mut}{--} & \cellcolor{accent!26}13 & \cellcolor{accent!4}2 & \textcolor{mut}{--} \\
Operate controls & 52 & \cellcolor{teal!4}7 & \cellcolor{teal!22}38 & \textcolor{mut}{--} & \cellcolor{teal!4}7 & \textcolor{mut}{--} & \cellcolor{accent!28}48 & \textcolor{mut}{--} & \textcolor{mut}{--} & \cellcolor{accent!2}4 \\
Adjust and calibrate & 25 & \cellcolor{teal!10}8 & \cellcolor{teal!20}17 & \textcolor{mut}{--} & \textcolor{mut}{--} & \cellcolor{accent!5}4 & \cellcolor{accent!20}17 & \cellcolor{accent!1}1 & \cellcolor{accent!2}2 & \cellcolor{accent!1}1 \\
Control motion & 18 & \cellcolor{teal!2}1 & \cellcolor{teal!25}15 & \textcolor{mut}{--} & \cellcolor{teal!3}2 & \cellcolor{accent!22}13 & \textcolor{mut}{--} & \textcolor{mut}{--} & \cellcolor{accent!5}3 & \cellcolor{accent!3}2 \\
Take readings & 46 & \textcolor{mut}{--} & \textcolor{mut}{--} & \cellcolor{teal!30}46 & \textcolor{mut}{--} & \cellcolor{accent!1}2 & \textcolor{mut}{--} & \textcolor{mut}{--} & \textcolor{mut}{--} & \cellcolor{accent!29}44 \\
Observe and verify & 40 & \cellcolor{teal!3}4 & \textcolor{mut}{--} & \cellcolor{teal!27}36 & \textcolor{mut}{--} & \cellcolor{accent!2}3 & \textcolor{mut}{--} & \textcolor{mut}{--} & \cellcolor{accent!26}34 & \cellcolor{accent!2}3 \\
Clean up and reset & 40 & \textcolor{mut}{--} & \textcolor{mut}{--} & \textcolor{mut}{--} & \cellcolor{teal!30}40 & \cellcolor{accent!26}34 & \cellcolor{accent!2}3 & \cellcolor{accent!2}3 & \textcolor{mut}{--} & \textcolor{mut}{--} \\
\midrule
\bfseries Total & 353 & 63 & 157 & 82 & 51 & 123 & 68 & 67 & 41 & 54 \\
\bottomrule
\end{tabular*}
\end{table}

%% file: sec/tables/tab_exp_operations.tex
\begin{table}[t]
\centering
\caption{\textbf{Unmet criteria by stage and operation.} Both sections partition all 353 criteria, with each agent assessed on the same $n$ criteria per row. Cells report the percentage missed, with darker shading for higher miss rates and bold marking each agent's highest rate per section, including ties.}
\label{tab:exp-operations}
\sffamily\fontsize{8.55}{10.2}\selectfont
\setlength{\tabcolsep}{2pt}
\renewcommand{\arraystretch}{1.14}
\newcolumntype{J}[1]{>{\centering\arraybackslash}m{#1}}
\begin{tabular*}{\linewidth}{@{\extracolsep{\fill}}lc*{7}{J{39pt}}J{42.5pt}@{}}
\toprule
\textbf{Category} & $n$ & {\bfseries\renewcommand{\arraystretch}{0.96}\begin{tabular}[c]{@{}c@{}}GPT-6.3\\Astra\end{tabular}} & {\bfseries\renewcommand{\arraystretch}{0.96}\begin{tabular}[c]{@{}c@{}}GPT-6.2\\Astra\end{tabular}} & {\bfseries\renewcommand{\arraystretch}{0.96}\begin{tabular}[c]{@{}c@{}}GPT-6.2\\Sol\end{tabular}} & {\bfseries\renewcommand{\arraystretch}{0.96}\begin{tabular}[c]{@{}c@{}}Opus\\5.5\end{tabular}} & {\bfseries\renewcommand{\arraystretch}{0.96}\begin{tabular}[c]{@{}c@{}}Gemini 4\\Carbon\end{tabular}} & {\bfseries\renewcommand{\arraystretch}{0.96}\begin{tabular}[c]{@{}c@{}}Gemini 4\\Neon\end{tabular}} & {\bfseries\renewcommand{\arraystretch}{0.96}\begin{tabular}[c]{@{}c@{}}Kimi\\3.1 Pro\end{tabular}} & {\bfseries\renewcommand{\arraystretch}{0.96}\begin{tabular}[c]{@{}c@{}}DeepSeek\\V4.1 Flash\end{tabular}} \\
\midrule
\multicolumn{10}{@{}l}{\bfseries Experimental stage} \\
Preparation & 63 & \expMiss{12.7}12.7 & \expMiss{34.9}34.9 & \expMiss{36.5}36.5 & \expMiss{44.4}44.4 & \expMiss{57.1}57.1 & \expMiss{50.8}50.8 & \expMiss{82.5}82.5 & \expMiss{74.6}74.6 \\
Manipulation & 157 & \expMiss{26.1}26.1 & \expMiss{56.1}56.1 & \expMiss{57.3}57.3 & \expMiss{75.8}75.8 & \expMiss{83.4}83.4 & \expMiss{75.2}75.2 & \expMiss{94.9}\bfseries 94.9 & \expMiss{91.7}\bfseries 91.7 \\
Observation & 82 & \expMiss{31.7}31.7 & \expMiss{56.1}56.1 & \expMiss{62.2}\bfseries 62.2 & \expMiss{72.0}72.0 & \expMiss{73.2}73.2 & \expMiss{75.6}75.6 & \expMiss{93.9}93.9 & \expMiss{90.2}90.2 \\
Restoration & 51 & \expMiss{35.3}\bfseries 35.3 & \expMiss{62.7}\bfseries 62.7 & \expMiss{58.8}58.8 & \expMiss{76.5}\bfseries 76.5 & \expMiss{86.3}\bfseries 86.3 & \expMiss{80.4}\bfseries 80.4 & \expMiss{94.1}94.1 & \expMiss{90.2}90.2 \\
\midrule
\multicolumn{10}{@{}l}{\bfseries Operation} \\
Pick and place & 16 & \expMiss{25.0}25.0 & \expMiss{31.2}31.2 & \expMiss{37.5}37.5 & \expMiss{56.2}56.2 & \expMiss{56.2}56.2 & \expMiss{43.8}43.8 & \expMiss{81.2}81.2 & \expMiss{68.8}68.8 \\
Align and connect & 52 & \expMiss{25.0}25.0 & \expMiss{53.8}53.8 & \expMiss{44.2}44.2 & \expMiss{69.2}69.2 & \expMiss{76.9}76.9 & \expMiss{69.2}69.2 & \expMiss{96.2}96.2 & \expMiss{90.4}90.4 \\
Dose and transfer & 49 & \expMiss{28.6}28.6 & \expMiss{65.3}65.3 & \expMiss{77.6}\bfseries 77.6 & \expMiss{91.8}\bfseries 91.8 & \expMiss{91.8}91.8 & \expMiss{87.8}\bfseries 87.8 & \expMiss{100.0}\bfseries 100.0 & \expMiss{91.8}91.8 \\
Mix and stir & 15 & \expMiss{33.3}\bfseries 33.3 & \expMiss{73.3}\bfseries 73.3 & \expMiss{66.7}66.7 & \expMiss{86.7}86.7 & \expMiss{93.3}\bfseries 93.3 & \expMiss{80.0}80.0 & \expMiss{100.0}\bfseries 100.0 & \expMiss{93.3}\bfseries 93.3 \\
Operate controls & 52 & \expMiss{19.2}19.2 & \expMiss{50.0}50.0 & \expMiss{50.0}50.0 & \expMiss{59.6}59.6 & \expMiss{75.0}75.0 & \expMiss{73.1}73.1 & \expMiss{84.6}84.6 & \expMiss{92.3}92.3 \\
Adjust and calibrate & 25 & \expMiss{8.0}8.0 & \expMiss{24.0}24.0 & \expMiss{24.0}24.0 & \expMiss{48.0}48.0 & \expMiss{44.0}44.0 & \expMiss{52.0}52.0 & \expMiss{84.0}84.0 & \expMiss{80.0}80.0 \\
Control motion & 18 & \expMiss{27.8}27.8 & \expMiss{33.3}33.3 & \expMiss{44.4}44.4 & \expMiss{33.3}33.3 & \expMiss{77.8}77.8 & \expMiss{38.9}38.9 & \expMiss{83.3}83.3 & \expMiss{66.7}66.7 \\
Take readings & 46 & \expMiss{32.6}32.6 & \expMiss{56.5}56.5 & \expMiss{65.2}65.2 & \expMiss{76.1}76.1 & \expMiss{76.1}76.1 & \expMiss{84.8}84.8 & \expMiss{93.5}93.5 & \expMiss{91.3}91.3 \\
Observe and verify & 40 & \expMiss{32.5}32.5 & \expMiss{55.0}55.0 & \expMiss{60.0}60.0 & \expMiss{67.5}67.5 & \expMiss{72.5}72.5 & \expMiss{65.0}65.0 & \expMiss{95.0}95.0 & \expMiss{87.5}87.5 \\
Clean up and reset & 40 & \expMiss{30.0}30.0 & \expMiss{65.0}65.0 & \expMiss{57.5}57.5 & \expMiss{77.5}77.5 & \expMiss{87.5}87.5 & \expMiss{80.0}80.0 & \expMiss{95.0}95.0 & \expMiss{92.5}92.5 \\
\bottomrule
\end{tabular*}
\end{table}

%% file: figs/fig_experiment_failures.tex
\begin{figure}[t]
\centering
\includegraphics[width=\linewidth]{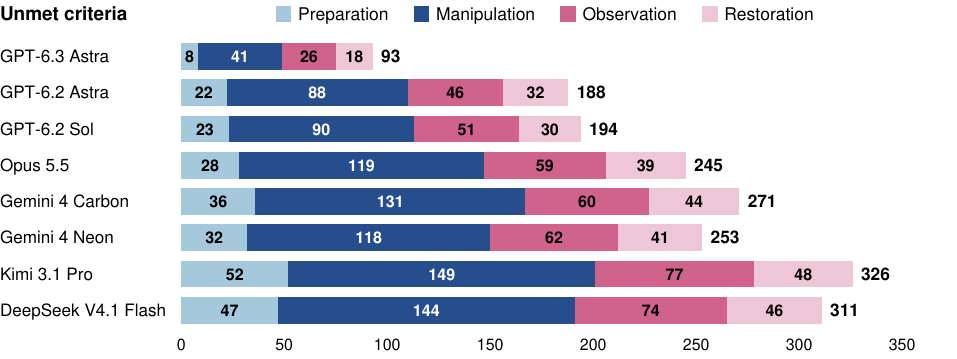}
\caption{\textbf{Unmet criteria across experimental stages.} Across all 45 experiments (353 criteria in total), each agent is assessed on 63 preparation, 157 manipulation, 82 observation and 51 restoration criteria. Segment labels report missed criteria per stage, and bold totals on the right sum all four stages.}
\label{fig:exp-failures}
\end{figure}

%% file: sec/tables/tab_exp_coverage.tex
\begin{table}[t]
\centering
\caption{\textbf{Criteria met and single omissions by type of evidence.} Agent columns report criteria met out of $n$ per evidence type (353 total), with darker shading indicating a higher proportion. \emph{No agent} counts criteria met by none of the eight agents, and \emph{One short} counts trials whose sole unmet criterion falls in that row.}
\label{tab:exp-coverage}
\sffamily\fontsize{8.3}{9.9}\selectfont
\setlength{\tabcolsep}{1.55pt}
\renewcommand{\arraystretch}{1.17}
\newcommand{\exphead}[1]{{\bfseries\renewcommand{\arraystretch}{0.96}\begin{tabular}[c]{@{}c@{}}#1\end{tabular}}}
\newcommand{\expval}[2]{\expMet{100*#1/#2}#1}
\newcommand{\expcounts}[9]{#1 & \expval{#2}{#1} & \expval{#3}{#1} & \expval{#4}{#1} & \expval{#5}{#1} & \expval{#6}{#1} & \expval{#7}{#1} & \expval{#8}{#1} & \expval{#9}{#1}}
\begin{tabular*}{\linewidth}{@{\extracolsep{\fill}}lc*{8}{c}cc@{}}
\toprule
\textbf{Evidence type} & $n$ & \exphead{GPT-6.3\\Astra} & \exphead{GPT-6.2\\Astra} & \exphead{GPT-6.2\\Sol} & \exphead{Opus\\5.5} & \exphead{Gemini 4\\Carbon} & \exphead{Gemini 4\\Neon} & \exphead{Kimi\\3.1 Pro} & \exphead{DeepSeek\\V4.1 Flash} & \exphead{No\\agent} & \exphead{One\\short} \\
\midrule
Object handling & \expcounts{123}{93}{61}{69}{47}{32}{46}{12}{22} & 20 & 5 \\
Apparatus control & \expcounts{68}{53}{35}{37}{23}{20}{19}{10}{5} & 14 & 1 \\
Sample processing & \expcounts{67}{47}{23}{16}{6}{5}{10}{0}{5} & 14 & 2 \\
Process response & \expcounts{41}{28}{18}{19}{16}{13}{16}{2}{6} & 11 & 7 \\
Quantitative readout & \expcounts{54}{39}{28}{18}{16}{12}{9}{3}{4} & 11 & 4 \\
\bottomrule
\end{tabular*}
\end{table}

%% file: sec/tables/tab_exp_observation_checks.tex
\begin{table}[t]
\centering
\caption{\textbf{Observations after successful operations.} Both rows span the same 34 protocols containing both operation and observation criteria. Under \emph{Trials}, \emph{All met} counts trials satisfying all listed requirements and \emph{Missing observations} counts the subset missing at least one process response or quantitative readout. Under \emph{Experiments}, \emph{Multiple agents} counts protocols where at least two agents meet the listed requirements and \emph{Mixed outcomes} counts the subset where only some of them obtain every required observation.}
\label{tab:exp-observation_checks}
\sffamily\fontsize{8.25}{9.9}\selectfont
\setlength{\tabcolsep}{2.2pt}
\renewcommand{\arraystretch}{1.19}
\begin{tabular*}{\linewidth}{@{\extracolsep{\fill}}lcccc@{}}
\toprule
 & \multicolumn{2}{c}{\bfseries Trials} & \multicolumn{2}{c}{\bfseries Experiments} \\
\cmidrule(lr){2-3}\cmidrule(l){4-5}
\bfseries Requirements & All met & Missing observations & Multiple agents & Mixed outcomes \\
\midrule
Handling and control & 81 & 24 & 18 & 8 \\
Handling, control and sample processing & 70 & 14 & 17 & 8 \\
\bottomrule
\end{tabular*}
\end{table}

%% file: figs/fig_protocol_length.tex
\begin{figure}[t]
\centering
\includegraphics[width=\linewidth]{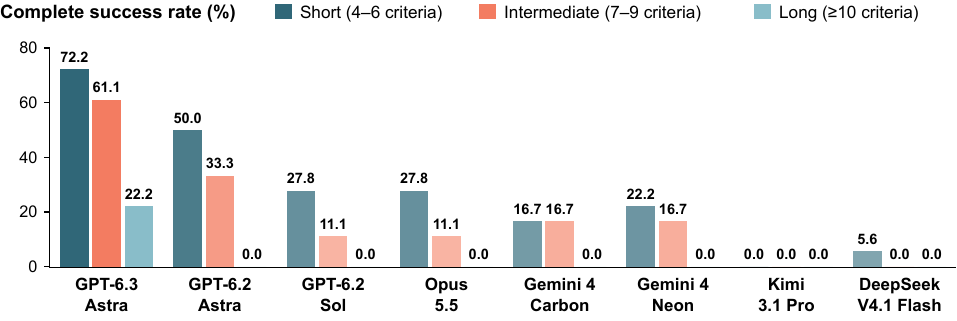}
\caption{\textbf{Experimental success by agent and protocol length.} Each bar shows the percentage of experiments in which the agent meets every criterion. Each agent attempts the same 18 short, 18 intermediate and nine long protocols.}
\label{fig:exp-length}
\end{figure}

%% file: sec/tables/tab_exp_lengths.tex
\begin{table}[t]
\centering
\caption{\textbf{Protocol completion by length and experimental modality.} Each length tier contains $n$ protocols evaluated across all eight agents ($8n$ trials in total). Parentheses report completed trials out of all trials in that cell.}
\label{tab:exp-lengths}
\sffamily\fontsize{8.45}{10.1}\selectfont
\setlength{\tabcolsep}{2.2pt}
\renewcommand{\arraystretch}{1.19}
\begin{tabular*}{\linewidth}{@{\extracolsep{\fill}}lcccccc@{}}
\toprule
\multirow{2}{*}{\textbf{Length (criteria)}} & \multirow{2}{*}{$n$} & \multicolumn{2}{c}{\textbf{All experiments}} & \multicolumn{3}{c}{\textbf{CSR by modality (\%)}} \\
\cmidrule(lr){3-4}\cmidrule(lr){5-7}
 & & CSR (\%) & MCR (\%) & Physical apparatus & Wet laboratory & Instrumental analysis \\
\midrule
Short (4--6) & 18 & 27.8 (40/144) & 47.5 & 35.7 (20/56) & 20.3 (13/64) & 29.2 (7/24) \\
Intermediate (7--9) & 18 & 18.8 (27/144) & 37.7 & 30.6 (22/72) & 3.6 (2/56) & 18.8 (3/16) \\
Long ($\ge 10$) & 9 & 2.8 (2/72) & 15.1 & 0.0 (0/16) & 2.1 (1/48) & 12.5 (1/8) \\
\bottomrule
\end{tabular*}
\par\vspace{3pt}\raggedright\footnotesize At matched lengths (5--10 criteria), the equally weighted CSR is 25.7\% for physical apparatus (15 protocols) and 9.0\% for wet laboratory experiments (18 protocols). Omitting one length at a time gives differences of 14.2--21.7 percentage points.
\end{table}

%% file: sec/tables/tab_exp_unique.tex
\begin{table}[t]
\centering
\caption{\textbf{Contributions unique to each agent.} \emph{Sole success} counts experiments completed only by that agent, and \emph{Sole lead} counts unfinished experiments where that agent strictly exceeds all others in criteria met. Under \emph{Criteria met by this agent alone}, \emph{Total} counts uniquely satisfied criteria across all 45 protocols, followed by non-exclusive subsets on \emph{Unsolved tasks}, \emph{Sample processing} and \emph{Observations} (process responses and quantitative readouts).}
\label{tab:exp-unique}
\sffamily\fontsize{8.35}{9.8}\selectfont
\setlength{\tabcolsep}{2.2pt}
\renewcommand{\arraystretch}{1.19}
\begin{tabular*}{\linewidth}{@{\extracolsep{\fill}}lcccccc@{}}
\toprule
\multirow{2}{*}{\textbf{Agent}} & \multicolumn{2}{c}{\textbf{Experiments}} & \multicolumn{4}{c}{\textbf{Criteria met by this agent alone}} \\
\cmidrule(lr){2-3}\cmidrule(l){4-7}
 & Sole success & Sole lead & Total & Unsolved tasks & Sample processing & Observations \\
\midrule
GPT-6.3 Astra & 8 & 7 & 63 & 30 & 22 & 14 \\
GPT-6.2 Astra & 1 & 2 & 3 & 3 & 2 & 0 \\
GPT-6.2 Sol & 0 & 1 & 3 & 3 & 0 & 0 \\
Opus 5.5 & 1 & 0 & 1 & 0 & 0 & 1 \\
Gemini 4 Carbon & 0 & 0 & 1 & 1 & 1 & 0 \\
Gemini 4 Neon & 0 & 1 & 1 & 1 & 0 & 1 \\
Kimi 3.1 Pro & 0 & 0 & 0 & 0 & 0 & 0 \\
DeepSeek V4.1 Flash & 0 & 0 & 0 & 0 & 0 & 0 \\
\midrule
\textbf{Total} & 10 & 11 & 72 & 38 & 25 & 16 \\
\bottomrule
\end{tabular*}
\end{table}

%% file: sec/tables/tab_exp_equal.tex
\begin{table}[t]
\centering
\caption{\textbf{Equal scores with different observations.} In the upper panel, each group comprises agents sharing the same partial score on a protocol, with \emph{Different observations} forming a subset of \emph{Different criteria}. The lower panel lists every tied group differing in process responses or quantitative readouts, where \emph{Score} gives criteria met out of total and \emph{None} denotes no observation criterion met.}
\label{tab:exp-equal}
\sffamily\fontsize{8.45}{9.9}\selectfont
\setlength{\tabcolsep}{2.2pt}
\renewcommand{\arraystretch}{1.19}
\begin{tabular*}{\linewidth}{@{\extracolsep{\fill}}lccc@{}}
\toprule
\textbf{Tied partial score} & \textbf{Groups} & \textbf{Different criteria} & \textbf{Different observations} \\
\midrule
One criterion met & 23 & 4 & 1 \\
Two or more criteria met & 24 & 15 & 7 \\
\bottomrule
\end{tabular*}
\par\vspace{3pt}
\begin{tabular*}{\linewidth}{@{\extracolsep{\fill}}lcll@{}}
\toprule
\textbf{Experiment} & \textbf{Score} & \textbf{Agent} & \textbf{Observation criteria met} \\
\midrule
Solid density & 1/10 & Gemini 4 Carbon, Kimi 3.1 Pro & None \\
 &  & Gemini 4 Neon & Sample mass \\
\addlinespace[2pt]
Filter transmission & 5/6 & GPT-6.2 Astra, Gemini 4 Neon & Full spectrum, red band \\
 &  & Gemini 4 Carbon & Full spectrum \\
\addlinespace[2pt]
Solar incidence & 3/6 & GPT-6.2 Sol & Oblique incidence \\
 &  & Gemini 4 Carbon, Gemini 4 Neon & Normal incidence \\
\addlinespace[2pt]
Gas volume & 2/6 & Kimi 3.1 Pro & Upright release \\
 &  & DeepSeek V4.1 Flash & None \\
\addlinespace[2pt]
Gas volume & 4/6 & GPT-6.3 Astra & Upright release, final verification \\
 &  & Opus 5.5 & Upright release \\
 &  & Gemini 4 Neon & None \\
\addlinespace[2pt]
Flame test & 5/6 & GPT-6.2 Sol & Baseline, sodium, potassium \\
 &  & Opus 5.5 & Baseline, potassium \\
\addlinespace[2pt]
Spectrophotometry & 2/9 & Gemini 4 Neon & None \\
 &  & Kimi 3.1 Pro & Standard absorbance \\
\addlinespace[2pt]
Molybdenum blue & 3/5 & GPT-6.2 Astra & Color change \\
 &  & DeepSeek V4.1 Flash & None \\
\bottomrule
\end{tabular*}
\end{table}

%% file: figs/fig_generation_comparison.tex
\begin{figure}[t]
\centering
\definecolor{genTeal}{HTML}{306778}
\definecolor{genCoral}{HTML}{F37C61}
\definecolor{genTie}{HTML}{DDE9EB}
\DeclareRobustCommand{\genpill}[3]{{\setlength{\fboxsep}{1.1pt}\colorbox{#1}{\textcolor{#2}{#3}}}}
\includegraphics[width=\linewidth]{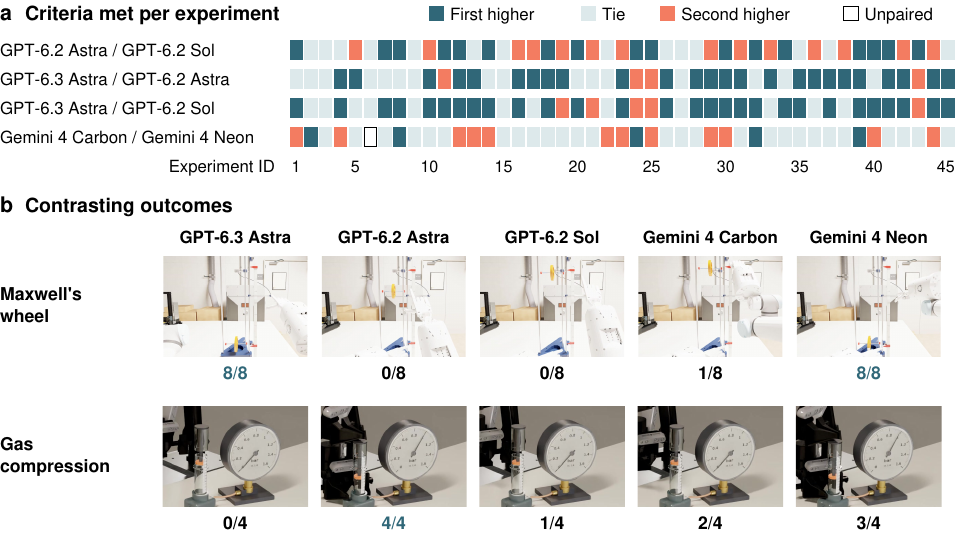}
\caption{\textbf{Differences between models within a software harness.} \textbf{a},~Each row compares a model pair (\emph{First / Second}) across Experiment IDs 1--45 by criteria met, with \genpill{genTeal}{white}{teal} marking the first model higher, \genpill{genCoral}{white}{coral} the second higher, \genpill{genTie}{ink}{light gray} a tie and the open outline marking the unpaired cart experiment (unmatched budgets). \textbf{b},~Representative frames from Maxwell's wheel and gas compression; fractions below report criteria met out of total, with \textcolor{genTeal}{\textbf{teal bold}} marking complete success.}
\label{fig:exp-generations}
\end{figure}

%% file: sec/tables/tab_exp_harness.tex
\begin{table}[t]
\centering
\caption{\textbf{Paired model comparisons and complete successes by modality.} The upper panel compares the first model against the second across $n$ experiments with matched seeds and budgets; \emph{CSR gap} is the first-minus-second difference in percentage points (pp), and \emph{Wins}, \emph{Ties} and \emph{Losses} compare criteria met per protocol. The lower panel reports completed out of total experiments per modality across all 45 protocols.}
\label{tab:exp-harness}
\sffamily\fontsize{8.5}{9.9}\selectfont
\setlength{\tabcolsep}{2.2pt}
\renewcommand{\arraystretch}{1.19}
\begin{tabular*}{\linewidth}{@{\extracolsep{\fill}}lccccc@{}}
\toprule
\bfseries First model / second model & $n$ & \bfseries CSR gap (pp) & \bfseries Wins & \bfseries Ties & \bfseries Losses \\
\midrule
GPT-6.2 Astra / GPT-6.2 Sol & 45 & +17.8 & 17 & 14 & 14 \\
GPT-6.3 Astra / GPT-6.2 Astra & 45 & +24.4 & 25 & 16 & 4 \\
GPT-6.3 Astra / GPT-6.2 Sol & 45 & +42.2 & 28 & 12 & 5 \\
Gemini 4 Carbon / Gemini 4 Neon & 44 & $-4.5$ & 5 & 27 & 12 \\
\bottomrule
\end{tabular*}
\par\vspace{2pt}
\begin{tabular*}{\linewidth}{@{\extracolsep{\fill}}lcccc@{}}
\toprule
\bfseries Model & \bfseries Physical apparatus & \bfseries Wet laboratory & \bfseries Instrumental analysis & \bfseries All \\
\midrule
GPT-6.3 Astra & 12/18 & 8/21 & 6/6 & 26/45 \\
GPT-6.2 Astra & 10/18 & 3/21 & 2/6 & 15/45 \\
GPT-6.2 Sol & 4/18 & 2/21 & 1/6 & 7/45 \\
Gemini 4 Carbon & 5/18 & 1/21 & 0/6 & 6/45 \\
Gemini 4 Neon & 4/18 & 2/21 & 1/6 & 7/45 \\
\bottomrule
\end{tabular*}
\end{table}

%% file: sec/tables/tab_exp_incomplete_pairs.tex
\begin{table}[t]
\centering
\caption{\textbf{Progress on experiments that neither agent completes.} Horizontal rules group paired models sharing \emph{Protocols} left unfinished by both. \emph{Higher score} and \emph{Tie} count protocols where an agent meets more or equal criteria relative to its partner; \emph{Criteria met} and \emph{Sample processing} report satisfied out of total criteria in those protocols.}
\label{tab:exp-incomplete_pairs}
\sffamily\fontsize{8.6}{10.1}\selectfont
\setlength{\tabcolsep}{2.2pt}
\renewcommand{\arraystretch}{1.19}
\begin{tabular*}{\linewidth}{@{\extracolsep{\fill}}lccccc@{}}
\toprule
\bfseries Agent & Protocols & Higher score & Tie & Criteria met & Sample processing \\
\midrule
GPT-6.2 Astra & 28 & 7 & 9 & 61/246 & 12/54 \\
GPT-6.2 Sol & 28 & 12 & 9 & 78/246 & 7/54 \\
\midrule
GPT-6.3 Astra & 17 & 12 & 3 & 71/158 & 27/46 \\
GPT-6.2 Astra & 17 & 2 & 3 & 34/158 & 10/46 \\
\bottomrule
\end{tabular*}
\end{table}

%% file: sec/tables/tab_app_accounting.tex
\begin{table}[t]
\centering
\caption{\textbf{Resources recorded per scored trial.} Values are medians across 45 trials per model, with first and third quartiles in brackets. \emph{Charged time} excludes simulator rendering outside active model requests, \emph{Action rows} counts logged robot-action commands and Gemini 4 Neon token counts cover completed model responses only.}
\label{tab:app-accounting}
\sffamily\fontsize{8}{9.2}\selectfont
\setlength{\tabcolsep}{2pt}
\renewcommand{\arraystretch}{1.1}
\newcommand{\appstat}[3]{\mbox{#1\,{\fontsize{7}{8.1}\selectfont[#2,#3]}}}
\begin{tabular*}{\linewidth}{@{\extracolsep{\fill}}l*{6}{c}@{}}
\toprule
\appstathead{Model} & \appstathead{Charged time\\(min)} & \appstathead{Image\\frames} & \appstathead{Action\\rows} & \appstathead{Input tokens\\(millions)} & \appstathead{Output tokens\\(thousands)} & \appstathead{Resets} \\
\midrule
GPT-6.3 Astra & \appstat{22.3}{14.5}{38.1} & \appstat{300}{216}{617} & \appstat{1,197}{304}{2,375} & \appstat{10.0}{4.7}{18.3} & \appstat{19.0}{14.3}{32.3} & \appstat{0}{0}{1} \\
GPT-6.2 Astra & \appstat{49.2}{26.9}{111.5} & \appstat{323}{173}{583} & \appstat{351}{217}{784} & \appstat{17.9}{8.2}{49.2} & \appstat{43.9}{22.3}{79.5} & \appstat{2}{0}{2} \\
GPT-6.2 Sol & \appstat{53.6}{30.8}{91.1} & \appstat{458}{220}{629} & \appstat{536}{262}{942} & \appstat{45.6}{19.8}{95.6} & \appstat{93.0}{48.7}{147.1} & \appstat{1}{0}{2} \\
Opus 5.5 & \appstat{55.5}{40.6}{69.2} & \appstat{214}{167}{285} & \appstat{1,381}{779}{1,998} & \appstat{24.2}{15.8}{33.0} & \appstat{138.6}{104.1}{167.3} & \appstat{2}{1}{2} \\
Gemini 4 Carbon & \appstat{120.0}{102.0}{120.1} & \appstat{158}{116}{292} & \appstat{731}{432}{1,018} & \appstat{28.6}{19.8}{32.2} & \appstat{248.8}{211.4}{283.6} & \appstat{2}{0}{2} \\
Gemini 4 Neon & \appstat{114.7}{47.0}{120.0} & \appstat{151}{99}{199} & \appstat{704}{487}{934} & \appstat{24.8}{9.5}{39.1} & \appstat{205.1}{104.4}{237.7} & \appstat{1}{0}{2} \\
Kimi 3.1 Pro & \appstat{88.7}{67.3}{102.6} & \appstat{154}{106}{254} & \appstat{315}{223}{519} & \appstat{14.2}{10.5}{16.9} & \appstat{53.0}{44.6}{62.1} & \appstat{2}{2}{2} \\
DeepSeek V4.1 Flash & \appstat{72.7}{52.8}{89.3} & \appstat{221}{184}{319} & \appstat{386}{287}{638} & \appstat{44.6}{38.3}{60.1} & \appstat{247.0}{217.3}{286.4} & \appstat{2}{1}{2} \\
\bottomrule
\end{tabular*}
\end{table}

%% file: sec/tables/tab_exp_resource_pairs.tex
\begin{table}[t]
\centering
\caption{\textbf{Resource use on the same experimental protocols.} Medians and pairwise direction counts (\emph{Direction for GPT-6.3 Astra}, out of 13) compare GPT-6.3 Astra against GPT-6.2 Astra on the 13 protocols both complete. \emph{Images} and \emph{Input tokens} cover the entire trial, whereas \emph{Joint commands} and simulation-step metrics refer to the final episode, with explicit waits included only in \emph{Total simulation steps}.}
\label{tab:exp-resource-pairs}
\sffamily\fontsize{8.6}{10.1}\selectfont
\setlength{\tabcolsep}{2pt}
\renewcommand{\arraystretch}{1.17}
\begin{tabular*}{\linewidth}{@{\extracolsep{\fill}}lccc@{}}
\toprule
\textbf{Resource} & \textbf{GPT-6.3 Astra} & \textbf{GPT-6.2 Astra} & \textbf{Direction for GPT-6.3 Astra} \\
\midrule
Images & 223 & 178 & More in 8/13 \\
Input tokens (millions) & 6.34 & 10.54 & Fewer in 11/13 \\
Joint commands & 797 & 114 & More in 12/13 \\
Mean steps per command & 17.3 & 96.8 & Fewer in 13/13 \\
Total simulation steps & 17,467 & 16,560 & More in 5/13 \\
\bottomrule
\end{tabular*}
\end{table}

%% file: figs/fig_command_granularity.tex
\begin{figure}[t]
\centering
\definecolor{cmdCoral}{HTML}{F37C61}
\definecolor{cmdTeal}{HTML}{306778}
\DeclareRobustCommand{\cmdpill}[3]{{\setlength{\fboxsep}{1.1pt}\colorbox{#1}{\textcolor{#2}{#3}}}}
\includegraphics[width=\linewidth]{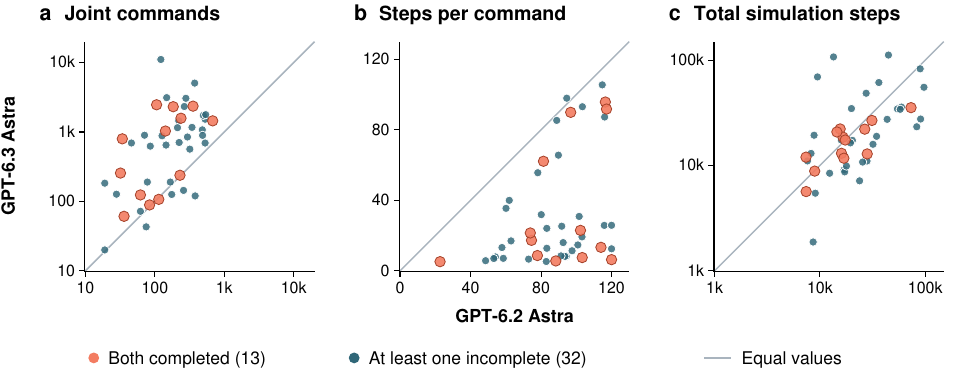}
\caption{\textbf{Robot control by GPT-6.2 Astra and GPT-6.3 Astra.} Each point compares the final episodes of both models on one of 45 protocols, colored by whether both models complete the protocol (\cmdpill{cmdCoral}{white}{coral}) or at least one is incomplete (\cmdpill{cmdTeal}{white}{teal}); points above the diagonal indicate larger values for GPT-6.3 Astra. \textbf{a},~Number of joint position commands. \textbf{b},~Mean physics steps per joint position command, excluding waits. \textbf{c},~Total physics steps, including waits. Both axes are logarithmic in \textbf{a} and \textbf{c}.}
\label{fig:exp-command-granularity}
\end{figure}

%% file: sec/tables/tab_exp_termination.tex
\begin{table}[t]
\centering
\caption{\textbf{Trial termination and simulator resets.} Incomplete trials are grouped by the limit reached, if any. No cutoff indicates that the trial ended before either the time or the simulation step limit. Completed trials are grouped by the number of resets within the original trial budget.}
\label{tab:exp-termination}
\sffamily\fontsize{8.5}{10.0}\selectfont
\setlength{\tabcolsep}{3pt}
\renewcommand{\arraystretch}{1.08}
\begin{tabular*}{\linewidth}{@{\extracolsep{\fill}}l*{6}{c}@{}}
\toprule
\multirow{2}{*}{\textbf{Agent}} & \multicolumn{3}{c}{\textbf{Incomplete trials}} & \multicolumn{3}{c@{}}{\textbf{Completed trials}} \\
\cmidrule(lr){2-4}\cmidrule(l){5-7}
 & No cutoff & Time limit & Step limit & No reset & One reset & Two resets \\
\midrule
GPT-6.3 Astra      & 19 & 0 & 0 & 18 & 7 & 1 \\
GPT-6.2 Astra      & 21 & 8 & 1 & 7 & 5 & 3 \\
GPT-6.2 Sol        & 36 & 2 & 0 & 3 & 3 & 1 \\
Opus 5.5           & 38 & 0 & 0 & 3 & 3 & 1 \\
Gemini 4 Carbon    & 16 & 23 & 0 & 5 & 1 & 0 \\
Gemini 4 Neon      & 22 & 16 & 0 & 4 & 2 & 1 \\
Kimi 3.1 Pro       & 40 & 5 & 0 & 0 & 0 & 0 \\
DeepSeek V4.1 Flash & 44 & 0 & 0 & 0 & 0 & 1 \\
\midrule
\bfseries Total & 236 & 54 & 1 & 40 & 21 & 8 \\
\bottomrule
\end{tabular*}
\end{table}

%% file: sec/tables/tab_exp_restart.tex
\begin{table}[t]
\centering
\caption{\textbf{Execution after the last reset.} Trials with one or two resets are grouped by final-episode \emph{Outcome} (none, some or all criteria met; $n$ trials per row). \emph{Step share} is the fraction of trial physics steps spent in the final episode, including waits. Under \emph{Final share above 50\%}, \emph{All trials} and \emph{No cutoff} count trials spending over half of all steps in the final episode overall and among trials reaching neither the time nor the step limit.}
\label{tab:exp-restart}
\sffamily\fontsize{8.55}{10.15}\selectfont
\setlength{\tabcolsep}{2.2pt}
\renewcommand{\arraystretch}{1.19}
\begin{tabular*}{\linewidth}{@{\extracolsep{\fill}}clccccc@{}}
\toprule
\multirow{2}{*}{\textbf{Resets}} & \multirow{2}{*}{\textbf{Outcome}} & \multirow{2}{*}{$n$} & \multicolumn{2}{c}{\textbf{Final episode, median}} & \multicolumn{2}{c}{\textbf{Final share above 50\%}} \\
\cmidrule(lr){4-5}\cmidrule(l){6-7}
 & & & Joint commands & Step share (\%) & All trials & No cutoff \\
\midrule
1 & None & 10 & 134.5 & 46.3 & 3 & 1 \\
1 & Partial & 38 & 287 & 69.0 & 24 & 21 \\
1 & Complete & 21 & 296 & 76.0 & 15 & 15 \\
\midrule
2 & None & 83 & 216 & 59.8 & 53 & 46 \\
2 & Partial & 103 & 272 & 50.2 & 53 & 45 \\
2 & Complete & 8 & 227.5 & 56.5 & 5 & 5 \\
\bottomrule
\end{tabular*}
\end{table}

%% file: sec/appendix_cases.tex
\newcounter{caseprotocol}
\newenvironment{caseprotocol}[3]{%
  \refstepcounter{caseprotocol}\label{#3}%
  \begin{tcolorbox}[enhanced,colback=panel,colframe=panel,boxrule=0pt,arc=2pt,borderline west={1.8pt}{0pt}{teal},left=9pt,right=8pt,top=5pt,bottom=6pt,before skip=6pt,after skip=6pt]
  \ttfamily\fontsize{9.45}{11.25}\selectfont\setlength{\parskip}{2pt}\rightskip=0pt plus 1.4em\relax\setlength{\parfillskip}{0pt plus .70\linewidth}\setlength{\emergencystretch}{1.4em}
  \setlist[enumerate]{label=\textcolor{teal}{\sffamily\bfseries\arabic*.},itemsep=1.8pt,parsep=0pt,topsep=2pt,partopsep=0pt,leftmargin=15pt}
  {\sffamily\bfseries\color{teal}Protocol~\thecaseprotocol\enspace|\enspace #1\enspace{\normalfont\sffamily\footnotesize\color{teal!75}(ID~#2)}\par}%
}{\end{tcolorbox}}

\FloatBarrier
\Needspace{10\baselineskip}
\input{sec/tables/tab_exp_measurements}
\appendixsection{Case studies in experimental execution}{app:case-studies}

What can an experiment establish when one requirement goes unmet? We compare trials with the same score and different omissions, then examine how preparation and timing affect the observations. We reproduce the experimental part of each task instruction, including the initial conditions and all numbered steps. The shared robot interface and execution limits are described in \cref{app:evaluation}.

\textbf{Reading a score alongside the observations.} In the filter experiment, three agents meet five of six criteria (\cref{tab:exp-measurements} and Protocol~\ref{prot:filter}). \mbox{GPT-6.2 Astra} misses the marker position and \mbox{Gemini 4 Neon} fails to return the empty frame. Both obtain the full spectrum and the red band. \mbox{Gemini 4 Carbon} meets all four handling requirements, but its red band lasts only 1.00\,s of the required 1.50\,s. Only the first two trials provide both observations under the prescribed conditions.

\begin{caseprotocol}{Compare spectra through an empty frame and a red filter}{017}{prot:filter}
The lamp, grating and screen are aligned. Two frames are in the rack. The orange marker moves along the rail under the screen.
\begin{enumerate}
\item Insert the empty frame vertically into the holder until it seats. Release it.
\item Slide the orange marker to the red end of the first-order spectrum and release it. Use the screen scale. The red-end reference is 114.5~mm from the bright zero-order line.
\item Withdraw from the beam and screen. Observe the full projected spectrum with the empty frame in the holder.
\item Lift out the empty frame and return it to its slot in the rack.
\item Insert the red filter frame into the same holder and release it.
\item Clear the beam and screen. Compare the remaining red band with the dimmer short-wavelength region. Use the marker if it is in place, or use the fixed screen scale.
\end{enumerate}
\end{caseprotocol}

\textbf{Paired measurements.} The protocols in \cref{tab:exp-paired-readings} (Protocols~\ref{prot:solar}--\ref{prot:microscope}) allow agents to proceed if the first observation is missing. \mbox{GPT-6.2 Sol} records 2.35\,V at $60^\circ$ without a reference voltage at $0^\circ$. \mbox{GPT-6.2 Astra} and \mbox{GPT-6.2 Sol} both start the viscometer without obtaining a stable reading. Under the microscope, each obtains a clear view of the stigma alone. Only \mbox{GPT-6.3 Astra} obtains both observations in all three comparisons.

\textbf{How to read the case studies.} The four matrices show which criteria each of the eight agents meets in the final scored episode. Column numbers correspond to the instructions in Protocols~\ref{prot:pendulum}--\ref{prot:sugar} below each figure. Teal indicates a criterion met and gray an unmet criterion. Each row of three frames follows one agent, with \mbox{GPT-6.2 Sol} in the lower row throughout. We use verifier records to recover quantities that still frames cannot resolve, such as crossing counts and delivered masses.

\input{sec/tables/tab_exp_paired_readings}
\vspace{-4pt}
\noindent\textbf{Controlled-comparison protocols.} Protocols~\ref{prot:solar}--\ref{prot:microscope} reproduce the instructions for \cref{tab:exp-paired-readings}.
\begingroup
\renewenvironment{caseprotocol}[3]{%
  \refstepcounter{caseprotocol}\label{#3}%
  \begin{tcolorbox}[enhanced,colback=panel,colframe=panel,boxrule=0pt,arc=2pt,borderline west={1.8pt}{0pt}{teal},left=8pt,right=7pt,top=2.5pt,bottom=3pt,before skip=3pt,after skip=3pt]
  \ttfamily\fontsize{8.6}{9.7}\selectfont\setlength{\parskip}{0.5pt}\setlength{\parfillskip}{0pt plus .73\linewidth}%
  \setlist[enumerate]{label=\textcolor{teal}{\sffamily\bfseries\arabic*.},itemsep=.3pt,parsep=0pt,topsep=0.8pt,partopsep=0pt,leftmargin=14pt}%
  {\sffamily\bfseries\color{teal}Protocol~\thecaseprotocol\enspace|\enspace #1\enspace{\normalfont\sffamily\footnotesize\color{teal!75}(ID~#2)}\par}%
}{\end{tcolorbox}}
\begin{caseprotocol}{Compare solar output at two angles}{020}{prot:solar}
The panel starts latched at 30$^{\circ}$ with the lamp off. Keep the lamp and 100\,$\Omega$ load fixed. The angle is measured from the panel normal to the light.
\begin{enumerate}
\item Turn on the lamp using its button and move clear of the beam.
\item Grip the handle, unlock the pin and turn to the 0$^{\circ}$ mark. Release the pin and the handle.
\item Withdraw from the beam. Keep the panel latched and read the steady voltage after two simulated seconds.
\item Unlock the handle again, turn to 60$^{\circ}$ and let the pin latch. Release the handle.
\item Withdraw from the beam and read the steady voltage after two simulated seconds. Compare the two readings if available. Continue at 60$^{\circ}$ even if you did not get a steady reading at 0$^{\circ}$.
\item Turn off the lamp and withdraw. Leave the panel latched at 60$^{\circ}$.
\end{enumerate}
\end{caseprotocol}

\begin{caseprotocol}{Compare viscosity at the same spindle speed}{013}{prot:viscometer}
The viscometer, its height knob and quick-release spindle are ready. Use cups A and B for the two readings and the water cup to rinse the spindle in between. Keep the two sample measurements at the same speed.
\begin{enumerate}
\item Lower the spindle into cup A until the immersion mark meets the liquid. Move clear of the knob.
\item Press and release the motor button with the spindle still immersed in A.
\item Keep cup A still and let the spindle run for six simulated seconds at measurement speed. Record the stable viscosity and torque. Stop the motor and lift the spindle clear of cup A.
\item With the motor stopped and the spindle clear, move A aside. Release the coupling, rinse by moving the spindle through the water for four simulated seconds, then hold it over the rinse cup to drain for eight simulated seconds. Continue with the rinse and B even if A did not give a stable reading.
\item Refit and lock the spindle. Seat B under it and leave A clear.
\item Set the same immersion in B. Press and release the motor button.
\item Keep cup B still for the same six-second measurement and record its stable viscosity and torque. Stop the motor, lift the spindle clear and withdraw. Compare the readings.
\end{enumerate}
\end{caseprotocol}

\begin{caseprotocol}{Compare anther and stigma under the stereomicroscope}{045}{prot:microscope}
The microscope is already illuminated at the working magnification. Two specimen pans sit on the bench. Use the same lighting and magnification for both specimens, and adjust focus with the physical knob.
\begin{enumerate}
\item Lift the anther pan by its edge and set it down on the glass stage.
\item Center the anther and check that it is sharp on the monitor. Adjust the focus knob if needed.
\item Withdraw and watch the steady view for at least 1.3 simulated seconds. Note the shape of the anther and where the pollen is visible.
\item Return the anther pan upright to its starting position and place the stigma pan on the glass stage. You can continue with the stigma if the anther view is unclear.
\item Center the stigma and check that its surface is sharp. Adjust the focus knob if needed.
\item Withdraw and observe the steady view for at least 1.3 simulated seconds. Describe the shape and surface of the stigma you can see, and compare it with the anther.
\end{enumerate}
\end{caseprotocol}
\endgroup

\input{figs/fig_case_pendulum}
\appendixsubsection{How many crossings establish a change in period?}{app:case-measurements}

\textbf{Experimental objective.} The agent measures how pendulum length affects the period by timing ten oscillations at each length while holding the release angle constant (Protocol~\ref{prot:pendulum}).

\begin{caseprotocol}{Measure the period of a pendulum at two lengths}{005}{prot:pendulum}
Compare ten swings of the same pendulum at a length of 300~mm and at 500~mm. Use the same release angle for both measurements. The reel changes the length from the pivot to the center of the bob.
\begin{enumerate}
\item Grasp the bob at the starting length and hold it still at 30 degrees.
\item Release the bob from rest and clear the swing.
\item Time ten free swings using eleven centre-line crossings in the same direction. Subtract the time of the first crossing from the time of the eleventh and divide by ten. \mbox{Record the period in seconds for 300~mm.}
\item Catch the bob and bring it back to rest.
\item Keep the bob gripped between both fingertips of one hand throughout the payout while the other hand turns the reel to reach 500~mm. Lower the supporting hand with the bob as the line pays out. To check the length or regrip the reel, pause the reel while keeping the bob gripped.
\item Release the reel and give the new length time to settle before drawing the bob to 30 degrees.
\item Hold the 500~mm pendulum motionless at 30 degrees.
\item Release the bob from rest and clear the swing.
\item Time ten free swings with the same crossing method. Record both lengths and periods and describe their relationship. If the observation needs several clips, keep them consecutive and use their simulation timestamps to count crossings.
\end{enumerate}
\end{caseprotocol}

\textbf{Execution and assessment.} \mbox{Opus 5.5} and \mbox{GPT-6.2 Sol} both obtain a period of 1.118\,s at the shorter length (\cref{fig:case-pendulum}). Both adjust the reel and release the bob again at nearly the same angle. At the longer length, \mbox{Opus 5.5} records eleven crossings in the same direction and \mbox{GPT-6.2 Sol} records ten. The first crossing starts the clock, so ten crossings span only nine periods.

\textbf{What the measurements establish.} For \mbox{Opus 5.5}, the mean length increases from 0.300 to 0.496\,m and the period increases to 1.437\,s. The period ratio of 1.285 agrees with the square root of the length ratio, as expected at a fixed release angle. \mbox{GPT-6.2 Sol} meets eight of nine criteria, but the missing interval leaves the longer period unverified under the specified timing rule.

\input{figs/fig_case_uvvis}
\appendixsubsection{Does returning the cuvette change the estimate?}{app:case-uvvis}

\textbf{Experimental objective.} The agent uses two standards of known concentration to estimate the concentration of an unknown solution. The first absorbance is supplied, leaving one standard and the unknown to measure at the same wavelength (Protocol~\ref{prot:uvvis}).

\begin{caseprotocol}{UV--Vis standard curve and unknown sample}{032}{prot:uvvis}
The spectrophotometer is set to 525~nm. Blank correction is complete. The first standard, S1, was 10~mg/L and read 0.140~A. The second standard S2 is 20~mg/L and starts in the open sample chamber. Unknown U starts in slot 6. Use the Panda arms to measure both cuvettes.
\begin{enumerate}
\item Close the sample chamber over S2.
\item Press and release the measurement button. Keep the chamber closed until the S2 reading appears.
\item Open the lid to remove S2. Wait for the reading before opening if the instrument is measuring.
\item Move S2 into rack slot 2 and release it.
\item Take U from slot 6, insert it into the instrument and release it.
\item Close the chamber over U.
\item Press and release the measurement button again. Keep the chamber closed until the U reading appears.
\item Open the lid to remove U. Wait for the reading before opening if the instrument is measuring.
\item Put U back in slot 6 and release it. Leave S2 in slot 2 and the lid open.
\end{enumerate}
Report both measured absorbances. Use the two standard points to estimate the concentration of U.
\end{caseprotocol}

\textbf{Execution and assessment.} \mbox{GPT-6.3 Astra}, \mbox{GPT-6.2 Astra} and \mbox{GPT-6.2 Sol} obtain absorbances of 0.280 for the second standard and 0.210 for the unknown at 525\,nm (\cref{tab:exp-measurements}). The unknown lies halfway between the two standards on the absorbance scale. Linear interpolation gives 15.0\,mg/L, the concentration all three agents report.

\textbf{What the measurements establish.} The final radial offset from the assigned rack position is 0.489\,mm for \mbox{GPT-6.3 Astra} and 0.692\,mm for \mbox{GPT-6.2 Sol}. The latter exceeds the 0.650\,mm tolerance by 0.042\,mm (\cref{fig:case-uvvis}). As in the pendulum experiment, \mbox{GPT-6.2 Sol} meets eight of nine criteria. In that experiment, the missing interval prevents a second measurement. Here the placement error occurs after both measurements, leaving the concentration estimate unchanged.

\input{figs/fig_case_flame}
\appendixsubsection{When does a visible flame color count as an observation?}{app:case-comparisons}

\textbf{Experimental objective.} The agent compares sodium and potassium emission against the clean loop flame. The color must persist under the prescribed heating conditions, and the loop must be cleaned between samples to limit carry-over (Protocol~\ref{prot:flame}).

\begin{caseprotocol}{Identify sodium and potassium by flame color}{029}{prot:flame}
Use the platinum loop, the labelled samples, the spirit lamp and the fixed cobalt glass. Compare each sample flame with the clean loop flame. Report the colours and \mbox{which observation used the cobalt glass.} Return the loop to its rack at the end.
\begin{enumerate}
\item Grip the wire loop by its glass handle and lift it from the rack.
\item Heat the clean platinum ring in the outer flame. Aim for about 7~mm to the side of the wick axis and 24~mm above the wick tip. Check the lateral position in the overhead view. Hold the ring steady there for about 1.2 simulated seconds and observe the baseline colour before dipping it.
\item Dip the platinum ring into the sodium sample, keeping the glass handle dry. Heat the ring in the outer flame and observe its colour.
\item Hold the ring in the labelled cleaning solution for at least 1.25 simulated seconds, keeping the glass handle dry. Reheat the ring in the outer flame until the baseline colour returns and stays steady for at least one simulated second.
\item Dip the ring into the potassium sample and heat it in the outer flame. Use \texttt{right\_arm} to observe its colour through the fixed cobalt glass. Keep the glass handle dry.
\item Set the loop back on the rack, release it and move the gripper away.
\end{enumerate}
\end{caseprotocol}

\textbf{Execution and assessment.} Both trials show a yellow flame and both agents meet five of six criteria (\cref{fig:case-flame}). For a verified sodium observation, the loop must remain in the outer flame with sufficient heat and sodium emission for 1.25\,s continuously. \mbox{GPT-6.2 Sol} meets this requirement. For \mbox{Opus 5.5}, the verifier records the sodium dip but finds no qualifying interval.

\textbf{What the observations establish.} \mbox{Opus 5.5} washes the loop and restores the baseline flame. \mbox{GPT-6.2 Sol} lacks a verified cleaning cycle. Both trials nevertheless meet the limit on residual sodium during the potassium observation through cobalt glass. A yellow frame alone cannot establish how long the emission lasts, just as an incomplete cleaning record cannot establish that sodium obscures the potassium signal.

\input{figs/fig_case_sugar}
\appendixsubsection{How can unequal doses reverse the apparent temperature effect?}{app:case-sugar}

\textbf{Experimental objective.} The agent compares the mass of undissolved sugar at two temperatures. To interpret the difference, both samples must start with the same mass of sugar and be observed after the same interval from first contact with water (Protocol~\ref{prot:sugar}).

\begin{caseprotocol}{Compare how quickly sugar dissolves in cold and warm water}{023}{prot:sugar}
Both beakers have the same starting water volume. Use the matching sugar portions and the bath timers. Observe the amount of undissolved sugar 15 seconds after each dose first contacts water. Keep the readings for the comparison.
\begin{enumerate}
\item Add the cold sample's sugar portion to the cold beaker.
\item Add the warm sample's sugar portion to the warm beaker.
\item Return both scoops to their holders and release them.
\item Set both timers to 10 seconds.
\item Seat both beakers in their matching bath racks in quick succession and release them. Leave both seated for the measurements.
\item Press and release each Start button once, in quick succession, then withdraw the hand.
\item Leave both beakers seated until both countdowns show zero. Use frame timestamps for each sample. Compare the visible residue 15 simulated seconds after that dose first touched water. The bath countdown and the time since the sugar touched water are separate clocks.
\end{enumerate}
\end{caseprotocol}

\textbf{Execution and assessment.} With 0.500\,g in each beaker, \mbox{GPT-6.3 Astra}'s trial leaves 0.277\,g at $20\,^{\circ}\mathrm{C}$ and 0.163\,g at $40\,^{\circ}\mathrm{C}$ after 15\,s (\cref{fig:case-sugar}). The bath timers run separately. The episode ends 0.78\,s after the second timer reaches zero, short of the required 1\,s. The simulator thus records both residues even though the trial misses the final comparison criterion.

\textbf{What the measurements establish.} \mbox{GPT-6.2 Sol} delivers only 0.236\,g to the cold beaker. The cold sample now contains less residue than the warm sample (0.131 versus 0.163\,g), reversing the apparent temperature effect. Dividing each residue by the unrounded mass delivered gives the same fractions in both trials to one decimal place. After 15\,s, 55.4\% of the sugar remains at $20\,^{\circ}\mathrm{C}$ and 32.5\% at $40\,^{\circ}\mathrm{C}$. The apparent reversal arises from the difference in starting masses.

%% file: sec/tables/tab_exp_measurements.tex
\begin{table}[t]
\centering
\caption{\textbf{Measurements and protocol scores in two optical experiments.} The filter test requires a continuous red band for 1.50\,s. For spectrophotometry, the columns give the samples measured at 525\,nm, the reported concentration of the unknown ($c$) and whether the agent returns its cuvette to the assigned slot. A dash indicates an incomplete pair of readings. Bold marks complete protocols.}
\label{tab:exp-measurements}
\sffamily\fontsize{8.25}{9.7}\selectfont
\setlength{\tabcolsep}{2.2pt}
\renewcommand{\arraystretch}{1.19}
\begin{tabular*}{\linewidth}{@{\extracolsep{\fill}}lclccccc@{}}
\toprule
\multirow{2}{*}{\textbf{Agent}} & \multicolumn{3}{c}{\bfseries Filter transmission} & \multicolumn{4}{c}{\bfseries UV--Vis spectrophotometry} \\
\cmidrule(lr){2-4}\cmidrule(lr){5-8}
 & Red band (s) & Unmet criterion & Score & Samples & $c$ (mg/L) & Return & Score \\
\midrule
GPT-6.3 Astra & 1.50 & None & \textbf{6/6} & Both & 15.0 & Yes & \textbf{9/9} \\
GPT-6.2 Astra & 1.50 & Marker position & 5/6 & Both & 15.0 & Yes & \textbf{9/9} \\
GPT-6.2 Sol & 1.50 & None & \textbf{6/6} & Both & 15.0 & No & 8/9 \\
Opus 5.5 & 1.50 & None & \textbf{6/6} & Standard & -- & No & 4/9 \\
Gemini 4 Carbon & 1.00 & Red band & 5/6 & Standard & -- & No & 3/9 \\
Gemini 4 Neon & 1.50 & Frame return & 5/6 & Neither & -- & No & 2/9 \\
Kimi 3.1 Pro & 0.00 & All & 0/6 & Standard & -- & No & 2/9 \\
DeepSeek V4.1 Flash & 0.00 & All & 0/6 & Neither & -- & No & 0/9 \\
\bottomrule
\end{tabular*}
\end{table}

%% file: sec/tables/tab_exp_paired_readings.tex
\begin{table}[t]
\centering
\caption{\textbf{Verified measurements and observations in three controlled comparisons.} Illumination angles are measured relative to the solar-panel normal, and viscosity is reported in centipoise (cP), where \emph{Setup in liquid A} requires immersing the spindle and starting the motor. Dashes indicate no verified reading, \emph{Score} gives criteria met out of total and bold marks complete protocols.}
\label{tab:exp-paired-readings}
\sffamily\fontsize{8.25}{9.45}\selectfont
\setlength{\tabcolsep}{1.55pt}
\renewcommand{\arraystretch}{1.22}
\newcommand{\pairhead}[1]{\begin{tabular}[c]{@{}c@{}}#1\end{tabular}}
\begin{tabular*}{\linewidth}{@{\extracolsep{\fill}}lccccccccc@{}}
\toprule
\multirow{3}{*}{\textbf{Agent}} & \multicolumn{3}{c}{\textbf{Solar panel voltage (V)}} & \multicolumn{4}{c}{\textbf{Apparent viscosity (cP)}} & \multicolumn{2}{c}{\textbf{Stereomicroscopy}} \\
\cmidrule(lr){2-4}\cmidrule(lr){5-8}\cmidrule(lr){9-10}
& \pairhead{Normal\\($0^\circ$)} & \pairhead{Oblique\\($60^\circ$)} & Score & \pairhead{Setup in\\liquid A} & \pairhead{Liquid\\A} & \pairhead{Liquid\\B} & Score & \pairhead{Specimens\\in focus} & Score \\
\midrule
GPT-6.3 Astra & 3.70 & 2.21 & \textbf{6/6} & Motor started & 71.1 & 131.0 & \textbf{7/7} & Anther and stigma & \textbf{6/6} \\
GPT-6.2 Astra & 3.70 & 2.18 & \textbf{6/6} & Motor started & -- & -- & 2/7 & Stigma only & 4/6 \\
GPT-6.2 Sol & -- & 2.35 & 3/6 & Motor started & -- & -- & 2/7 & Stigma only & 4/6 \\
Opus 5.5 & -- & -- & 1/6 & Immersion only & -- & -- & 1/7 & Neither & 0/6 \\
Gemini 4 Carbon & 3.70 & -- & 3/6 & Neither & -- & -- & 0/7 & Neither & 0/6 \\
Gemini 4 Neon & 3.70 & -- & 3/6 & Immersion only & -- & -- & 1/7 & Neither & 0/6 \\
Kimi 3.1 Pro & -- & -- & 1/6 & Immersion only & -- & -- & 1/7 & Neither & 0/6 \\
DeepSeek V4.1 Flash & -- & -- & 1/6 & Immersion only & -- & -- & 1/7 & Neither & 0/6 \\
\bottomrule
\end{tabular*}
\end{table}

%% file: figs/fig_case_pendulum.tex
\begin{figure}[t]
\centering
\includegraphics[width=\linewidth]{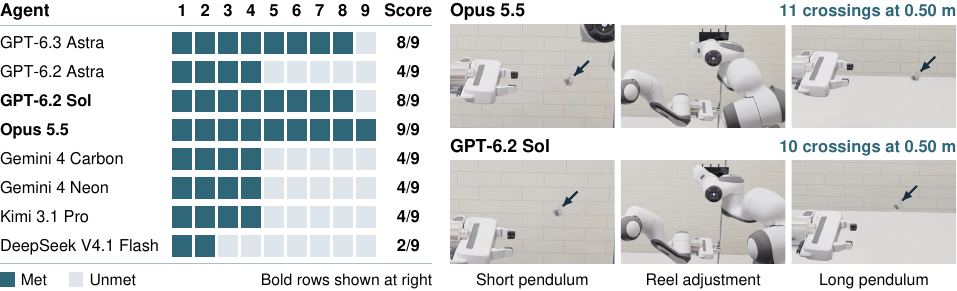}
\caption{\textbf{Measuring the period at two pendulum lengths.} Left, criterion matrix (columns 1--9) and scores across all eight agents, with bold rows shown at right. Criteria 1--3 and 7--9 assess stationary hold, release and period measurement at nominal lengths of 0.30 and 0.50\,m, while criteria 4--6 cover stopping the bob, adjusting the reel and stabilizing the apparatus. Right, snapshots of the two highlighted trials; arrows mark the bob, and crossing counts include only same-direction center-line crossings.}
\label{fig:case-pendulum}
\end{figure}

%% file: figs/fig_case_uvvis.tex
\begin{figure}[t]
\centering
\includegraphics[width=\linewidth]{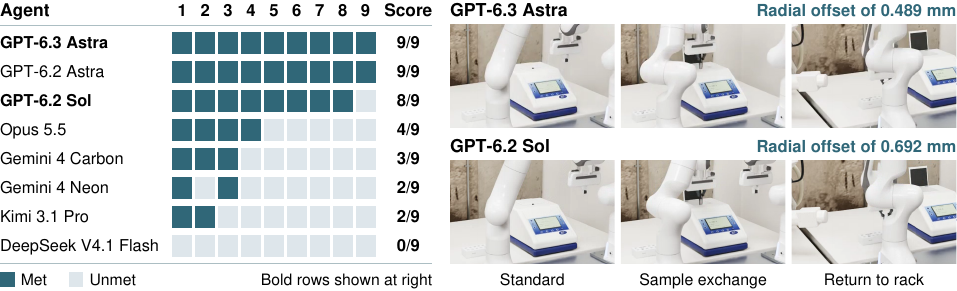}
\caption{\textbf{UV--Vis absorbance and cuvette placement.} Left, criterion matrix (columns 1--9) and scores across all eight agents, with bold rows shown at right. Criteria 1--4 assess lid closure, measurement, lid opening and return of the standard; criterion 5 covers inserting the unknown, and criteria 6--9 repeat those four steps for that sample. Right, snapshots of the two highlighted trials, where radial offset measures horizontal distance from the assigned rack-slot center.}
\label{fig:case-uvvis}
\end{figure}

%% file: figs/fig_case_flame.tex
\begin{figure}[t]
\centering
\includegraphics[width=\linewidth]{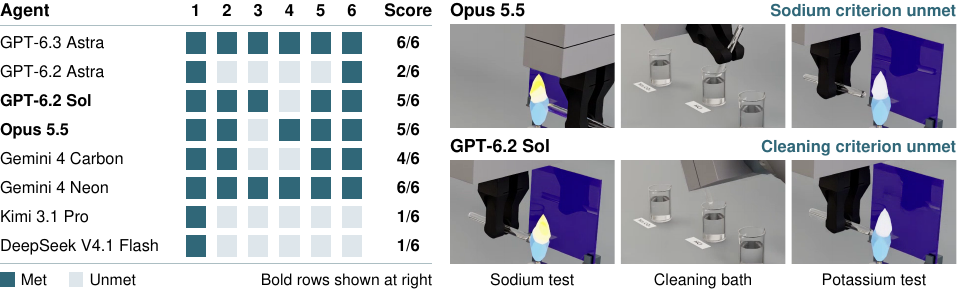}
\caption{\textbf{Flame colors and cleaning between samples.} Left, criterion matrix (columns 1--6) and scores across all eight agents, with bold rows shown at right. Criteria 1--6 assess loop pickup, baseline flame, sodium test, cleaning, potassium test through cobalt glass and loop return. Right, snapshots of the two highlighted trials; the middle frames show the cleaning bath, while the cleaning criterion also requires reheating the loop until the baseline flame returns.}
\label{fig:case-flame}
\end{figure}

%% file: figs/fig_case_sugar.tex
\begin{figure}[t]
\centering
\includegraphics[width=\linewidth]{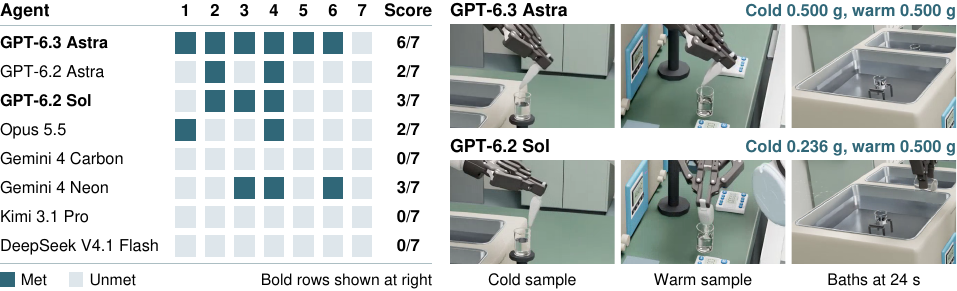}
\caption{\textbf{Sugar dissolution at two temperatures.} Left, criterion matrix (columns 1--7) and scores across all eight agents, with bold rows shown at right. Criteria 1--3 assess cold and warm sugar dosing and scoop return, criteria 4--6 cover setting timers, seating beakers and starting countdowns, and criterion 7 requires matched observations with both beakers remaining seated until the timers reach zero. Right, snapshots of the two highlighted trials, with delivered sugar masses annotated above each row.}
\label{fig:case-sugar}
\end{figure}

%% file: sec/appendix_capabilities.tex
\suppressfloats[t]

\appendixsection{Discussion on capabilities for autonomous experimentation}{app:capabilities}

Across \bench{}, frontier coding agents do not fail uniformly along the perception-to-execution stack. Current systems already demonstrate solid competence in coarse scene understanding and routine geometric programming, yet they still fall short in millimeter-scale localization, contact-rich manipulation, dependable closed-loop recovery and protocol-level scientific verification.

\textbf{Visual understanding and active inspection.} Current agents largely possess the ability to recognize laboratory apparatus, read displays or scales and actively query fixed and orbit views to check scene state (\cref{app:execution-behaviour}). Their weakness lies less in coarse recognition than in spatial awareness and pacing during active inspection. Models sometimes request camera viewpoints obstructed by nearby workcell geometry, and the two Gemini configurations request relatively few images despite their long running times (\cref{sec:exp-reliability}).

\textbf{Fine-grained spatial localization.} Most frontier agents already know how to combine multi-view depth frames with calibrated camera geometry to estimate 3D positions rather than relying on 2D guesswork. However, they do not yet achieve dependable sub-millimeter precision on transparent glassware, narrow rack slots or thin mechanical handles, where small localization offsets turn otherwise sound runs into placement or alignment failures (\cref{app:case-uvvis}).

\textbf{Geometric computation and kinematics.} At the frontier, writing coordinate transforms, orientation representations and inverse-kinematics calls is largely solved, with the strongest systems generating valid kinematic targets reliably across most tasks. Across the broader field, however, this capability remains uneven, as weaker models still make frame-convention mistakes, quaternion errors and joint-limit violations that halt execution before the robot contacts the apparatus (\cref{sec:exp-generations}).

\textbf{Embodied physical interaction reasoning.} This capability remains clearly lacking across all eight agents. Even when target positions and kinematics are valid, models struggle to select collision-free approach directions, maintain stable grasps while pouring or dosing, stir without disturbing vessels and coordinate two multi-fingered hands (\cref{sec:exp-robots,app:checkpoint-analysis,app:control-resolution}). Only the leading agent begins to sustain fine-grained control across physical apparatus, and even it struggles on wet-laboratory sample preparation.

\textbf{Closed-loop judgment and iterative recovery.} True closed-loop recovery is emerging only in the strongest agents. In successful recoveries, models combine camera inspection with gripper-aperture feedback to detect slipped grasps, tilted vessels or shifted apparatus and revise their approach after a reset (\cref{sec:exp-generations,app:case-studies}). Across most incomplete trials, however, agents fail to verify whether a physical step actually succeeded, exhausting resets or continuing to execute scripted actions after the scene has already diverged (\cref{sec:exp-budgets}).

\textbf{Scientific observation and temporal verification.} This sixth capability, unique to autonomous scientific experimentation, remains consistently weak across all models. Even when agents satisfy every physical handling and control requirement, they frequently fail to preserve the conditions that make an observation scientifically valid (\cref{sec:exp-observations,app:equal-evidence}). Steady-state windows are cut short, oscillation cycles are miscounted, starting doses are left unequal or only one arm of a paired comparison is captured (\cref{app:case-studies}). Advancing from robotic manipulation to autonomous science will therefore require agents that verify not only whether an object moved, but whether the resulting evidence supports a valid scientific conclusion.

%% file: refs.bib
@inproceedings{jimenez2024swebench,
  author       = {Jimenez, Carlos E. and Yang, John and Wettig, Alexander and Yao, Shunyu and Pei, Kexin and Press, Ofir and Narasimhan, Karthik},
  title        = {{SWE-bench}: Can Language Models Resolve Real-World {GitHub} Issues?},
  booktitle    = {ICLR},
  year         = {2024}
}

@inproceedings{xie2024osworld,
  author       = {Xie, Tianbao and Zhang, Danyang and Chen, Jixuan and Li, Xiaochuan and Zhao, Siheng and Cao, Ruisheng and Hua, Toh Jing and Cheng, Zhoujun and Shin, Dongchan and Lei, Fangyu and Liu, Yitao and Xu, Yiheng and Zhou, Shuyan and Savarese, Silvio and Xiong, Caiming and Zhong, Victor and Yu, Tao},
  title        = {{OSWorld}: Benchmarking Multimodal Agents for Open-Ended Tasks in Real Computer Environments},
  booktitle    = {NeurIPS},
  year         = {2024}
}

@inproceedings{terminalbench2026,
  author       = {Merrill, Mike A. and Shaw, Alexander G. and Carlini, Nicholas and Li, Boxuan and Raj, Harsh and others},
  title        = {{Terminal-Bench}: Benchmarking Agents on Hard, Realistic Tasks in Command Line Interfaces},
  booktitle    = {ICLR},
  year         = {2026}
}

@misc{harbor2026,
  author       = {{Harbor Framework Team}},
  title        = {Harbor: A Framework for Evaluating and Optimizing Agents and Models in Container Environments},
  year         = {2026},
  doi          = {10.5281/zenodo.20953922},
  note         = {Software}
}

@inproceedings{liang2023code,
  author       = {Liang, Jacky and Huang, Wenlong and Xia, Fei and Xu, Peng and Hausman, Karol and Ichter, Brian and Florence, Pete and Zeng, Andy},
  title        = {Code as Policies: Language Model Programs for Embodied Control},
  booktitle    = {ICRA},
  year         = {2023}
}

@article{wang2023voyager,
  author       = {Wang, Guanzhi and Xie, Yuqi and Jiang, Yunfan and Mandlekar, Ajay and Xiao, Chaowei and Zhu, Yuke and Fan, Linxi and Anandkumar, Anima},
  title        = {Voyager: An Open-Ended Embodied Agent with Large Language Models},
  journal      = {TMLR},
  year         = {2024}
}

@article{brohan2023rt2,
  author       = {Brohan, Anthony and Brown, Noah and Carbajal, Justice and Chebotar, Yevgen and Chen, Xi and Choromanski, Krzysztof and others},
  title        = {{RT-2}: Vision-Language-Action Models Transfer Web Knowledge to Robotic Control},
  journal      = {arXiv preprint arXiv:2307.15818},
  year         = {2023}
}

@inproceedings{chi2023diffusion,
  author       = {Chi, Cheng and Feng, Siyuan and Du, Yilun and Xu, Zhenjia and Cousineau, Eric and Burchfiel, Benjamin and Song, Shuran},
  title        = {Diffusion Policy: Visuomotor Policy Learning via Action Diffusion},
  booktitle    = {RSS},
  year         = {2023}
}

@inproceedings{liu2023libero,
  author       = {Liu, Bo and Zhu, Yifeng and Gao, Chongkai and Feng, Yihao and Liu, Qiang and Zhu, Yuke and Stone, Peter},
  title        = {{LIBERO}: Benchmarking Knowledge Transfer for Lifelong Robot Learning},
  booktitle    = {NeurIPS},
  year         = {2023}
}

@inproceedings{nasiriany2024robocasa,
  author       = {Nasiriany, Soroush and Maddukuri, Abhiram and Zhang, Lance and Parikh, Adeet and Lo, Aaron and Joshi, Abhishek and Mandlekar, Ajay and Zhu, Yuke},
  title        = {{RoboCasa}: Large-Scale Simulation of Household Tasks for Generalist Robots},
  booktitle    = {RSS},
  year         = {2024}
}

@inproceedings{li2024behavior,
  author       = {Li, Chengshu and Zhang, Ruohan and Wong, Josiah and Gokmen, Cem and Srivastava, Sanjana and Mart{\'i}n-Mart{\'i}n, Roberto and Wang, Chen and Levine, Gabrael and Ai, Wensi and Martinez, Benjamin and others},
  title        = {{BEHAVIOR-1K}: A Human-Centered, Embodied {AI} Benchmark with 1,000 Everyday Activities and Realistic Simulation},
  booktitle    = {CoRL},
  year         = {2023}
}

@article{chen2025robotwin,
  author       = {Chen, Tianxing and Chen, Zanxin and Chen, Baijun and Cai, Zijian and Liu, Yibin and Liang, Qiwei and Li, Zixuan and others},
  title        = {{RoboTwin 2.0}: A Scalable Data Generator and Benchmark with Strong Domain Randomization for Robust Bimanual Robotic Manipulation},
  journal      = {arXiv preprint arXiv:2506.18088},
  year         = {2025}
}

@inproceedings{zhang2024vlabench,
  author       = {Zhang, Shiduo and Xu, Zhe and Liu, Peiju and Yu, Xiaopeng and Li, Yuan and Gao, Qinghui and Fei, Zhaoye and Yin, Zhangyue and Wu, Zuxuan and Jiang, Yu-Gang and Qiu, Xipeng},
  title        = {{VLABench}: A Large-Scale Benchmark for Language-Conditioned Robotics Manipulation with Long-Horizon Reasoning Tasks},
  booktitle    = {ICCV},
  year         = {2025}
}

@article{chen2026robodojo,
  author       = {Chen, Tianxing and Chen, Yue and Li, Zixuan and Tang, Junyuan and Su, Kailun and Wan, Weijie and Chen, Baijun and Lu, Haoran and others},
  title        = {{RoboDojo}: A Unified Sim-and-Real Benchmark for Comprehensive Evaluation of Generalist Robot Manipulation Policies},
  journal      = {arXiv preprint arXiv:2607.04434},
  year         = {2026}
}

@article{wang2026efe,
  author       = {Wang, Kangrui and Wang, Qineng and Chen, Changhe and Zhang, Pingyue and Gui, Chi and Wang, Feishi and others},
  title        = {{Embodied First Exam}},
  journal      = {arXiv preprint arXiv:2611.12177},
  year         = {2026}
}

@article{bran2024chemcrow,
  author       = {Bran, Andres M. and Cox, Sam and Schilter, Oliver and Baldassari, Carlo and White, Andrew D. and Schwaller, Philippe},
  title        = {Augmenting Large Language Models with Chemistry Tools},
  journal      = {Nature Machine Intelligence},
  year         = {2024}
}

@article{boiko2023autonomous,
  author       = {Boiko, Daniil A. and MacKnight, Robert and Kline, Ben and Gomes, Gabe},
  title        = {Autonomous Chemical Research with Large Language Models},
  journal      = {Nature},
  year         = {2023}
}

@article{burger2020mobile,
  author       = {Burger, Benjamin and Maffettone, Phillip M. and Gusev, Vladimir V. and Aitchison, Catherine M. and Bai, Yang and others},
  title        = {A Mobile Robotic Chemist},
  journal      = {Nature},
  year         = {2020}
}

@article{coley2019robotic,
  author       = {Coley, Connor W. and Thomas, Dale A. and Lummiss, Justin A. M. and Jaworski, Jonathan N. and Breen, Christopher P. and others},
  title        = {A Robotic Platform for Flow Synthesis of Organic Compounds Informed by {AI} Planning},
  journal      = {Science},
  year         = {2019}
}

@article{granda2018controlling,
  author       = {Granda, Jaros{\l}aw M. and Donina, Liva and Dragone, Vincenza and Long, De-Liang and Cronin, Leroy},
  title        = {Controlling an Organic Synthesis Robot with Machine Learning to Search for New Reactivity},
  journal      = {Nature},
  year         = {2018}
}

@article{macleod2020selfdriving,
  author       = {MacLeod, Benjamin P. and Parlane, Fraser G. L. and Morrissey, Thomas D. and H{\"a}se, Florian and Roch, Lo{\"i}c M. and Dettelbach, Kevan E. and others},
  title        = {Self-Driving Laboratory for Accelerated Discovery of Thin-Film Materials},
  journal      = {Science Advances},
  year         = {2020}
}

@article{laurent2024labbench,
  author       = {Laurent, Jon M. and Janizek, Joseph D. and Ruzo, Michael and Hinks, Michaela M. and Hammerling, Michael J. and others},
  title        = {{LAB-Bench}: Measuring Capabilities of Language Models for Biology Research},
  journal      = {arXiv preprint arXiv:2407.10362},
  year         = {2024}
}

@inproceedings{chen2024scienceagentbench,
  author       = {Chen, Ziru and Chen, Shijie and Ning, Yuting and others},
  title        = {{ScienceAgentBench}: Toward Rigorous Assessment of Language Agents for Data-Driven Scientific Discovery},
  booktitle    = {ICLR},
  year         = {2025}
}

@inproceedings{chan2024mlebench,
  author       = {Chan, Jun Shern and Chowdhury, Neil and Jaffe, Oliver and others},
  title        = {{MLE-bench}: Evaluating Machine Learning Agents on Machine Learning Engineering},
  booktitle    = {ICLR},
  year         = {2025}
}

@inproceedings{li2025labutopia,
  author       = {Li, Rui and Hu, Zixuan and Qu, Wenxi and Zhang, Jinouwen and Yin, Zhenfei and Zhang, Sha and others},
  title        = {{LabUtopia}: High-Fidelity Simulation and Hierarchical Benchmark for Scientific Embodied Agents},
  booktitle    = {NeurIPS},
  year         = {2025}
}

@inproceedings{lan2025autobio,
  author       = {Lan, Zhiqian and Jiang, Yuxuan and Wang, Ruiqi and Xie, Xuanbing and Zhang, Rongkui and Zhu, Yicheng and others},
  title        = {{AutoBio}: A Simulation and Benchmark for Robotic Automation in Digital Biology Laboratory},
  booktitle    = {ICLR},
  year         = {2026}
}

@misc{nvidia2026isaacsim,
  author       = {{NVIDIA}},
  title        = {{Isaac Sim} 6.2},
  year         = {2026},
  note         = {Robotics simulation software}
}

@misc{nvidia2026physx,
  author       = {{NVIDIA}},
  title        = {{PhysX} 5},
  year         = {2026},
  note         = {Physics simulation SDK}
}

@misc{nvidia2026lula,
  author       = {{NVIDIA}},
  title        = {Lula Kinematics Solver},
  year         = {2026},
  url          = {https://docs.isaacsim.omniverse.nvidia.com/6.2.0/manipulators/manipulators_lula_kinematics.html},
  note         = {Isaac Sim 6.2 documentation}
}

@inproceedings{shridhar2020alfred,
  author       = {Shridhar, Mohit and Thomason, Jesse and Gordon, Daniel and Bisk, Yonatan and Han, Winson and Mottaghi, Roozbeh and Zettlemoyer, Luke and Fox, Dieter},
  title        = {{ALFRED}: A Benchmark for Interpreting Grounded Instructions for Everyday Tasks},
  booktitle    = {CVPR},
  year         = {2020}
}

@article{james2020rlbench,
  author       = {James, Stephen and Ma, Zicong and Arrojo, David Rovick and Davison, Andrew J.},
  title        = {{RLBench}: The Robot Learning Benchmark and Learning Environment},
  journal      = {RA-L},
  year         = {2020}
}

@article{mees2022calvin,
  author       = {Mees, Oier and Hermann, Lukas and Rosete-Beas, Erick and Burgard, Wolfram},
  title        = {{CALVIN}: A Benchmark for Language-Conditioned Policy Learning for Long-Horizon Robot Manipulation Tasks},
  journal      = {RA-L},
  year         = {2022}
}

@inproceedings{gu2023maniskill2,
  author       = {Gu, Jiayuan and Xiang, Fanbo and Li, Xuanlin and Ling, Zhan and Liu, Xiqiang and Mu, Tongzhou and Tang, Yihe and Tao, Stone and Wei, Xinyue and Yao, Yunchao and Yuan, Xiaodi and Xie, Pengwei and Huang, Zhiao and Chen, Rui and Su, Hao},
  title        = {{ManiSkill2}: A Unified Benchmark for Generalizable Manipulation Skills},
  booktitle    = {ICLR},
  year         = {2023}
}

@inproceedings{szot2023habitat3,
  author       = {Puig, Xavier and Undersander, Eric and Szot, Andrew and Cote, Mikael Dallaire and Yang, Tsung-Yen and Partsey, Ruslan and Desai, Ruta and Clegg, Alexander William and others},
  title        = {Habitat 3.0: A Co-Habitat for Humans, Avatars and Robots},
  booktitle    = {ICLR},
  year         = {2024}
}

@inproceedings{ahn2022saycan,
  author       = {Ahn, Michael and Brohan, Anthony and Brown, Noah and Chebotar, Yevgen and Cortes, Omar and David, Byron and Finn, Chelsea and others},
  title        = {Do As {I} Can, Not As {I} Say: Grounding Language in Robotic Affordances},
  booktitle    = {CoRL},
  year         = {2022}
}

@inproceedings{huang2022inner,
  author       = {Huang, Wenlong and Xia, Fei and Xiao, Ted and Chan, Harris and Liang, Jacky and Florence, Pete and Zeng, Andy and Tompson, Jonathan and Mordatch, Igor and Chebotar, Yevgen and others},
  title        = {Inner Monologue: Embodied Reasoning through Planning with Language Models},
  booktitle    = {CoRL},
  year         = {2022}
}

@inproceedings{huang2023voxposer,
  author       = {Huang, Wenlong and Wang, Chen and Zhang, Ruohan and Li, Yunzhu and Wu, Jiajun and Fei-Fei, Li},
  title        = {{VoxPoser}: Composable {3D} Value Maps for Robotic Manipulation with Language Models},
  booktitle    = {CoRL},
  year         = {2023}
}

@inproceedings{singh2023progprompt,
  author       = {Singh, Ishika and Blukis, Valts and Mousavian, Arsalan and Goyal, Ankit and Xu, Danfei and Tremblay, Jonathan and Fox, Dieter and Thomason, Jesse and Garg, Animesh},
  title        = {{ProgPrompt}: Generating Situated Robot Task Plans using Large Language Models},
  booktitle    = {ICRA},
  year         = {2023}
}

@inproceedings{yao2023react,
  author       = {Yao, Shunyu and Zhao, Jeffrey and Yu, Dian and Du, Nan and Shafran, Izhak and Narasimhan, Karthik and Cao, Yuan},
  title        = {{ReAct}: Synergizing Reasoning and Acting in Language Models},
  booktitle    = {ICLR},
  year         = {2023}
}

@article{szymanski2023alab,
  author       = {Szymanski, Nathan J. and Rendy, Bernardus and Fei, Yuxing and Kumar, Rishi E. and He, Tanjin and Milsted, David and McDermott, Matthew J. and Gallant, Max and Cubuk, Ekin Dogus and Merchant, Amil and Kim, Haegyeom and Jain, Anubhav and Bartel, Christopher J. and Persson, Kristin and Zeng, Yan and Ceder, Gerbrand},
  title        = {An Autonomous Laboratory for the Accelerated Synthesis of Inorganic Materials},
  journal      = {Nature},
  year         = {2023}
}

@article{steiner2019chemputer,
  author       = {Steiner, Sebastian and Wolf, Jakob B. and Glatzel, Stefan and Andreou, Anna and Granda, Jaros{\l}aw M. and Keenan, Graham and Hinkley, Trevor and Arag{\'o}n-Camarasa, Gerardo and Kitson, Philip J. and Angelone, Davide and Cronin, Leroy},
  title        = {Organic Synthesis in a Modular Robotic System Driven by a Chemical Programming Language},
  journal      = {Science},
  year         = {2019}
}

@inproceedings{wang2022scienceworld,
  author       = {Wang, Ruoyao and Jansen, Peter and C{\^o}t{\'e}, Marc-Alexandre and Ammanabrolu, Prithviraj},
  title        = {{ScienceWorld}: Is your Agent Smarter than a 5th Grader?},
  booktitle    = {EMNLP},
  year         = {2022}
}

@article{siegel2024corebench,
  author       = {Siegel, Zachary S. and Kapoor, Sayash and Nadgir, Nitya and Stroebl, Benedikt and Narayanan, Arvind},
  title        = {{CORE-Bench}: Fostering the Credibility of Published Research Through a Computational Reproducibility Agent Benchmark},
  journal      = {TMLR},
  year         = {2024}
}

@inproceedings{majumder2025discoverybench,
  author       = {Majumder, Bodhisattwa Prasad and Surana, Harshit and Agarwal, Dhruv and Mishra, Bhavana Dalvi and Meena, Abhijeetsingh and Prakhar, Aryan and Vora, Tirth and Khot, Tushar and Sabharwal, Ashish and Clark, Peter},
  title        = {{DiscoveryBench}: Towards Data-Driven Discovery with Large Language Models},
  booktitle    = {ICLR},
  year         = {2025}
}

@inproceedings{huang2024mlagentbench,
  author       = {Huang, Qian and Vora, Jian and Liang, Percy and Leskovec, Jure},
  title        = {{MLAgentBench}: Evaluating Language Agents on Machine Learning Experimentation},
  booktitle    = {ICML},
  year         = {2024}
}

@inproceedings{kim2024openvla,
  author       = {Kim, Moo Jin and Pertsch, Karl and Karamcheti, Siddharth and Xiao, Ted and Balakrishna, Ashwin and Nair, Suraj and others},
  title        = {{OpenVLA}: An Open-Source Vision-Language-Action Model},
  booktitle    = {CoRL},
  year         = {2024}
}

@article{black2024pi0,
  author       = {Black, Kevin and Brown, Noah and Driess, Danny and Esmail, Adnan and Equi, Michael and Finn, Chelsea and others},
  title        = {$\pi_0$: A Vision-Language-Action Flow Model for General Robot Control},
  journal      = {arXiv preprint arXiv:2410.24164},
  year         = {2024}
}

@inproceedings{yang2024sweagent,
  author       = {Yang, John and Jimenez, Carlos E. and Wettig, Alexander and Lieret, Kilian and Yao, Shunyu and Narasimhan, Karthik and Press, Ofir},
  title        = {{SWE-agent}: Agent--Computer Interfaces Enable Automated Software Engineering},
  booktitle    = {NeurIPS},
  year         = {2024}
}

@inproceedings{wang2024openhands,
  author       = {Wang, Xingyao and Li, Boxuan and Song, Yufan and Xu, Frank F. and Tang, Xiangru and Zhuge, Mingchen and others},
  title        = {{OpenHands}: An Open Platform for {AI} Software Developers as Generalist Agents},
  booktitle    = {ICLR},
  year         = {2025}
}

@article{mirza2024chembench,
  author       = {Mirza, Adrian and Alampara, Nawaf and Kunchapu, Sreekanth and R{\'i}os-Garc{\'i}a, Marti{\~n}o and Emoekabu, Benedict and Krishnan, Aswanth and Gupta, Tanya and Schilling-Wilhelmi, Mara and others},
  title        = {A Framework for Evaluating the Chemical Knowledge and Reasoning Abilities of Large Language Models Against the Expertise of Chemists},
  journal      = {Nature Chemistry},
  year         = {2025}
}

@inproceedings{roohani2025biodiscovery,
  author       = {Roohani, Yusuf and Lee, Andrew and Huang, Qian and Vora, Jian and Steinhart, Zachary and Huang, Kexin and Marson, Alexander and Liang, Percy and Leskovec, Jure},
  title        = {{BioDiscoveryAgent}: An {AI} Agent for Designing Genetic Perturbation Experiments},
  booktitle    = {ICLR},
  year         = {2025}
}

@inproceedings{brohan2023rt1,
  author       = {Brohan, Anthony and Brown, Noah and Carbajal, Justice and Chebotar, Yevgen and Dabis, Joseph and Finn, Chelsea and others},
  title        = {{RT-1}: Robotics Transformer for Real-World Control at Scale},
  booktitle    = {RSS},
  year         = {2023}
}

@inproceedings{zhao2023act,
  author       = {Zhao, Tony Z. and Kumar, Vikash and Levine, Sergey and Finn, Chelsea},
  title        = {Learning Fine-Grained Bimanual Manipulation with Low-Cost Hardware},
  booktitle    = {RSS},
  year         = {2023}
}

@inproceedings{octo2024,
  author       = {{Octo Model Team} and Ghosh, Dibya and Walke, Homer and Pertsch, Karl and Black, Kevin and Mees, Oier and Dasari, Sudeep and Hejna, Joey and Kreiman, Tobias and Xu, Charles and Luo, Jianlan and Tan, You Liang and Chen, Lawrence Yunliang and Sanketi, Pannag and Vuong, Quan and Xiao, Ted and Sadigh, Dorsa and Finn, Chelsea and Levine, Sergey},
  title        = {Octo: An Open-Source Generalist Robot Policy},
  booktitle    = {RSS},
  year         = {2024}
}

@inproceedings{shridhar2022cliport,
  author       = {Shridhar, Mohit and Manuelli, Lucas and Fox, Dieter},
  title        = {{CLIPort}: What and Where Pathways for Robotic Manipulation},
  booktitle    = {CoRL},
  year         = {2021}
}

@article{zhu2020robosuite,
  author       = {Zhu, Yuke and Wong, Josiah and Mandlekar, Ajay and Mart{\'i}n-Mart{\'i}n, Roberto and Joshi, Abhishek and Lin, Kevin and Maddukuri, Abhiram and Nasiriany, Soroush and Zhu, Yifeng},
  title        = {robosuite: A Modular Simulation Framework and Benchmark for Robot Learning},
  journal      = {arXiv preprint arXiv:2009.12293},
  year         = {2020}
}

@inproceedings{yu2019metaworld,
  author       = {Yu, Tianhe and Quillen, Deirdre and He, Zhanpeng and Julian, Ryan and Hausman, Karol and Finn, Chelsea and Levine, Sergey},
  title        = {{Meta-World}: A Benchmark and Evaluation for Multi-Task and Meta Reinforcement Learning},
  booktitle    = {CoRL},
  year         = {2019}
}

@article{kolve2017ai2thor,
  author       = {Kolve, Eric and Mottaghi, Roozbeh and Han, Winson and VanderBilt, Eli and Weihs, Luca and Herrasti, Alvaro and Deitke, Matt and Ehsani, Kiana and Gordon, Daniel and Zhu, Yuke and Kembhavi, Aniruddha and Gupta, Abhinav and Farhadi, Ali},
  title        = {{AI2-THOR}: An Interactive {3D} Environment for Visual {AI}},
  journal      = {arXiv preprint arXiv:1712.05474},
  year         = {2017}
}

@inproceedings{xiang2020sapien,
  author       = {Xiang, Fanbo and Qin, Yuzhe and Mo, Kaichun and Xia, Yikuan and Zhu, Hao and Liu, Fangchen and Liu, Minghua and Jiang, Hanxiao and Yuan, Yifu and Wang, He and Yi, Li and Chang, Angel X. and Guibas, Leonidas J. and Su, Hao},
  title        = {{{SAPIEN}: A SimulAted Part-based Interactive ENvironment}},
  booktitle    = {CVPR},
  year         = {2020}
}

@inproceedings{mo2019partnet,
  author       = {Mo, Kaichun and Zhu, Shilin and Chang, Angel X. and Yi, Li and Tripathi, Subarna and Guibas, Leonidas J. and Su, Hao},
  title        = {{PartNet}: A Large-Scale Benchmark for Fine-Grained and Hierarchical Part-Level {3D} Object Understanding},
  booktitle    = {CVPR},
  year         = {2019}
}

@inproceedings{shinn2023reflexion,
  author       = {Shinn, Noah and Cassano, Federico and Gopinath, Ashwin and Narasimhan, Karthik and Yao, Shunyu},
  title        = {Reflexion: Language Agents with Verbal Reinforcement Learning},
  booktitle    = {NeurIPS},
  year         = {2023}
}

@inproceedings{yao2023tree,
  author       = {Yao, Shunyu and Yu, Dian and Zhao, Jeffrey and Shafran, Izhak and Griffiths, Thomas L. and Cao, Yuan and Narasimhan, Karthik},
  title        = {Tree of Thoughts: Deliberate Problem Solving with Large Language Models},
  booktitle    = {NeurIPS},
  year         = {2023}
}

@inproceedings{schick2023toolformer,
  author       = {Schick, Timo and Dwivedi-Yu, Jane and Dess{\`i}, Roberto and Raileanu, Roberta and Lomeli, Maria and Hambro, Eric and Zettlemoyer, Luke and Cancedda, Nicola and Scialom, Thomas},
  title        = {Toolformer: Language Models Can Teach Themselves to Use Tools},
  booktitle    = {NeurIPS},
  year         = {2023}
}

@inproceedings{zhou2023webarena,
  author       = {Zhou, Shuyan and Xu, Frank F. and Zhu, Hao and Zhou, Xuhui and Lo, Robert and Sridhar, Abishek and Cheng, Xianyi and Ou, Tianyue and Bisk, Yonatan and Fried, Daniel and Alon, Uri and Neubig, Graham},
  title        = {{WebArena}: A Realistic Web Environment for Building Autonomous Agents},
  booktitle    = {ICLR},
  year         = {2024}
}

@inproceedings{deng2023mind2web,
  author       = {Deng, Xiang and Gu, Yu and Zheng, Boyuan and Chen, Shijie and Stevens, Samuel and Wang, Boshi and Sun, Huan and Su, Yu},
  title        = {{Mind2Web}: Towards a Generalist Agent for the Web},
  booktitle    = {NeurIPS},
  year         = {2023}
}

@inproceedings{liu2023agentbench,
  author       = {Liu, Xiao and Yu, Hao and Zhang, Hanchen and Xu, Yifan and Lei, Xuanyu and Lai, Hanyu and Gu, Yu and Ding, Hangliang and Men, Kaiwen and Yang, Kejuan and others},
  title        = {{AgentBench}: Evaluating {LLMs} as Agents},
  booktitle    = {ICLR},
  year         = {2024}
}

@inproceedings{mialon2023gaia,
  author       = {Mialon, Gr{\'e}goire and Fourrier, Cl{\'e}mentine and Wolf, Thomas and LeCun, Yann and Scialom, Thomas},
  title        = {{GAIA}: A Benchmark for General {AI} Assistants},
  booktitle    = {ICLR},
  year         = {2024}
}

@article{reed2022gato,
  author       = {Reed, Scott and Zolna, Konrad and Parisotto, Emilio and Colmenarejo, Sergio Gomez and Novikov, Alexander and Barth-Maron, Gabriel and others},
  title        = {A Generalist Agent},
  journal      = {TMLR},
  year         = {2022}
}

@inproceedings{todorov2012mujoco,
  author       = {Todorov, Emanuel and Erez, Tom and Tassa, Yuval},
  title        = {{MuJoCo}: A Physics Engine for Model-Based Control},
  booktitle    = {IROS},
  year         = {2012}
}

@misc{coumans2022pybullet,
  author       = {Coumans, Erwin and Bai, Yunfei},
  title        = {PyBullet, a Python Module for Physics Simulation for Games, Robotics and Machine Learning},
  year         = {2022},
  howpublished = {\url{http://pybullet.org}}
}

@article{stach2021autonomous,
  author       = {Stach, Eric and DeCost, Brian and Kusne, A. Gilad and Hattrick-Simpers, Jason and Brown, Keith A. and others},
  title        = {Autonomous Experimentation Systems for Materials Development: A Community Perspective},
  journal      = {Matter},
  year         = {2021}
}

@article{abolhasani2023rise,
  author       = {Abolhasani, Milad and Kumacheva, Eugenia},
  title        = {The Rise of Self-Driving Labs in Chemical and Materials Sciences},
  journal      = {Nature Synthesis},
  year         = {2023}
}

@article{flores2022materials,
  author       = {Flores-Leonar, M. M. and Mej{\'i}a-Mendoza, L. M. and Aguilar-Granda, A. and S{\'a}nchez-Lengeling, B. and Tribukait, H. and Amador-Bedolla, C. and Aspuru-Guzik, A.},
  title        = {Materials Acceleration Platforms: On the Way to Autonomous Experimentation},
  journal      = {Current Opinion in Green and Sustainable Chemistry},
  year         = {2020}
}

@article{volk2023alphaflow,
  author       = {Volk, Amanda A. and Epps, Robert W. and Yonemoto, Daniel T. and Masters, Benjamin S. and Castellano, Felix N. and Reyes, Kristofer G. and Abolhasani, Milad},
  title        = {{AlphaFlow}: Autonomous Discovery and Optimization of Multi-Step Chemistry Using a Self-Driven Fluidic Lab Guided by Reinforcement Learning},
  journal      = {Nature Communications},
  year         = {2023}
}

@article{ioannidis2005false,
  author       = {Ioannidis, John P. A.},
  title        = {Why Most Published Research Findings Are False},
  journal      = {PLoS Medicine},
  year         = {2005}
}

@article{baker2016reproducibility,
  author       = {Baker, Monya},
  title        = {1,500 Scientists Lift the Lid on Reproducibility},
  journal      = {Nature},
  year         = {2016}
}

@article{nosek2015promoting,
  author       = {Nosek, Brian A. and Alter, George and Banks, George C. and others},
  title        = {Promoting an Open Research Culture},
  journal      = {Science},
  year         = {2015}
}

@article{errington2021replicability,
  author       = {Errington, Timothy M. and Mathur, Maya and Soderberg, Courtney K. and Denis, Alexandria and Perfito, Nicole and Iorns, Elizabeth and Nosek, Brian A.},
  title        = {Investigating the Replicability of Preclinical Cancer Biology},
  journal      = {eLife},
  year         = {2021}
}

@article{gebru2021datasheets,
  author       = {Gebru, Timnit and Morgenstern, Jamie and Vecchione, Briana and Vaughan, Jennifer Wortman and Wallach, Hanna and Daum{\'e} III, Hal and Crawford, Kate},
  title        = {Datasheets for Datasets},
  journal      = {Communications of the ACM},
  year         = {2021}
}

@article{dehghani2021benchmark,
  author       = {Dehghani, Mostafa and Tay, Yi and Gritsenko, Alexey A. and Zhao, Zhe and Houlsby, Neil and Diaz, Fernando and Metzler, Donald and Vinyals, Oriol},
  title        = {The Benchmark Lottery},
  journal      = {arXiv preprint arXiv:2107.07002},
  year         = {2021}
}

@inproceedings{recht2019imagenet,
  author       = {Recht, Benjamin and Roelofs, Rebecca and Schmidt, Ludwig and Shankar, Vaishaal},
  title        = {Do {ImageNet} Classifiers Generalize to {ImageNet}?},
  booktitle    = {ICML},
  year         = {2019}
}

@inproceedings{sainz2023contamination,
  author       = {Sainz, Oscar and Campos, Jon Ander and Garc{\'i}a-Ferrero, Iker and Etxaniz, Julen and de Lacalle, Oier Lopez and Agirre, Eneko},
  title        = {{NLP} Evaluation in Trouble: On the Need to Measure {LLM} Data Contamination for Each Benchmark},
  booktitle    = {Findings of EMNLP},
  year         = {2023}
}

@article{jablonka2023fourteen,
  author       = {Jablonka, Kevin Maik and Ai, Qianxiang and Al-Feghali, Alexander and others},
  title        = {14 Examples of How {LLMs} Can Transform Materials Science and Chemistry: A Reflection on a Large Language Model Hackathon},
  journal      = {Digital Discovery},
  year         = {2023}
}

@inproceedings{savva2019habitat,
  author       = {Savva, Manolis and Kadian, Abhishek and Maksymets, Oleksandr and Zhao, Yili and Wijmans, Erik and Jain, Bhavana and others},
  title        = {Habitat: A Platform for Embodied {AI} Research},
  booktitle    = {ICCV},
  year         = {2019}
}

@inproceedings{song2023llmplanner,
  author       = {Song, Chan Hee and Wu, Jiaman and Washington, Clayton and Sadler, Brian M. and Chao, Wei-Lun and Su, Yu},
  title        = {{LLM-Planner}: Few-Shot Grounded Planning for Embodied Agents with Large Language Models},
  booktitle    = {ICCV},
  year         = {2023}
}

@inproceedings{huang2022zeroshot,
  author       = {Huang, Wenlong and Abbeel, Pieter and Pathak, Deepak and Mordatch, Igor},
  title        = {Language Models as Zero-Shot Planners: Extracting Actionable Knowledge for Embodied Agents},
  booktitle    = {ICML},
  year         = {2022}
}

@inproceedings{driess2023palme,
  author       = {Driess, Danny and Xia, Fei and Sajjadi, Mehdi S. M. and Lynch, Corey and Chowdhery, Aakanksha and Ichter, Brian and others},
  title        = {{PaLM-E}: An Embodied Multimodal Language Model},
  booktitle    = {ICML},
  year         = {2023}
}

@article{bousmalis2023robocat,
  author       = {Bousmalis, Konstantinos and Vezzani, Giulia and Rao, Dushyant and Devin, Coline and Lee, Alex X. and Bauza, Maria and others},
  title        = {{RoboCat}: A Self-Improving Generalist Agent for Robotic Manipulation},
  journal      = {TMLR},
  year         = {2023}
}

@inproceedings{jiang2023vima,
  author       = {Jiang, Yunfan and Gupta, Agrim and Zhang, Zichen and Wang, Guanzhi and Dou, Yongqiang and Chen, Yanjun and Fei-Fei, Li and Anandkumar, Anima and Zhu, Yuke and Fan, Linxi},
  title        = {{VIMA}: Robot Manipulation with Multimodal Prompts},
  booktitle    = {ICML},
  year         = {2023}
}

@inproceedings{shridhar2022peract,
  author       = {Shridhar, Mohit and Manuelli, Lucas and Fox, Dieter},
  title        = {{PerAct}: Perceiver-Actor: A Multi-Task Transformer for Robotic Manipulation},
  booktitle    = {CoRL},
  year         = {2022}
}

@inproceedings{gervet2023rvt,
  author       = {Gervet, Theophile and Xian, Zhou and Gkanatsios, Nikolaos and Fragkiadaki, Katerina},
  title        = {Act3D: {3D} Feature Field Transformers for Multi-Task Robotic Manipulation},
  booktitle    = {CoRL},
  year         = {2023}
}

@inproceedings{oxe2024,
  author       = {{Open X-Embodiment Collaboration}},
  title        = {Open {X}-Embodiment: Robotic Learning Datasets and {RT-X} Models},
  booktitle    = {ICRA},
  year         = {2024}
}

@article{fu2026capx,
  author       = {Fu, Letian and Yu, Justin and El-Refai, Karim and Kou, Ethan and Xue, Haoru and Huang, Huang and Xiao, Wenli and Wang, Guanzhi and Niu, Dantong and Li, Fei-Fei and Shi, Guanya and Wu, Jiajun and Sastry, Shankar and Zhu, Yuke and Goldberg, Ken and Fan, Linxi},
  title        = {{CaP-X}: A Framework for Benchmarking and Improving Coding Agents for Robot Manipulation},
  journal      = {arXiv preprint arXiv:2603.22435},
  year         = {2026}
}

@article{yang2026robotworld,
  author       = {Yang, Zhiqin and Li, Chenxin and Hu, Xiaomeng and Liu, Yibin and Huang, Weidong and Sun, Jiankai and Li, Haitao and Wu, Zijian and Huang, Yuzhi and Huang, Fanding and others},
  title        = {{RobotWorld}: Benchmarking Multimodal Agents for Robot Use Across Diverse Tasks and Embodiments},
  journal      = {arXiv preprint arXiv:2610.10409},
  year         = {2026}
}

@article{waters2026composite,
  author       = {Waters, Kyle and Nuzzi, Lucas and Looram, Tadhg and Tomasiello, Alessandro and Kemogne Kamdoum, Ariel Ghislain and Li, Bikun and Sileo, Damien and Kretov, Egor and Fournier-Facio, Francesco and others},
  title        = {{COMPOSITE-Stem}},
  journal      = {arXiv preprint arXiv:2604.09836},
  year         = {2026}
}

@article{wang2026naturebench,
  author       = {Wang, Yuru and Cheng, Lejun and Zuo, Yuxin and Zeng, Sihang and He, Bingxiang and Jiang, Che and Yang, Junlin and Wang, Yuchong and Zhao, Kaikai and Huang, Weifeng and others},
  title        = {{NatureBench}: Can Coding Agents Match the Published {SOTA} of {Nature}-Family Papers?},
  journal      = {arXiv preprint arXiv:2606.24530},
  year         = {2026}
}

@article{tom2024selfdriving,
  author       = {Tom, Gary and Schmid, Stefan P. and Baird, Sterling G. and Cao, Yang and Darvish, Kourosh and Hao, Han and Lo, Stanley and Pablo-Garc{\'i}a, Sergio and Rajaonson, Ella M. and Skreta, Marta and Yoshikawa, Naruki and Corapi, Samantha and Akkoc, Gun Deniz and Strieth-Kalthoff, Felix and Seifrid, Martin and Aspuru-Guzik, Al{\'a}n},
  title        = {Self-Driving Laboratories for Chemistry and Materials Science},
  journal      = {Chemical Reviews},
  year         = {2024}
}

@article{lu2024aiscientist,
  author       = {Lu, Chris and Lu, Cong and Lange, Robert Tjarko and Foerster, Jakob and Clune, Jeff and Ha, David},
  title        = {The {AI} Scientist: Towards Fully Automated Open-Ended Scientific Discovery},
  journal      = {arXiv preprint arXiv:2408.06292},
  year         = {2024}
}

@article{yamada2025aiscientistv2,
  author       = {Yamada, Yutaro and Lange, Robert Tjarko and Lu, Cong and Hu, Shengran and Lu, Chris and Foerster, Jakob and Clune, Jeff and Ha, David},
  title        = {The {AI} Scientist-v2: Workshop-Level Automated Scientific Discovery via Agentic Tree Search},
  journal      = {arXiv preprint arXiv:2504.08066},
  year         = {2025}
}

@article{you2026embodiedswe,
  author       = {Shen, Zeyu and You, Haoxiang and Liu, Yilang and Zheng, Zhicheng and Zha, Lihan and Yamazaki, Kashu and Zhang, Mingtong and Huang, Suning and Sun, Jiankai and Chen, Qianzhong and He, Lucy and Liu, Kaiyuan and Chang, Haoran and Fragkiadaki, Katerina and Shah, Dhruv and Schwager, Mac and Henderson, Peter and Abraham, Ian and Xu, Canwen},
  title        = {{EmbodiedSWE}: Coding Agents for Long Horizon Dexterous Robotics},
  journal      = {arXiv preprint arXiv:2609.27308},
  year         = {2026}
}

@article{lyu2026codeactionbench,
  author       = {Lyu, Yiheng and Jiang, Xueying and Li, Wenhao and Lu, Shijian and Zhang, Gongjie},
  title        = {{CodeActionBench}: Evaluating Agentic Code-as-Policy for Embodied Manipulation},
  journal      = {arXiv preprint arXiv:2609.33807},
  year         = {2026}
}

@article{wu2026autobioplus,
  author       = {Wu, Xuanye and Shi, Yue and Yang, Yongcan and Wang, Yiqun and Wan, Zhaoqi and Xia, Dayu and Shao, Yanming and Cao, Jiezhang and Li, Xiangfei and Mu, Yao and Zhai, Guangtao},
  title        = {{DexBioLab}: Benchmarking Dexterous Manipulation with Dynamic Experimental Phenomena in Realistic Laboratories},
  journal      = {arXiv preprint arXiv:2610.13643},
  year         = {2026}
}

@article{wu2026labimus,
  author       = {Wu, Yuhan and Jin, Zhao and Li, Tao and Zhang, Yuheng and Wang, Zhichao and Wang, Shuo and Jiang, Jun and Li, Xiaobo and Zhang, Yanyong and Tang, Jian and Che, Zhengping and Xia, Yan},
  title        = {{Labimus}: A Simulation and Benchmark for Humanoid Dexterous Manipulation in Chemical Laboratory},
  journal      = {arXiv preprint arXiv:2606.31037},
  year         = {2026}
}

@article{liu2026pipette,
  author       = {Liu, Zhe and Jin, Huanbo and Du, Zhaohui and Wang, Zhe and Zhou, Dongzhan and Pan, Minting and Xu, He and Li, Peijia and Gu, Jiaming and Lu, Quan and Wang, Qi and Ji, Bin and Xiao, Ting},
  title        = {{Pipette}: An Embodied Simulation Platform, Benchmark, and Data-Efficient Augmentation Framework for Wet-Lab Robotics},
  journal      = {arXiv preprint arXiv:2606.12936},
  year         = {2026}
}

@article{valdez2020salt,
  author       = {Valdez, Perla and Smith, K. Christopher},
  title        = {Are heating and stirring required to dissolve salt in water? {Answers} from quantitative experimental evidence},
  journal      = {Journal of Chemical Education},
  year         = {2020}
}

@article{cheng2008viscosity,
  author       = {Cheng, Nian-Sheng},
  title        = {Formula for the viscosity of a glycerol--water mixture},
  journal      = {Industrial \& Engineering Chemistry Research},
  year         = {2008}
}

@article{volk2018density,
  author       = {Volk, Andreas and K{\"a}hler, Christian J.},
  title        = {Density model for aqueous glycerol solutions},
  journal      = {Experiments in Fluids},
  year         = {2018}
}

@article{liu2003vesicles,
  author       = {Liu, Tianbo and Diemann, Ekkehard and Li, Huilin and Dress, Andreas W. M. and M{\"u}ller, Achim},
  title        = {Self-assembly in aqueous solution of wheel-shaped {Mo$_{154}$} oxide clusters into vesicles},
  journal      = {Nature},
  year         = {2003}
}

@article{saiki1988primer,
  author       = {Saiki, Randall K. and Gelfand, David H. and Stoffel, Susanne and Scharf, Stephen J. and Higuchi, Russell and Horn, Glenn T. and Mullis, Kary B. and Erlich, Henry A.},
  title        = {Primer-directed enzymatic amplification of {DNA} with a thermostable {DNA} polymerase},
  journal      = {Science},
  year         = {1988}
}

@article{behrens2020peristaltic,
  author       = {Behrens, Michael R. and Fuller, Haley C. and Swist, Emily R. and Wu, Jingwen and Islam, Md. Mydul and Long, Zhicheng and Ruder, Warren C. and Steward, Jr., Robert},
  title        = {Open-source, {3D}-printed peristaltic pumps for small volume point-of-care liquid handling},
  journal      = {Scientific Reports},
  year         = {2020}
}
